\documentclass[12pt]{article}

\newcommand{\blind}{0}

\usepackage[margin=1in]{geometry}
\usepackage[bottom]{footmisc}
\usepackage[style=apa,backend=biber,natbib]{biblatex}
\usepackage{graphicx}
\usepackage{multicol,multirow}
\usepackage{amsmath,amssymb,amsfonts}
\usepackage{mathrsfs}
\usepackage{amsthm}
\usepackage{rotating}
\usepackage{appendix}
\usepackage{ifpdf}
\usepackage[T1]{fontenc}
\usepackage{newtxtext}
\usepackage{newtxmath}
\usepackage{textcomp}
\usepackage{xcolor}
\usepackage{lipsum}
\usepackage[colorlinks,allcolors=blue]{hyperref}

\newtheorem{theorem}{Theorem}[section]
\newtheorem{lemma}[theorem]{Lemma}
\theoremstyle{definition}
\newtheorem{remark}[theorem]{Remark}

\numberwithin{equation}{section}
\newtheorem{assumption}{Assumption}
\usepackage[normalem]{ulem}

\usepackage{subcaption}
\usepackage{enumitem}%
\DeclareMathOperator*{\argminB}{argmin}
\DeclareMathOperator*{\argmin}{arg\,min}
\usepackage{algorithm}
\usepackage{algpseudocode}

\usepackage{multirow}
\usepackage{booktabs,caption}
\usepackage{graphicx}
\newcommand{\bU}{\mathbf{U}}

\graphicspath{{figures/}}

\begin{document}

\def\spacingset#1{\renewcommand{\baselinestretch}%
{#1}\small\normalsize} \spacingset{1}

\title{\bf Sparse Factor Rotation on the Manifold of Orthogonal Matrices}
\author{Aramayis Dallakyan\thanks{StataCorp, College Station, TX 77845, USA. Email: dallakyan.aramayis@gmail.com}
\and Mohsen Pourahmadi\thanks{Department of Statistics, Texas A\&M University, College Station, TX 77843, USA. Email: pourahm@stat.tamu.edu}}
\date{}
\maketitle

\begin{abstract}
We extend the  coordinate
descent algorithm for learning orthogonal matrices in the  sparse factor rotation with $L^p$ loss function. Unlike existing approaches
that either relax orthogonality constraints, smooth the
non-differentiable $L^p$ objective, or estimate gradients numerically, our algorithm operates directly on the rotation manifold
with closed-form coordinate updates.
We prove that every cluster point of the iterates is a coordinate-wise minimum under standard assumptions  and demonstrate
computational efficiency through updates that exploit the manifold geometry.
Extensive simulations and real data applications, including the Big Five personality test and the evaluation
results of large language models, demonstrate competitive performance with the existing methods. In the first
application, our algorithm recovers the five-factor structure that the items were designed to measure, and in
the second, it yields a general factor of ability together with sparse group factors, each defined by a few subtests.
\end{abstract}


\spacingset{1.5}

\section{Introduction}\label{sec-intro}
 Factor analysis  has  the goal of finding a few interpretable common (latent) factors to explain the correlations among a large number of observed variables.
 Nowadays, high correlations are routinely encountered in psychology, economics
and financial data among others, since many measured variables are potentially impacted by
some common factors stemming from communities (schools,...), market sectors and regional weather conditions, etc.
More recently, factor analysis has been applied to the evaluation results of large language models, whose scores on tests of different abilities are positively correlated \citep{burnelletal2023, ilicgignac2024}.

More precisely, factor models  use a low-dimensional latent vector to describe
the dependence in high-dimensional observed data.
Following  \citet{bollen1989}
for a $d$-vector $X$, we consider the factor model
\begin{equation} \label{eq:factor}
    X = {U}F + \varepsilon,
\end{equation}
where
$F$, $U$ and $\varepsilon$ are   $k$, $d\times k$ and $d$ vectors of factors, factor loading matrix and the errors, respectively. The number of factors $k$ is usually much smaller than $d$ the number of observed variables. Our focus is on orthogonal factor models, in which the factors in $F$ are zero-mean, unit variance and uncorrelated random variables so that Cov$(F)$ is the $k\times k$ identity matrix. Furthermore, the vectors $F$ and  $\varepsilon$ are assumed to be uncorrelated, and the latter is a zero-mean vector
with a diagonal covariance matrix denoted by $\Psi$. It then follows from (\ref{eq:factor}) that the covariance matrix of $X$ admits a simple decomposition of the form

\begin{equation} \label{eq:factorcov}
    \Sigma=UU' + \Psi.
\end{equation}

Identifiability and interpretability  of the factors are two classical and unyielding problems facing factor analysis. Here we deal only with the first problem, which is seen easily by noting that  for any orthogonal matrix $R$ it holds that $UF= URR'F$ or $UU'=URR'U'$. Thus, the factor models are rotationally
invariant in the sense that the pair $(F, U)$ can never be  uniquely  identified without further restrictions on the loading matrix and $F$. Identifiability plays a central role in factor models since for $U$ not
identifiable  its estimates are  then somewhat ambiguous  with subsequent invalid statistical inferential methods \citep{cox2024}.
The situation  improves considerably under  various  sparsity restrictions on $U$. In fact, suitable sparsity may lead to the identifiability of the loading
matrix $U$ up to permutation and  sign changes of the columns and this is  the best achievable result to date.

Many  known approaches  dealing with the identifiability  problem   amount to sparsity or fixing at zero certain entries of the loading matrix.
For example, some popular classical approaches to identification amount to setting an upper $r\times r$ submatrix of  $U$ to  the identity or a unit lower triangular matrix, see \citet[page 574]{Anderson:2003}  for more discussions and its history in psychological testing dating back to  \citet{thurstone1947}.
The popular \citet{kaiser1958}'s  {\em Varimax}  searches for a rotation or an orthogonal
matrix $R$ so that $UR$ has many zeros while the new rotated factors $R'F$ have
 meaningful or substantive interpretation. More precisely, the  {\em Varimax} criterion viewed as a function of the  orthogonal
matrix $R$  is a non-convex function and its maximization amounts to  searching for an orthogonal matrix to spread out the squares of the
loadings on each factor as much as possible.  Alternatively, it
searches for a sparse $U$ which groups together large and negligible coefficients in any column of the
rotated matrix of factor loadings. For a  recent discussion, detailed illustration of sparsity property of Varimax, and connection with the area of independent component analysis (ICA), see \citet{rohezeng2023}.

The present work follows a more recent line of research with specific  sparsity objective function: rather than the Varimax  criterion, one chooses the rotation $R$ to minimize an $L^p$ norm of the rotated loadings,
$\|UR\|_p$ with $0 < p \le 1$, which directly rewards having many near-zero entries. See \citet{liuetal2023} for a review who advocates using the $L^p$ loss function, $0 < p \leq 1$, and \citet{freyaldenhoven2025} for the  $p = 1$ case.

In this paper,  for a given $d\times k$
matrix $U$,  we  consider solving the non-convex optimization problem
for a rotation matrix $R$:
\begin{equation} \label{eq:l1}
\underset{ R \in {\mathcal O}(k)}{\argminB} \|UR\|^p_p,
\end{equation}
where $0< p \leq 1$ and $\mathcal{O}(k) = \{R \in \mathbb{R}^{k \times k}: R^{'}R = RR^{'} = I_k\}$ is the non-convex set of $k \times k$ orthonormal matrices.

Updating one pair of factors at a time by a planar rotation is the classical algorithm for orthogonal rotation in
psychometrics, used for the Varimax criterion by
\citet{kaiser1958} (see \citet{browne2001} for a review).
We solve the above optimization problem by building  on and extending the coordinate descent algorithm for orthogonal rotations studied in \citet{shalitchechik2014}. It iterates over pairs of coordinates $(i, j)$
and updates the rotation $R$ along a planar (Givens) rotation $G(i, j, \theta)$. Their analysis requires a continuously differentiable rotation
criterion, and  the update for each pair is solved by line search along $\theta$, and convergence to a critical point relies on a Lipschitz gradient.
 Neither premise transfers to the $L^p$ criterion, since the pairwise objective
 $\|U R \, G(i, j, \theta)\|^p_p$ is periodic in $\theta$ with period $\pi/2$ and has up to $d$ points of
non-differentiability within one period. Our Lemma~\ref{l:fmin} resolves both issues by providing a helpful
closed-form expression for the global minimum of
the pairwise $L^p$ subproblem on a finite list of candidate angles.

Our proposed algorithm differs from the existing methods in two aspects:
\begin{itemize}

    \item \textbf{Non-differentiability:} \citet{jennrich2006} and IRGP algorithm of \citet{liuetal2023} maintain orthogonality through
gradient projection, but rely on smooth approximations of the non-differentiable $L^p$ objective function.
     The derivative-free variant \texttt{GPArotateDF}
  \citep{jennrich2004b} avoids the surrogate by finite-differencing the criterion, but at a kink of
  $\|U\|_1$ this returns only the average of the one-sided directional derivatives. Neither route
  exploits the closed-form per-coordinate $L^p$ minimum that drives our approach.

  \item \textbf{Orthogonality:} While the algorithm in \citet{freyaldenhoven2025} does not enforce orthogonality constraint on $R$, resulting
  in non-orthogonal rotations, our algorithm maintains its orthogonality throughout the iterative process.
\end{itemize}
Both aspects are addressed simultaneously by  operating directly on the rotation manifold while handling non-differentiability through the closed-form coordinate updates.

The outline of the paper is as follows. In Section~\ref{s:coord} we propose
coordinate descent algorithm for learning orthogonal matrices with $L^p$ criterion.
The proposed algorithm is evaluated in Section~\ref{s:numresults} via simulation studies and two
applications, to the Big Five personality assessment and to the evaluation results of large language models.
In the latter application, SparFa yields a general factor of ability together with sparse group factors, each defined by a few subtests.
The discussions and future directions are provided in Section~\ref{s:discussion}. Proof, additional simulation results,
an application to global banking network connectedness, and code to reproduce the results are
given in the Supplementary Materials.

\section{A Coordinate Descent Algorithm  in $\mathcal{O}(k)$} \label{s:coord}

One of the main challenges in solving  (\ref{eq:l1})  is maintaining the orthogonality of
 a solution matrix. Standard optimization updates typically violate orthogonality constraints, requiring post-hoc correction  to project solutions back onto the constraint set \citep{liuetal2023}. As in \citet{shalitchechik2014} we  work directly on the smooth manifold of orthogonal matrices
to ensure that all iterates remain orthogonal throughout the optimization process.

We start with a brief review of the needed background material. The set of orthogonal matrices $\mathcal{O}(k)$ forms a $k(k-1)/2$ dimensional embedded Riemannian submanifold of the
Euclidean space $\mathbb{R}^{k\times k}$. The tangent space at $R \in \mathcal{O}(k)$ is

\begin{equation} \label{eq:tangent}
T_R\mathcal{O}(k) = \{R\Omega \in \mathbb{R}^{k \times k}: \Omega \in \text{Skew}(k)\} = R\,\text{Skew}(k),
\end{equation}
where $\text{Skew}(k)$ denotes the set of skew-symmetric matrices. Since orthogonal matrices form a Lie group with skew-symmetric matrices as the corresponding Lie algebra, the exponential map has a closed form.
Taking a step of size $\theta$ from $R \in \mathcal{O}(k)$ in the direction of  $R\Omega \in T_R\mathcal{O}(k)$ yields
\begin{equation} \label{eq:update}
    R_{\text{next}} = \text{Exp}_R(\theta) = R \, \text{Expm}(\theta\Omega),
\end{equation}
where $\text{Expm}(\cdot)$ denotes the matrix exponential. For more details, see \citet{boumal2023}.

Standard coordinate descent algorithms involve the following three steps \citep[Section 2.3.1]{bertsekas2016}:
1) Choose a coordinate basis (typically the standard Euclidean basis),
2) Calculate the directional derivative along one coordinate and 3)
Update the iterate.
As in  \citet{shalitchechik2014}, we adapt these steps to the  manifold  $\mathcal{O}(k)$ and  note that the exponential map serves as the manifold analog of
moving along a straight line, while the tangent space (\ref{eq:tangent}) provides feasible directions for optimization.
For the coordinate basis, we use the orthogonal basis of $\text{Skew}(k)$
given by $H_{ij} = \mathbf{e}_j\mathbf{e}^{'}_i - \mathbf{e}_i\mathbf{e}^{'}_j$ for $1 \leq i < j \leq k$.
From (\ref{eq:update}), our coordinate descent algorithm iteratively updates the rotation matrix by
selecting a step size $\theta$ in the direction of $RH_{ij}$:
$$R^{(t+1)} = R^{(t)}\mbox{Expm}(\theta H_{ij}).$$
Then, using the Rodrigues rotation formula \citep{gallierxu2002},  $\mbox{Expm}(\theta H_{ij})$  reduces to a sparse orthogonal matrix with a
particularly simple structure known as a Givens rotation  denoted by $G(i,j, \theta)$ \citep{Golub:VanLoan:1996}. Givens rotation contains $\cos(\theta)$ at positions $(i,i)$ and
$(j,j)$, with $-\sin(\theta)$ and $\sin(\theta)$ at positions $(i,j)$ and $(j,i)$, respectively,
while all other diagonal entries are  1, and the off-diagonal entries equal to $0$.

The step size $\theta$ directly controls the rotation angle and  is determined by solving
\begin{equation} \label{eq:thetamin}
\theta^{*}_{ij} = \argmin_{\theta} f(RG(i,j,\theta)) = \argmin_{\theta} \|\mathbf{U} RG(i,j,\theta)\|^p_p.
\end{equation}

The objective function  in (\ref{eq:thetamin}) decomposes row-by-row as
\begin{equation} \label{eq:rowexpand}
\begin{aligned}
F_p(\theta) &= \|\bU R G(i,j,\theta)\|_p^p \;=\; \sum_{m=1}^{d} f_m^{(p)}(\theta), \\
\qquad f_m^{(p)}(\theta) &:= |(\bU R)_{mi} \cos\theta + (\bU R)_{mj} \sin\theta|^p + |-(\bU R)_{mi} \sin\theta + (\bU R)_{mj} \cos\theta|^p.
\end{aligned}
\end{equation}
Each summand  $f_m^{(p)}$  is exactly the function appearing in the lemma below, with the scalars $(a, b)$ as the row-$m$ entries $((\bU R)_{mi}, (\bU R)_{mj})$. The lemma  characterizes the minimum of the function involving the single row $f_m^{(p)}$ and their sum $F_p(\theta)$.
Figure~\ref{fig:phiplot} of the Supplementary Materials illustrates both
parts for $p = 1$ and $d = 5$.

\begin{lemma} \label{l:fmin}

\begin{enumerate}[label=(\alph*)]
\item  Let $0 < p \le 1$ and $f_p(\theta) = |a \cos(\theta) + b \sin(\theta)|^p + |-a \sin(\theta) + b \cos(\theta)|^p$ where $a$ and $b$ are given scalars. The minimum  of the function  $f_p(\cdot)$ is
achieved at
$\theta =z \frac{\pi}{2} -  \operatorname{atan2}(a, b)$  for any integer $z$, and the minimum value is  $(a^2 + b^2)^{p/2}$.
\item For $0 < p \le 1$, the function $F_p(\theta)$ defined in (\ref{eq:rowexpand}) has period $\pi/2$. Its global
 minimum on $[0, \pi/2)$ is attained at one of at most $d$ candidate angles $\theta_m \in [0, \pi/2)$,
$m = 1, \dots, d$, where $\theta_m$ is the unique
value in $[0, \pi/2)$
given by part~(a) with $(a, b) = \big((\bU R)_{mi}, (\bU R)_{mj}\big)$.
\end{enumerate}
\end{lemma}
The proof of both parts is provided in Appendix~\ref{a:lemma1proof} of the Supplementary Materials.  Applying part~(b)
to (\ref{eq:rowexpand}), the global minimum of
 (\ref{eq:thetamin}) on $[0, \pi/2)$ is attained at one of the at most $d$ candidate angles
of Lemma~\ref{l:fmin}(b), for all $p \in (0, 1]$.
Evaluating $F_p$ at these candidates costs $O(d^2)$ operations for each pair, so computing Givens rotations
 for all $k(k-1)/2$ coordinate pairs requires $O(k^2d^2)$ operations per iteration. In Appendix~\ref{a:piecewise} of the Supplementary Materials, we show that in the special case $p = 1$,
the piecewise sinusoidal form of the objective allows the computation cost for each iteration to be reduced to $O(k^2 d)$ up to a logarithmic factor.
Algorithm~\ref{alg:sparfa} summarizes the steps of the coordinate descent algorithm on $\mathcal{O}(k)$.

The following theorem establishes the nature of its  convergence with a proof provided in Appendix~\ref{a:theorem1proo} of the Supplementary Materials.
Before stating it, we recall that $R^* \in \mathcal{O}(k)$ is a \emph{coordinate-wise minimum} of $f$ if for all $\theta$ and
$1\leq i < j \leq k$ \citep{tseng2001,beckeldar2013}
$$f(R^*) \leq f(R^{*}G(i,j,\theta))$$
In other words, no Givens rotation decreases the objective function.

We define a point $R^* \in \mathcal{O}(k)$ as a cluster point of the sequence $\{R^{(t)}\}$ if some subsequence
$\{R^{(t_j)}\}$ converges to $R^*$. Because $\mathcal{O}(k)$ is compact, every sequence in $\mathcal{O}(k)$ has at least
one cluster point. The convergence result requires the following assumption on a cluster point $R^*$.

\begin{assumption}\label{as:unique}
For every pair $1 \le i < j \le k$, the function $\theta \mapsto f\big(R^{*}G(i,j,\theta)\big)$ has a unique minimizer on $[0, \pi/2)$.
\end{assumption}

\begin{theorem}\label{th:convergence}
   Let $\{R^{(t)}\} \subset \mathcal{O}(k)$ be the sequence generated by
    Algorithm~1 with $\eta = 0$. Then $\{R^{(t)}\}$ has at least one cluster point,
    and every cluster point $R^{*}$ that satisfies Assumption~\ref{as:unique} is a coordinate-wise minimum of $f$.
\end{theorem}

\begin{remark} \label{r:random}
It is timely to note that Assumption~\ref{as:unique} is standard in the analysis of cyclic coordinate descent with exact
minimization. For example, see \citet{powell1973,tseng2001,pengvidal2023} and
 \citet[Proposition 3.7.1]{bertsekas2016}. This assumption can be avoided if, instead of a fixed cyclic order, similar to
 \citet{shalitchechik2014}, at each step one pair $(i,j)$ is selected uniformly at random among the
 $k(k-1)/2$ pairs. Then, as we show in Appendix~\ref{a:random} of the Supplementary Materials, every cluster point of the iterates is a coordinate-wise
 minimum of $f$ with probability one.
 The same conclusion holds without randomness if at each step we choose the pair that gives the largest decrease of $f$, which is the Gauss--Southwell rule \citep{nutini2015}.
 \end{remark}

\begin{algorithm}[ht!]
\caption{SparFa: Sparse Factor Rotation}
\label{alg:sparfa}
\begin{algorithmic}[1]
  \State \textbf{Input:} $R^{(0)} \in \mathcal{O}(k)$, $f(R) = \|\bU R\|^p_p$, and tolerance $\eta$
  \State $t \gets 0$
  \Repeat
    \State $R \gets R^{(t)}$
    \For{$i = 1$ \textbf{to} $k-1$, $j = i+1$ \textbf{to} $k$}
      \State $\theta^* \gets \arg\min_{\theta \in (-\pi/4, \pi/4]} f\big(R\,G(i,j,\theta)\big)$
      \State  $R \gets R \cdot G(i,j,\theta^*)$
    \EndFor
    \State $R^{(t+1)} \gets R$
    \State $t \gets t + 1$
  \Until{$\big|f(R^{(t)}) - f(R^{(t-1)})\big| < \eta$}
  \State \textbf{Output:} $R^{(t)}$
\end{algorithmic}
\end{algorithm}

Note that without loss of generality in Algorithm~\ref{alg:sparfa}, we take $\theta^{*}$ in $(-\pi/4, \pi/4]$, since $F_p$ in (\ref{eq:rowexpand}) has period $\pi/2$, and $\theta^{*}$ is obtained from the candidate angles of Lemma~\ref{l:fmin}(b) by subtracting $\pi/2$ from those larger than $\pi/4$. This choice does not change the values of $f$.
Since the objective function is non-convex, Algorithm~\ref{alg:sparfa} may converge to a local minima rather than the global optimum. We recommend a multi-start approach with multiple random initializations, selecting the solution with the smallest value of the objective function.

\section{Numerical Results} \label{s:numresults}

\subsection{Simulation Setup}
In this section we evaluate the performance of SparFa across an extended simulation grid and compare it
 against four competing methods.

\begin{figure}[tbp!]
    \centering

    \begin{subfigure}{0.32\textwidth}
        \centering
        \includegraphics[width=\linewidth, height = 6cm]{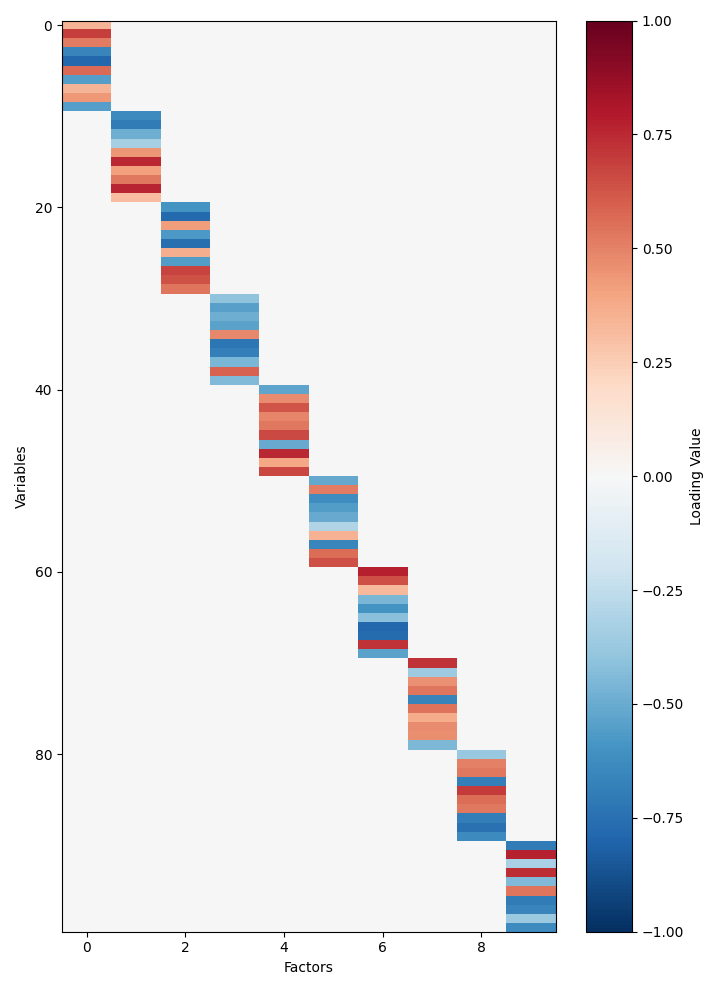}
        \caption{Block}
        \label{fig:simple}
    \end{subfigure}
    \hfill
    \begin{subfigure}{0.32\textwidth}
        \centering
        \includegraphics[width=\linewidth, height = 6cm]{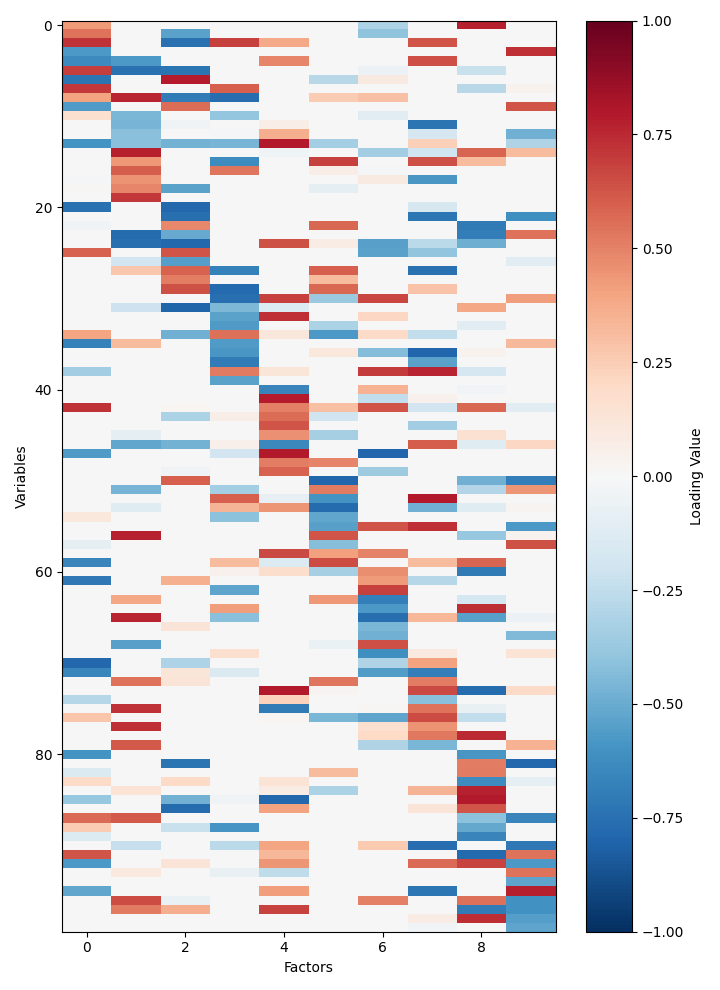}
        \caption{Block+Sparse}
        \label{fig:block}
    \end{subfigure}
    \hfill
    \begin{subfigure}{0.32\textwidth}
        \centering
        \includegraphics[width=\linewidth, height = 6cm]{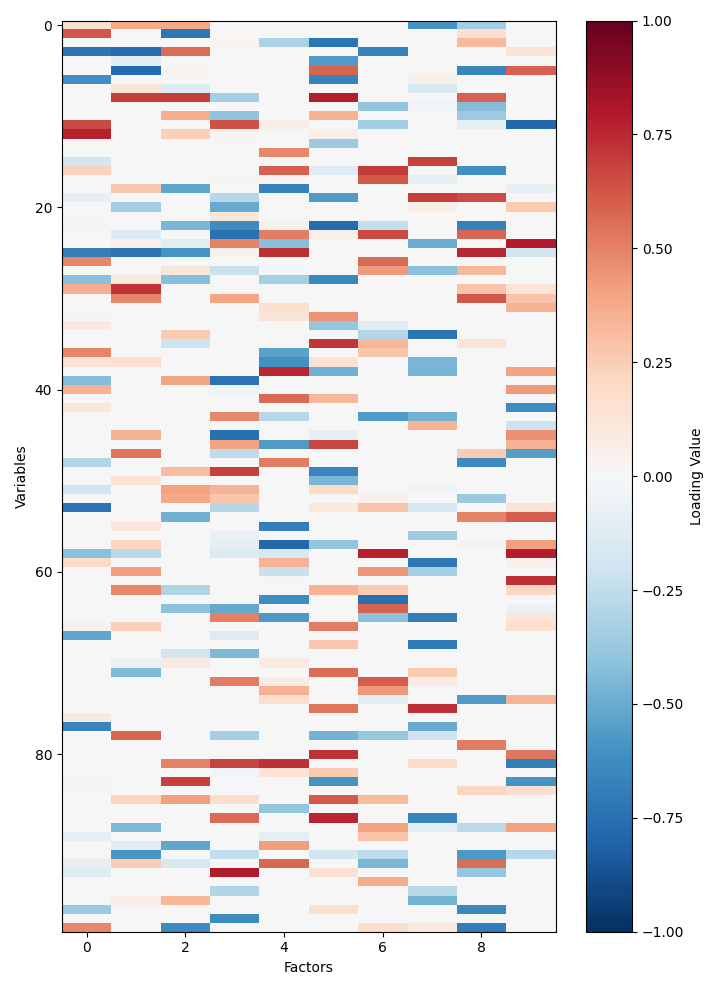}
        \caption{Unstructured}
        \label{fig:complex}
    \end{subfigure}

    \caption{Three loading-matrix structures used in the simulation. The figure shows examples at $d = 100$, $k = 10$ for visual clarity.}
    \label{fig:threestructure}
\end{figure}

 We generate $n \times d$ data matrices $X$ from (\ref{eq:factor}). The factors are generated jointly
as $F_i \sim N(\mathbf{0}, \Sigma_F)$, where $\Sigma_F$ is a tridiagonal matrix with diagonal elements
equal to 1 and first off-diagonal elements equal to $\rho \in \{0, 0.3\}$, representing uncorrelated
and moderately correlated (oblique) factors. The loading matrix $U$ is constructed from one of three sparsity
 patterns of increasing complexity. The simple block structure (Figure~\ref{fig:simple}) places
 non-zero entries on a block diagonal. The block+sparse structure (Figure~\ref{fig:block}) starts
 from the same block pattern and adds non-zero entries off the diagonal blocks with probability $0.35$.
 The unstructured pattern (Figure~\ref{fig:complex}) starts from a dense matrix and zeros each entry
 independently with probability $0.65$.
  To assess sensitivity to the sign symmetry of the non-zero loadings, we draw them from
two distributions: the symmetric $U[-0.8, 0.8]$ and the asymmetric $U[0, 1]$.

Following \citet{liuetal2023}, we consider three $(k, d)$ pairs $(3, 15)$, $(5, 30)$, and $(10, 60)$, all with small $d / k$ ratios. The sample size varies as $n \in \{400, 800\}$. Combining the three structures, two correlation levels, two loading distributions, and two sample sizes yields 72 simulation settings, repeated over 50 replications each.

We report results for $n = 400$ here and relegate the full results across both sample sizes to
Tables~\ref{tab:kp_mcs_sym}--\ref{tab:kp_auc_asym} of the Supplementary Materials.

The initial loading matrix $\bU$ passed to Algorithm~\ref{alg:sparfa} is obtained either from the
singular value decomposition of the standardized data matrix, referred to as SparFa-SVD, or from the
maximum-likelihood loadings of an exploratory  factor analysis computed by the R function \texttt{factanal} (as in \citet{liuetal2023}),
referred to as  SparFa-MLE.   GPA\_l1, GPA\_lhalf, and Varimax rotate the same
maximum-likelihood loadings. The rotation $R^{(0)} \in \mathcal{O}(k)$ is initialized to the
identity for the first run and to random orthogonal matrices, generated as the orthogonal factor in
 the QR decomposition of a standard Gaussian matrix, for the remaining multi-start runs. The rotation
 achieving the smallest objective value across all initializations is reported.

\subsection{Evaluation criteria}

We compare SparFa against four competing methods: Varimax rotation, the $L^1$-rotation method of \citet{freyaldenhoven2025}, and the $L^p$-rotation method of \citet{liuetal2023}
for $p = 1$ and $p = 1/2$, denoted GPA\_l1 and GPA\_lhalf, respectively.  Since Algorithm~\ref{alg:sparfa} applies to any $p \in (0, 1]
$, we ran SparFa under the same two exponents, $p = 1$ and $p = 1/2$. However, the $p = 1/2$ variant was uniformly inferior to $p = 1$ across our simulation settings, so we report only
 the $p = 1$ results for SparFa while retaining
 GPA\_lhalf for completeness of the GPA comparison. For implementation, we use the R package \texttt{l1rotation} for the $L^1$-rotation, the R package \texttt{GPArotation} for GPA\_l1
and GPA\_lhalf, and scikit-learn's Varimax implementation in Python. For SparFa, GPA\_l1, and GPA\_lhalf we use 15 random initializations and the defaults of \texttt{l1rotation} for the $L^1$-rotation.
 For details on the effect of the number of random initializations on the
 performance of SparFa, see Appendix~\ref{s:ninit} in the Supplementary Materials.
All methods are fitted on the standardized data. Performance is assessed using the following evaluation criteria:

\begin{enumerate}
    \item Cosine similarity between the true loading matrix $\bU$ and its estimate $\hat \bU$ (also known as Tucker's congruence coefficient) \citep{lorenzosevatenberge2006}.
Since the estimated loadings are identified only up to permutation and sign changes, we match each column of $\bU$ to a
distinct column of $\hat\bU$ with the Hungarian algorithm \citep[Chapter 4]{burkardetal2009}, maximizing the sum of absolute
cosine similarities. Denoting by $\pi$ the resulting permutation,
$$\text{MCS}(\hat \bU) = \frac{1}{k}\sum_{i=1}^{k} \frac{|\hat{\bU}^{'}_{\cdot \pi(i)}\bU_{\cdot i}|}{\|\hat{\bU}_{\cdot \pi(i)}\|\|\bU_{\cdot i}\|}.$$
Values closer to 1 indicate better recovery of the true loading structure.
\item Area under the curve (AUC). Following \citet{liuetal2023}, we compute the true positive rate (TPR) and false positive
rate (FPR = 1 - TNR) of the thresholded matched loadings for every threshold, and the AUC is the area under the resulting
ROC curve, averaged across simulation replications. It measures how well the estimated loadings recover the sparsity pattern of $\bU$,
that is, which entries of $\bU$ are zero.
\end{enumerate}
Since all methods are fitted on the standardized data, the rows of $\bU$ are divided by the standard deviations of the
corresponding variables before computing both criteria.

Tables~\ref{tab:kp_auc_main_N400} and~\ref{tab:kp_mcs_main_N400} report the mean AUC and the mean MCS over 50 replications at $n = 400$ across the 36 simulation settings. Three patterns emerge from the tables.

\begin{table}[t]
\centering
\small
\caption{Mean AUC over 50 replications at $n = 400$, by structure, factor correlation, and $(k, d)$ pair for $d \in \{15, 30, 60\}$ and $k \in \{3, 5, 10\}$. Best mean per column within each structure panel is in bold.}
\label{tab:kp_auc_main_N400}
\resizebox{\textwidth}{!}{%
\begin{tabular}{lcccccc c cccccc}
\toprule
Method & \multicolumn{6}{c}{$U[-0.8, 0.8]$} && \multicolumn{6}{c}{$U[0, 1]$} \\
\cline{2-7} \cline{9-14}
 & \multicolumn{3}{c}{Uncorrelated} & \multicolumn{3}{c}{Correlated} && \multicolumn{3}{c}{Uncorrelated} & \multicolumn{3}{c}{Correlated} \\
\cline{2-4} \cline{5-7} \cline{9-11} \cline{12-14}
 & $k=3$ & $k=5$ & $k=10$ & $k=3$ & $k=5$ & $k=10$ && $k=3$ & $k=5$ & $k=10$ & $k=3$ & $k=5$ & $k=10$ \\
\midrule
\multicolumn{14}{c}{Block} \\
\midrule
SparFa-SVD & \textbf{1.00} & \textbf{1.00} & \textbf{1.00} & \textbf{1.00} & \textbf{1.00} & \textbf{1.00} &  & \textbf{1.00} & \textbf{1.00} & \textbf{1.00} & \textbf{1.00} & \textbf{1.00} & \textbf{1.00} \\
SparFa-MLE & \textbf{1.00} & \textbf{1.00} & \textbf{1.00} & \textbf{1.00} & \textbf{1.00} & \textbf{1.00} &  & \textbf{1.00} & \textbf{1.00} & \textbf{1.00} & \textbf{1.00} & \textbf{1.00} & \textbf{1.00} \\
$L^1$-rotation & \textbf{1.00} & \textbf{1.00} & \textbf{1.00} & \textbf{1.00} & \textbf{1.00} & \textbf{1.00} &  & \textbf{1.00} & \textbf{1.00} & \textbf{1.00} & \textbf{1.00} & \textbf{1.00} & \textbf{1.00} \\
GPA\_l1 & \textbf{1.00} & \textbf{1.00} & \textbf{1.00} & \textbf{1.00} & \textbf{1.00} & \textbf{1.00} &  & \textbf{1.00} & \textbf{1.00} & \textbf{1.00} & \textbf{1.00} & \textbf{1.00} & \textbf{1.00} \\
GPA\_lhalf & \textbf{1.00} & \textbf{1.00} & \textbf{1.00} & \textbf{1.00} & \textbf{1.00} & \textbf{1.00} &  & \textbf{1.00} & \textbf{1.00} & \textbf{1.00} & \textbf{1.00} & \textbf{1.00} & \textbf{1.00} \\
Varimax & \textbf{1.00} & \textbf{1.00} & \textbf{1.00} & \textbf{1.00} & \textbf{1.00} & \textbf{1.00} &  & \textbf{1.00} & \textbf{1.00} & \textbf{1.00} & \textbf{1.00} & \textbf{1.00} & \textbf{1.00} \\
\midrule
\multicolumn{14}{c}{Block+Sparse} \\
\midrule
SparFa-SVD & \textbf{0.98} & 0.97 & \textbf{0.97} & 0.94 & 0.93 & 0.93 &  & 0.97 & \textbf{0.98} & \textbf{0.97} & 0.95 & 0.94 & 0.91 \\
SparFa-MLE & \textbf{0.98} & 0.97 & \textbf{0.97} & 0.93 & 0.92 & 0.93 &  & \textbf{0.98} & \textbf{0.98} & \textbf{0.97} & 0.93 & 0.92 & 0.88 \\
$L^1$-rotation & 0.95 & 0.96 & 0.96 & \textbf{0.95} & \textbf{0.96} & \textbf{0.95} &  & 0.91 & 0.95 & 0.96 & 0.89 & \textbf{0.95} & \textbf{0.95} \\
GPA\_l1 & \textbf{0.98} & \textbf{0.98} & \textbf{0.97} & 0.93 & 0.92 & 0.93 &  & \textbf{0.98} & \textbf{0.98} & \textbf{0.97} & 0.93 & 0.92 & 0.90 \\
GPA\_lhalf & \textbf{0.98} & 0.96 & 0.95 & 0.93 & 0.91 & 0.86 &  & \textbf{0.98} & 0.97 & 0.96 & 0.93 & 0.90 & 0.87 \\
Varimax & 0.94 & 0.90 & 0.83 & 0.91 & 0.87 & 0.79 &  & 0.97 & 0.94 & 0.89 & \textbf{0.96} & 0.93 & 0.86 \\
\midrule
\multicolumn{14}{c}{Unstructured} \\
\midrule
SparFa-SVD & 0.92 & \textbf{0.96} & \textbf{0.96} & 0.89 & 0.92 & 0.93 &  & 0.92 & 0.96 & 0.96 & 0.87 & 0.93 & 0.93 \\
SparFa-MLE & \textbf{0.94} & \textbf{0.96} & \textbf{0.96} & \textbf{0.93} & \textbf{0.93} & 0.93 &  & 0.94 & \textbf{0.97} & \textbf{0.97} & 0.92 & \textbf{0.95} & \textbf{0.94} \\
$L^1$-rotation & 0.91 & 0.94 & 0.95 & 0.87 & 0.92 & \textbf{0.94} &  & 0.89 & 0.94 & 0.96 & 0.85 & 0.90 & \textbf{0.94} \\
GPA\_l1 & \textbf{0.94} & \textbf{0.96} & \textbf{0.96} & \textbf{0.93} & \textbf{0.93} & 0.93 &  & \textbf{0.95} & \textbf{0.97} & \textbf{0.97} & 0.92 & \textbf{0.95} & \textbf{0.94} \\
GPA\_lhalf & \textbf{0.94} & \textbf{0.96} & 0.95 & 0.92 & 0.92 & 0.90 &  & \textbf{0.95} & \textbf{0.97} & 0.96 & 0.92 & 0.94 & 0.93 \\
Varimax & \textbf{0.94} & 0.92 & 0.88 & 0.92 & 0.90 & 0.85 &  & \textbf{0.95} & 0.95 & 0.92 & \textbf{0.94} & 0.94 & 0.90 \\
\bottomrule
\end{tabular}%
}
\end{table}

\begin{table}[t]
\centering
\small
\caption{Mean MCS over 50 replications at $n = 400$, by structure, factor correlation, and $(k, d)$ pair (where $d \in \{15, 30, 60\}$ for $k \in \{3, 5, 10\}$).
 Best mean per column within each structure panel is in bold.}
\label{tab:kp_mcs_main_N400}
\resizebox{\textwidth}{!}{%
\begin{tabular}{lcccccc c cccccc}
\toprule
Method & \multicolumn{6}{c}{$U[-0.8, 0.8]$} && \multicolumn{6}{c}{$U[0, 1]$} \\
\cline{2-7} \cline{9-14}
 & \multicolumn{3}{c}{Uncorrelated} & \multicolumn{3}{c}{Correlated} && \multicolumn{3}{c}{Uncorrelated} & \multicolumn{3}{c}{Correlated} \\
\cline{2-4} \cline{5-7} \cline{9-11} \cline{12-14}
 & $k=3$ & $k=5$ & $k=10$ & $k=3$ & $k=5$ & $k=10$ && $k=3$ & $k=5$ & $k=10$ & $k=3$ & $k=5$ & $k=10$ \\
\midrule
\multicolumn{14}{c}{Block} \\
\midrule
SparFa-SVD & \textbf{1.00} & \textbf{0.99} & 0.98 & 0.98 & 0.97 & 0.96 &  & \textbf{1.00} & 0.99 & \textbf{0.99} & 0.98 & 0.97 & 0.96 \\
SparFa-MLE & \textbf{1.00} & \textbf{0.99} & 0.98 & 0.98 & 0.97 & 0.96 &  & \textbf{1.00} & 0.99 & \textbf{0.99} & 0.98 & 0.97 & 0.96 \\
$L^1$-rotation & \textbf{1.00} & \textbf{0.99} & \textbf{0.99} & \textbf{0.99} & \textbf{0.99} & \textbf{0.98} &  & \textbf{1.00} & \textbf{1.00} & \textbf{0.99} & \textbf{1.00} & \textbf{0.99} & \textbf{0.98} \\
GPA\_l1 & \textbf{1.00} & \textbf{0.99} & \textbf{0.99} & 0.98 & 0.97 & 0.96 &  & \textbf{1.00} & 0.99 & \textbf{0.99} & 0.98 & 0.97 & 0.96 \\
GPA\_lhalf & \textbf{1.00} & \textbf{0.99} & 0.98 & 0.97 & 0.96 & 0.95 &  & \textbf{1.00} & 0.99 & \textbf{0.99} & 0.97 & 0.96 & 0.95 \\
Varimax & \textbf{1.00} & \textbf{0.99} & \textbf{0.99} & 0.98 & 0.97 & 0.96 &  & \textbf{1.00} & 0.99 & \textbf{0.99} & 0.98 & 0.98 & 0.97 \\
\midrule
\multicolumn{14}{c}{Block+Sparse} \\
\midrule
SparFa-SVD & \textbf{0.99} & \textbf{0.99} & \textbf{0.99} & \textbf{0.96} & 0.96 & 0.96 &  & 0.98 & \textbf{1.00} & \textbf{0.99} & \textbf{0.97} & 0.96 & 0.94 \\
SparFa-MLE & \textbf{0.99} & \textbf{0.99} & \textbf{0.99} & 0.95 & 0.95 & 0.96 &  & \textbf{0.99} & \textbf{1.00} & \textbf{0.99} & 0.95 & 0.95 & 0.91 \\
$L^1$-rotation & 0.96 & 0.97 & 0.98 & \textbf{0.96} & \textbf{0.98} & \textbf{0.97} &  & 0.92 & 0.97 & 0.97 & 0.91 & \textbf{0.97} & \textbf{0.97} \\
GPA\_l1 & \textbf{0.99} & \textbf{0.99} & \textbf{0.99} & \textbf{0.96} & 0.95 & 0.96 &  & \textbf{0.99} & \textbf{1.00} & \textbf{0.99} & 0.95 & 0.95 & 0.92 \\
GPA\_lhalf & \textbf{0.99} & 0.97 & 0.96 & 0.95 & 0.94 & 0.87 &  & \textbf{0.99} & 0.99 & 0.98 & 0.95 & 0.93 & 0.89 \\
Varimax & 0.96 & 0.93 & 0.84 & 0.95 & 0.90 & 0.80 &  & 0.98 & 0.97 & 0.90 & \textbf{0.97} & 0.95 & 0.86 \\
\midrule
\multicolumn{14}{c}{Unstructured} \\
\midrule
SparFa-SVD & 0.89 & 0.97 & \textbf{0.99} & 0.82 & 0.93 & 0.96 &  & 0.86 & 0.97 & \textbf{0.99} & 0.77 & 0.92 & 0.95 \\
SparFa-MLE & \textbf{0.94} & \textbf{0.99} & \textbf{0.99} & \textbf{0.91} & \textbf{0.96} & 0.96 &  & \textbf{0.92} & \textbf{0.99} & \textbf{0.99} & \textbf{0.90} & \textbf{0.97} & \textbf{0.96} \\
$L^1$-rotation & 0.89 & 0.96 & 0.98 & 0.82 & 0.93 & \textbf{0.97} &  & 0.85 & 0.96 & \textbf{0.99} & 0.78 & 0.90 & \textbf{0.96} \\
GPA\_l1 & \textbf{0.94} & \textbf{0.99} & \textbf{0.99} & \textbf{0.91} & \textbf{0.96} & 0.96 &  & \textbf{0.92} & \textbf{0.99} & \textbf{0.99} & 0.89 & 0.96 & \textbf{0.96} \\
GPA\_lhalf & 0.93 & \textbf{0.99} & 0.98 & 0.90 & 0.94 & 0.93 &  & \textbf{0.92} & \textbf{0.99} & \textbf{0.99} & 0.89 & 0.96 & 0.95 \\
Varimax & 0.92 & 0.94 & 0.91 & 0.90 & 0.92 & 0.87 &  & \textbf{0.92} & 0.97 & 0.94 & \textbf{0.90} & 0.95 & 0.92 \\
\bottomrule
\end{tabular}%
}
\end{table}

First, GPA\_l1 and SparFa-MLE provide almost indistinguishable results across most of the simulations settings. There is no clear winner between the two methods. A formal comparison via critical-difference plots \citep{demsar2006}
and pairwise test \citep{benavolietal2016} on the AUC and MCS values across all simulation settings is provided in Section~\ref{s:statcomp}.

Second, SparFa-SVD is close to SparFa-MLE in the Block and Block+Sparse panels under both loading distributions. It underperforms
only in the Unstructured panel with $k = 3$, where its MCS is $0.77$--$0.89$ against $0.90$--$0.94$ for SparFa-MLE.

Third, correlated factors reduce the accuracy of all orthogonal rotations. The $L^1$-rotation method of \citet{freyaldenhoven2025}, whose criterion constrains each column of the rotation to unit
norm but does not enforce orthogonality, attains the best AUC and MCS in most correlated-factor block settings. Varimax shows
a clear decline in the Block+Sparse and Unstructured panels as $k$ grows.

Appendix~\ref{s:companalysis} in the Supplementary Materials reports the computational performance of SparFa. From the same
initial loadings and starting rotation, SparFa is $8$ to $34$ times faster than GPA\_l1 for $k$ between $5$ and $50$.

\subsection{Statistical comparison via critical-difference plots}
\label{s:statcomp}

The results in Tables~\ref{tab:kp_auc_main_N400} and~\ref{tab:kp_mcs_main_N400} indicate that SparFa-MLE and GPA\_l1 perform comparably, with one method slightly outperforming the other depending on the simulation setting.
To synthesize the evidence across the
$72$ simulation settings defined by structure, factor correlation,
factor count, loading distribution, and sample size, we use the
critical-difference (CD) plot, a standard visualization in machine learning
literature for comparing
multiple algorithms over multiple data sets
\citep{demsar2006,garciaherrera2008}.

A CD plot is built in three steps. First, within each of the $N_S=72$
settings, rank the $m=6$ methods so that rank $1$ is the best and tied
ranks are averaged, and compute the mean rank
$\bar{r}_j = N^{-1}_S \sum_{i=1}^{N_S} r_{ij}$ for each method. Second,
display the mean ranks on a horizontal axis with rank $1$ on the
left. Third, connect any group of methods whose pairwise mean-rank
differences are all smaller than a critical threshold by a thick
horizontal bar. Methods joined by such a bar are not statistically
distinguishable.

\begin{figure}[tbp!]
    \centering
    \includegraphics[width=0.95\linewidth]{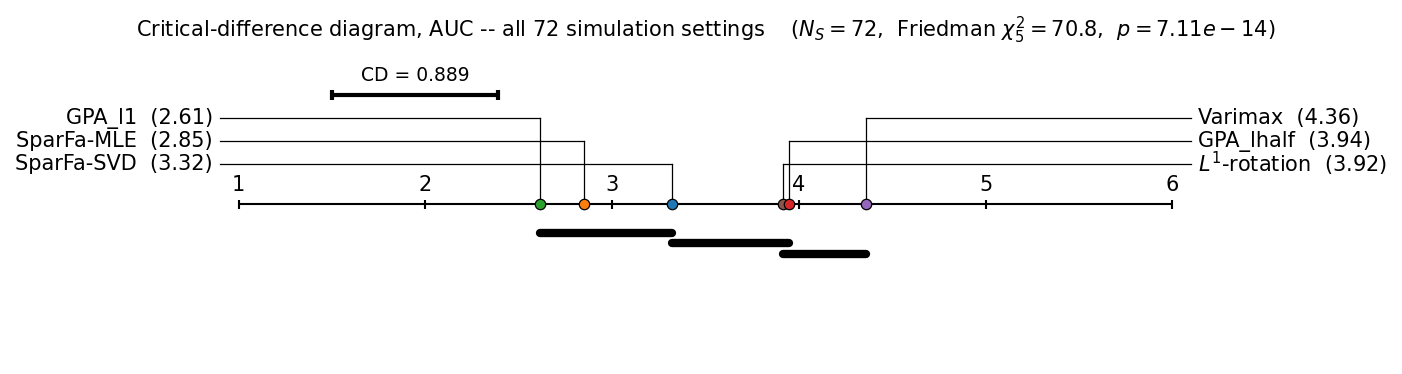}
    \caption{Critical-difference plot for the mean AUC across the
    $N_S = 72$ simulation settings. The Friedman test rejects the global
    null overwhelmingly ($\chi^2_5 = 70.8$,
    $p \approx 7.1 \times 10^{-14}$), and the Nemenyi critical
    difference at $\alpha = 0.05$ is $0.889$.}
    \label{fig:cd_all_auc}
\end{figure}

\begin{figure}[tbp!]
    \centering
    \includegraphics[width=0.95\linewidth]{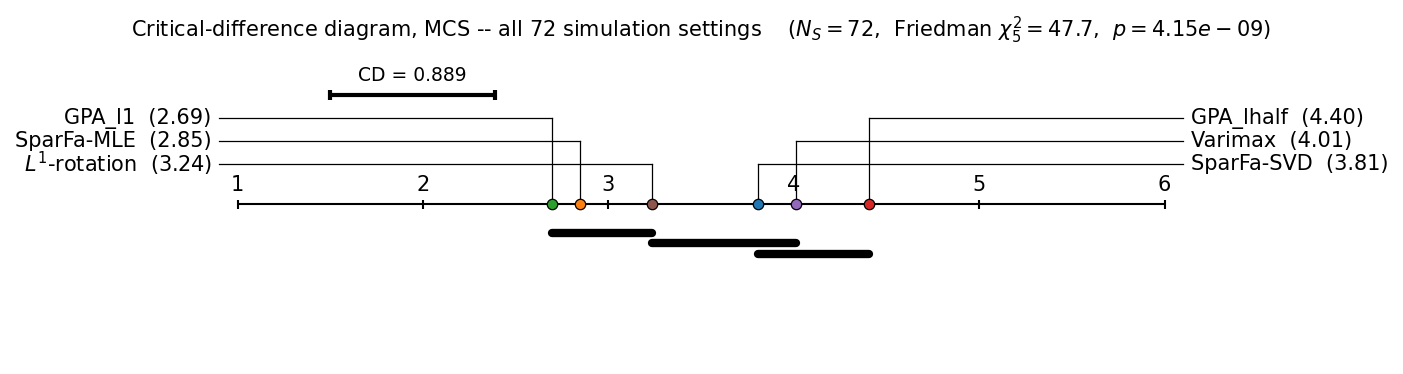}
    \caption{Critical-difference plot for the mean MCS across the
    same $N_S = 72$ simulation settings ($\chi^2_5 = 47.7$,
    $p \approx 4.2 \times 10^{-9}$, $\mathrm{CD} = 0.889$).}
    \label{fig:cd_all_mcs}
\end{figure}

The threshold is obtained from a two-stage non-parametric procedure
\citep{demsar2006}. Under the null that all $m$ methods have the same
mean rank, the Friedman statistic
\[
\chi_F^2 \;=\; \frac{12 N_S}{m(m+1)} \left[
    \sum_{j=1}^m \bar{r}_j^2 - \frac{m(m+1)^2}{4} \right]
\]
is asymptotically $\chi^2$ with $m-1$ degrees of freedom. If the
null is rejected, the Nemenyi all-pairs post-hoc test
classifies two methods as significantly different at level $\alpha$
when their mean-rank gap exceeds the critical difference
$\mathrm{CD} = q_\alpha \sqrt{m(m+1)/(6N_S)}$, where $q_\alpha$ is the
Studentized-range critical value divided by $\sqrt{2}$, tabulated for
example in \citet[Table 5]{demsar2006}. For our setup with $m = 6$
methods and $N_S = 72$ settings at $\alpha = 0.05$, $q_{0.05} = 2.850$
and $\mathrm{CD} = 0.889$. We apply this procedure separately to the
mean AUC and the mean MCS, with each setting summarized by the mean
of the per-replication metric over $50$ replications. The resulting
CD plots appear in
Figures~\ref{fig:cd_all_auc} and~\ref{fig:cd_all_mcs}.

Both figures show a similar pattern. On AUC, GPA\_l1 ($2.61$), SparFa-MLE ($2.85$), and SparFa-SVD ($3.32$) form the leading
non-significance group, and Varimax ($4.36$) has the largest mean rank. On MCS, GPA\_l1 ($2.69$), SparFa-MLE ($2.85$), and
the $L^1$-rotation ($3.24$) form the leading group, and GPA\_lhalf ($4.40$) has the largest mean rank.

\paragraph{Pool-independent pairwise test.}
\citet{benavolietal2016} have pointed out that the Nemenyi mean-rank
post-hoc test is pool-dependent. In particular, its verdict for a specific
pair of algorithms can change when other algorithms are added to or
removed from the experiment, because mean ranks are recomputed each
time the comparison set changes. As a remedy, they recommend testing
a pair of interest with the Wilcoxon signed-rank test or the sign
test applied to the per-setting paired differences, both of which
are pool-independent. Their decision depends only on the two
algorithms being compared. Because GPA\_l1 and SparFa-MLE are the
two methods sharing the leading statistical group in both CD plots,
we report this paired comparison explicitly.

Let $d_i = \mathrm{AUC}^{(i)}_{\text{GPA\_l1}}
            - \mathrm{AUC}^{(i)}_{\text{SparFa-MLE}}$
be the per-setting paired difference, with $i$ indexing the $72$
settings, and define $d_i$ analogously for MCS. We test
$H_0\!: \mathrm{median}(d) = 0$ against a two-sided alternative
using the Wilcoxon signed-rank test, and report the Hodges-Lehmann (HL)
estimate \citep{hodgeslehmann1963} of the median difference as the matching point estimate.
Table~\ref{tab:pairwise_benavoli} collects the results across all
$72$ settings.

\begin{table}[t]
\centering
\small
\caption{Pairwise comparison of GPA\_l1 against
SparFa-MLE across the $72$ simulation settings.}
\label{tab:pairwise_benavoli}
\begin{tabular}{lccc}
\toprule
Metric & HL & Wilcoxon $p$ & $|d| \le 0.01$ \\
\midrule
AUC &  $+0.0000$ & $0.395$  & $98.6\%$ \\
MCS &  $+0.0000$ & $0.724$ & $98.6\%$ \\
\bottomrule
\end{tabular}
\end{table}

The pool-independent pairwise test detects no significant difference between GPA\_l1 and SparFa-MLE on either metric. The HL
estimate of the median paired difference is $0.0000$ on both metrics, and $98.6\%$ of all simulation settings satisfy
$|d| \le 0.01$ on both metrics. For more details, see Appendix~\ref{s:pairwise_benavoli} of the Supplementary Materials.

Reading the two analyses together, the CD plots and the pairwise test give consistent conclusions. GPA\_l1 and SparFa-MLE do not differ significantly,
and both are separated from Varimax and GPA\_lhalf on both metrics, and from the $L^1$-rotation on AUC. Among
the SparFa variants, the MLE initialization is significantly preferable to the SVD one on MCS but not on AUC.

\subsection{Real Data Analysis} \label{s:realdata}

We illustrate SparFa on two real datasets: the Big Five personality test \citep{goldberg1992}
 and the evaluation results of large language models \citep{fourrieretal2024}. A third application, to the stock
 return volatility data of \citet{demirer2018}, is reported in Appendix~\ref{s:bankdata} of the Supplementary Materials.
 In all three analyses, all methods are fitted on the standardized
data. We fit SparFa-SVD, SparFa-MLE, GPA\_l1, and GPA\_lhalf with
$50$ random initializations, and  use the defaults of the R package \texttt{l1rotation} for the $L^1$-rotation. Since the
$L^1$-rotation loadings are identified only up to scale, we scale each column so that the corresponding factor has unit
variance under (\ref{eq:factorcov}). Finally, the loadings for all
methods are reported after a threshold at $0.05$.

\subsubsection{The Big Five personality test} \label{s:big5}

We apply SparFa to the Big Five Factor Markers from the International Personality Item Pool \citep{goldberg1992}, which contains
50 items designed to measure five personality factors: Extraversion (E), Emotional Stability (ES), Agreeableness (A), Conscientiousness (C),
and Intellect/Imagination (I), with 10 items per factor. Responses are on a five-point Likert scale, which we treat as continuous.
Although the Big Five was designed to have a simple structure, cross-loadings are commonly reported in empirical data \citep{gowetal2005},
making it a natural test case for sparse rotation methods.

The dataset is the 2018 release of the IPIP-FFM archive from the Open Psychometrics Project
 \footnote{Available at \url{openpsychometrics.org/_rawdata/}},
the successor of the archive used by \citet{liuetal2023}. The 2018 release does not record respondent sex,
so the male-only subset used in \citet[Section 5]{liuetal2023} cannot be reproduced. To stay close to that
 analysis, we restrict to
respondents from the United Kingdom with a single record per IP address and complete responses, and draw
 a random subsample of size
 $N = 609$ to match the sample size of \citet{liuetal2023}. The number of factors is set to $k = 5$.
Following \citet{liuetal2023},
we post-process the estimated loadings by a column permutation and a sign flip so that the five resulting factors correspond to
the (E, ES, A, C, I) ordering and load positively on a designated positively-keyed reference item per factor.
The results for SparFa-SVD, GPA\_lhalf, Varimax, and the $L^1$-rotation are reported in Appendix~\ref{s:rdcompare_big5} of the Supplementary Materials.

\begin{figure}[t!]
    \centering
    \begin{subfigure}[b]{0.30\textwidth}
        \centering
        \includegraphics[height = 9.5cm]{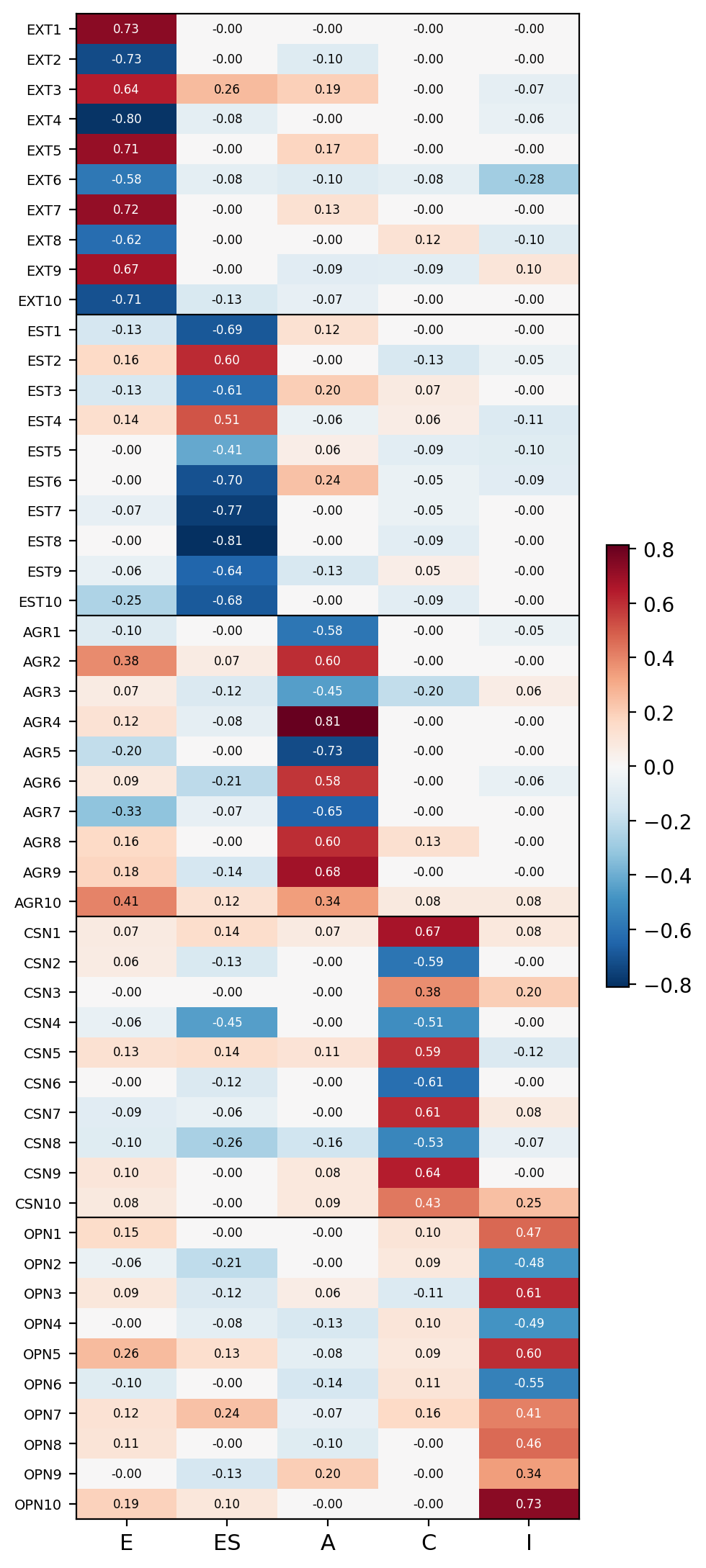}
        \caption{SparFa-MLE loadings.}
        \label{fig:big5_sparfa_loadings}
    \end{subfigure}
    \hfill
    \begin{subfigure}[b]{0.65\textwidth}
        \centering
        \includegraphics[width=\linewidth, height = 9.5cm]{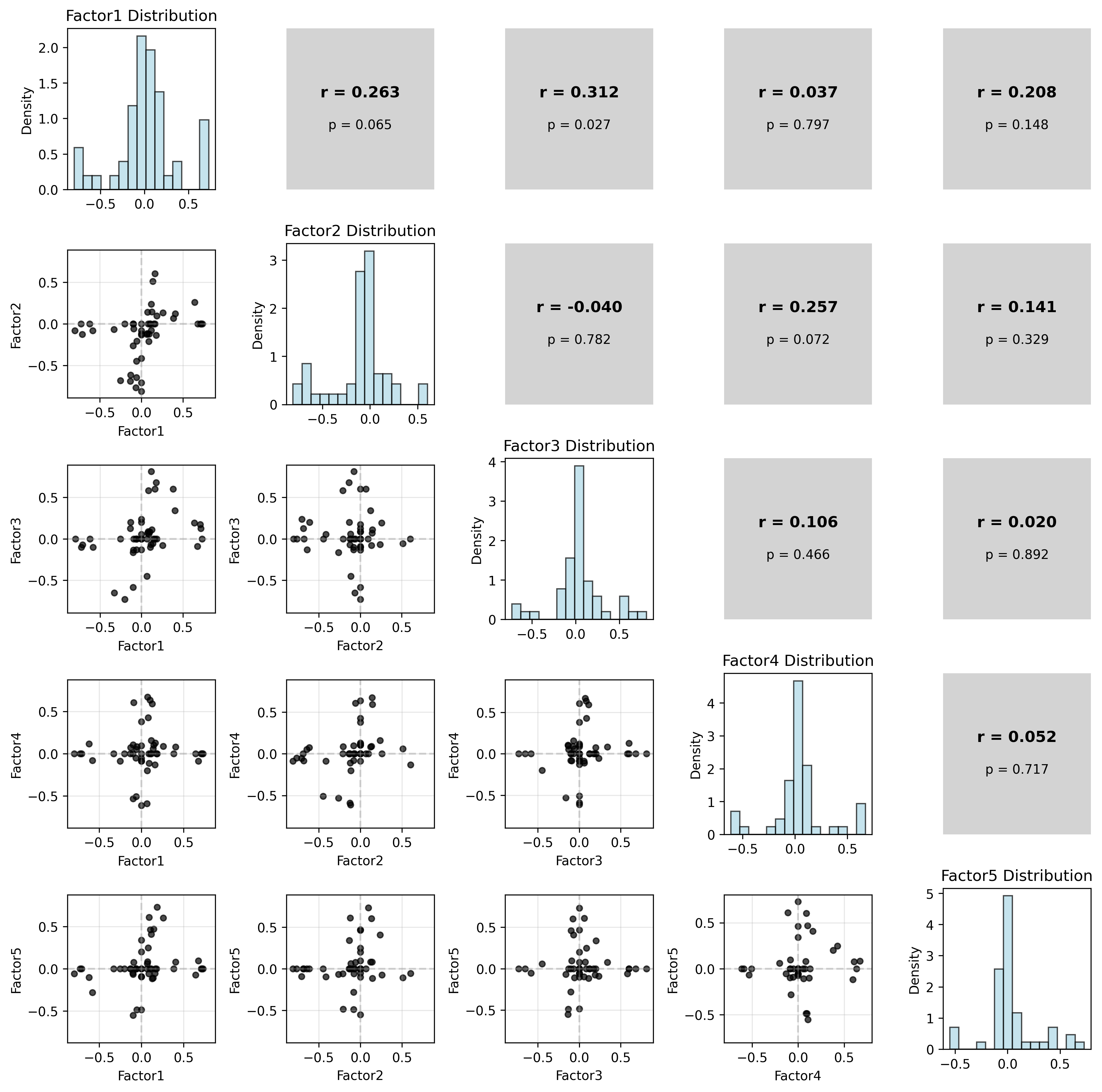}
        \caption{Pairwise SparFa-MLE loadings.}
        \label{fig:big5_sparfa_pairwise}
    \end{subfigure}
    \caption{SparFa-MLE results on the Big Five IPIP-FFM data ($N = 609$, $k = 5$). Loadings are shown with horizontal lines separating the five 10-item blocks (EXT, EST, AGR, CSN, OPN), and columns are aligned to the (E, ES, A, C, I) ordering with the sign pinned by a positively-keyed reference item per factor.}
    \label{fig:big5_sparfa_main}
\end{figure}

\begin{figure}[t!]
    \centering
    \begin{subfigure}[b]{0.30\textwidth}
        \centering
        \includegraphics[height = 9.5cm]{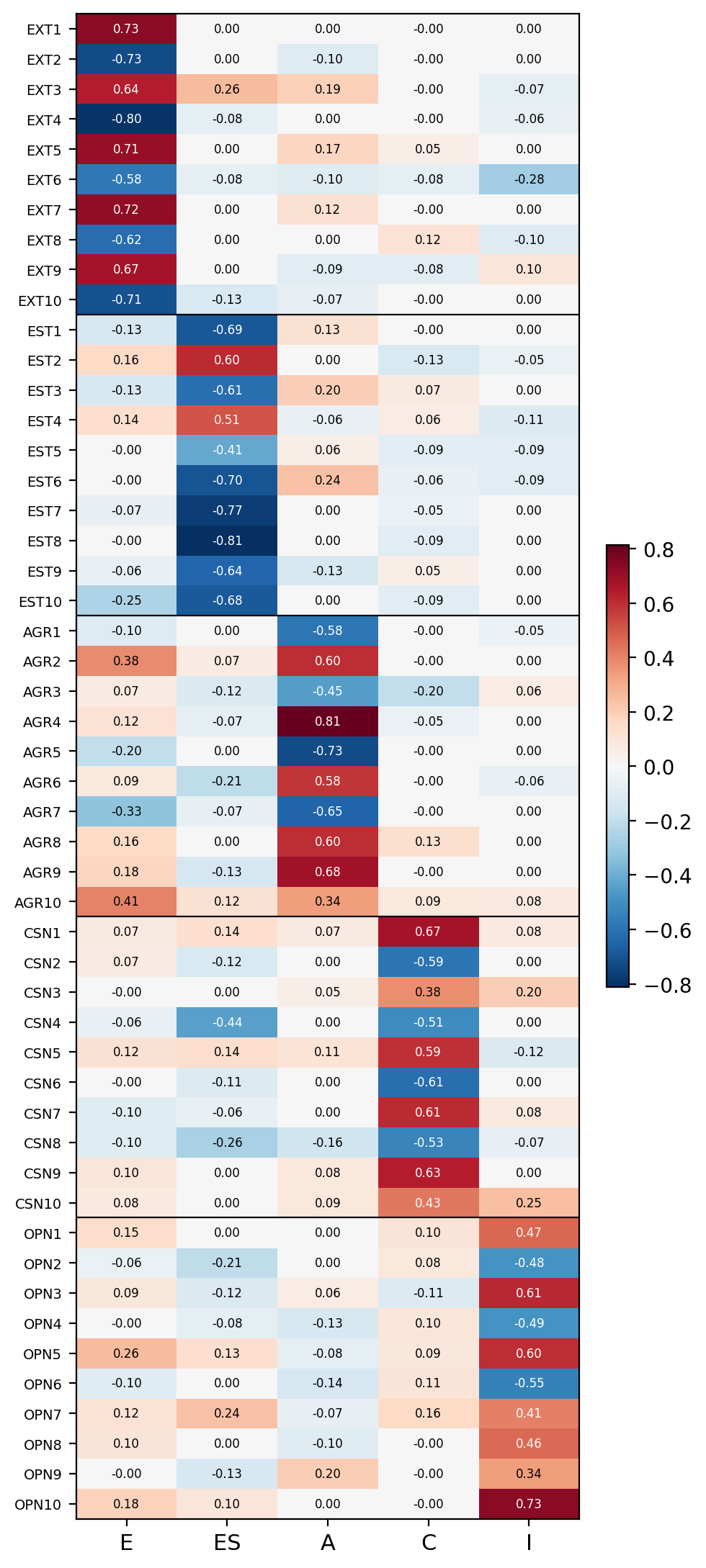}
        \caption{GPA\_l1 loadings.}
        \label{fig:big5_gpa1_loadings}
    \end{subfigure}
    \hfill
    \begin{subfigure}[b]{0.65\textwidth}
        \centering
        \includegraphics[width=\linewidth, height = 9.5cm]{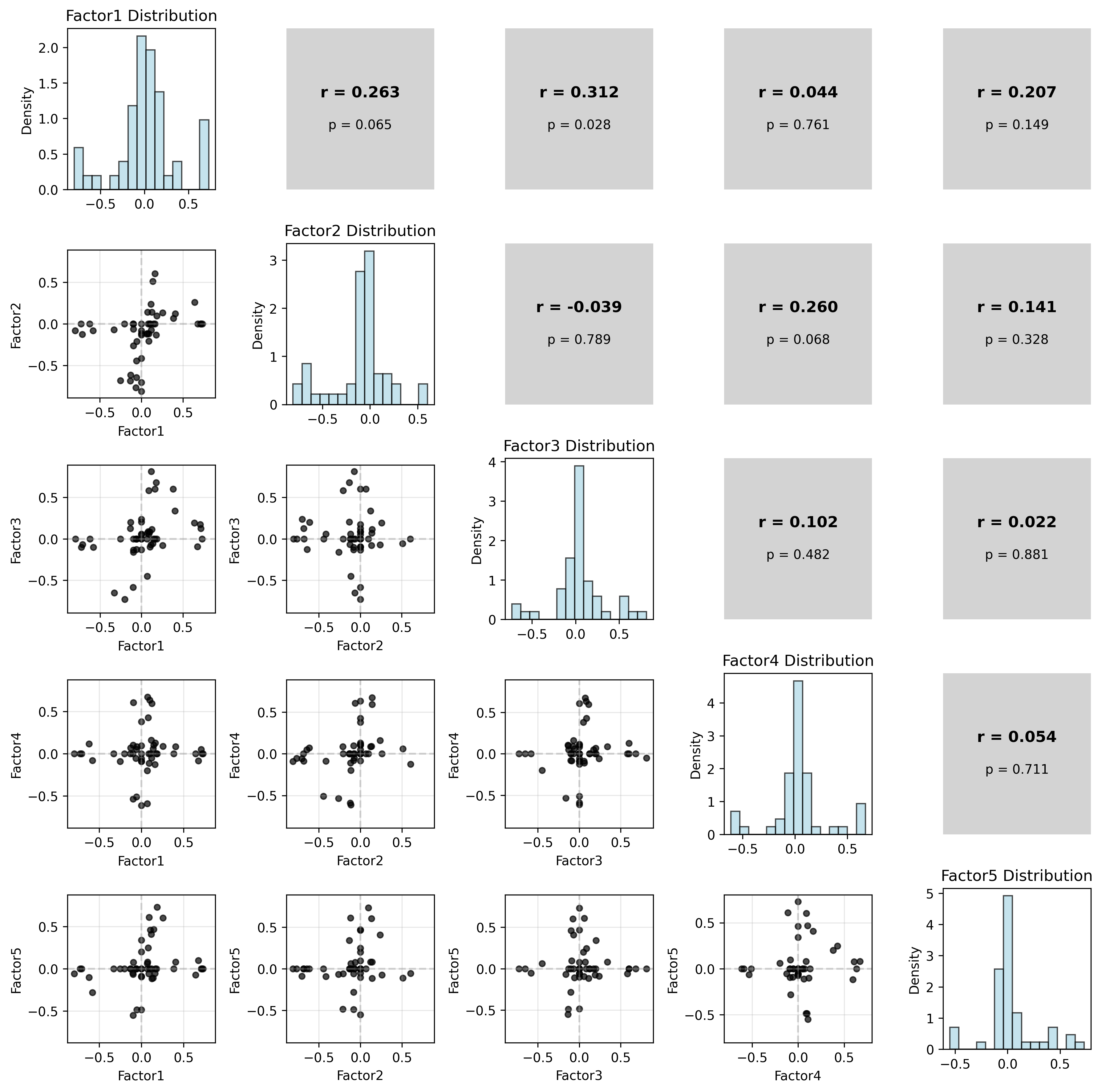}
        \caption{Pairwise GPA\_l1 loadings.}
        \label{fig:big5_gpa1_pairwise}
    \end{subfigure}
    \caption{GPA\_l1 results on the same Big Five IPIP-FFM data, with identical alignment and threshold conventions as Figure~\ref{fig:big5_sparfa_main}.}
    \label{fig:big5_gpa1_main}
\end{figure}

Section~\ref{s:statcomp} identified GPA\_l1 as the only competing method statistically tied with SparFa-MLE on both AUC and MCS, so
it is the natural reference for the SparFa-MLE on this dataset. Figures~\ref{fig:big5_sparfa_main} and \ref{fig:big5_gpa1_main} report the loading matrices and
the pairwise scatter plots of the columns of the loading matrix for SparFa-MLE  and GPA\_l1, respectively.

The two methods deliver almost identical results and the estimated loading matrices each respect the IPIP design. In particular,
the dominant entries fall on the block diagonal, and for both SparFa-MLE and GPA\_l1 all $50$ designed-factor signs match
 the IPIP scoring key.
The pairwise scatter plots show
comparable radial-streak patterns and weak correlations \citep{rohezeng2023}.

\subsubsection{Abilities of large language models (LLMs)} \label{s:llm}

Large language models (LLMs) can perform many tasks found in human intelligence tests,
such as defining words, performing calculations, and verbal reasoning \citep{ilicgignac2024}.
Their abilities are measured by a few benchmarks, which are sets
of items with known correct answers. \citet{gignacszodorai2024} note that a benchmark plays the
role of a test in
psychology, and that a collection of benchmarks resembles an intelligence test made of subtests,
each measuring a
different aspect of cognitive ability. The results of thousands of LLMs on the same benchmarks
are publicly available
and show substantial individual differences \citep{ilicgignac2024}. These data have the same form
as the Big Five
data, with models in place of respondents and subtests in place of items.

In humans, scores on diverse measures of intellectual ability correlate positively \citep{spearman1904}, a pattern known as the positive manifold \citep{jensen1998}.
A factor analysis of such scores yields a general factor, psychometric $g$, with positive
loadings
on all tests, together with group factors for broad abilities
\citep{carroll1993}.
In the LLM evaluation literature,
\citet{gignacszodorai2024} define artificial general intelligence in the same way, as the shared
variance in the scores of artificial intelligence systems, and propose to test for it by
a factor analysis of the
scores of many systems on a diverse set of tests.
Several studies report a positive manifold in the scores of LLMs
\citep{burnelletal2023, ilicgignac2024} and a general factor that accounts for most of the variance
\citep{ilicgignac2024, ruanetal2024}.
Factor and principal component scores of LLMs are also used to predict performance on more complex tasks, such as
agent tasks and code completion \citep{ruanetal2024, maiapoloetal2025}. Beyond the general factor, the remaining
factors of LLM scores are only partly interpretable \citep{haznitramaetal2026}. A sparse loading matrix identifies the
few subtests that define each factor, making the LLM benchmarks a natural test case for sparse rotation methods.

We apply SparFa to the Open LLM Leaderboard v2 \citep{fourrieretal2024}, which contains $39$ subtests from six
benchmarks designed to measure different abilities. Reasoning is measured by 24 subtests of BBH \citep{suzgunetal2022}
and three of MuSR \citep{spragueetal2023}, mathematics by seven subtests of MATH \citep{hendrycksetal2021},
graduate-level science by three subtests of GPQA \citep{reinetal2023}, knowledge by MMLU-Pro \citep{wangetal2024},
and instruction following by IFEval \citep{zhouetal2023}. Each score is the proportion of correct answers, which we
transform to the logit scale and treat as continuous. To keep the logits finite, we truncate the proportions to
$[0.005, 0.995]$ before the transform, which changes $0.7\%$ of the scores.

The dataset contains the results of 4,512 openly available LLMs submitted to the Leaderboard between June 2024 and
March 2025.\footnote{Available at \url{huggingface.co/datasets/open-llm-leaderboard/results}} We restrict to models
above the chance level on MMLU-Pro (accuracy at least $0.15$, chance level about $0.10$), and remove one model flagged
by the Leaderboard and 44 models with duplicate scores, which yields $n = 3{,}888$ models.

In contrast to the Big Five analysis of the previous subsection, the number of factors in this example is unknown.
We use  the ScreeNOT approach of \citet{donohoetal2023}  and the parallel analysis of \citet{horn1965},
common in psychology, to obtain the number of factors. Both methods yield four factors.
 Additional analysis shows that the
data has a dominant leading eigenvalue that accounts for $57.7\%$ of the total variance, with a leading eigenvector that
is all-positive across the $39$ subtests and has absolute cosine similarity $0.98$ with the all-ones vector. This agrees with the general factor reported for LLMs by \citet{ilicgignac2024}.

\begin{figure}[t!]
    \centering
    \includegraphics[width=\linewidth]{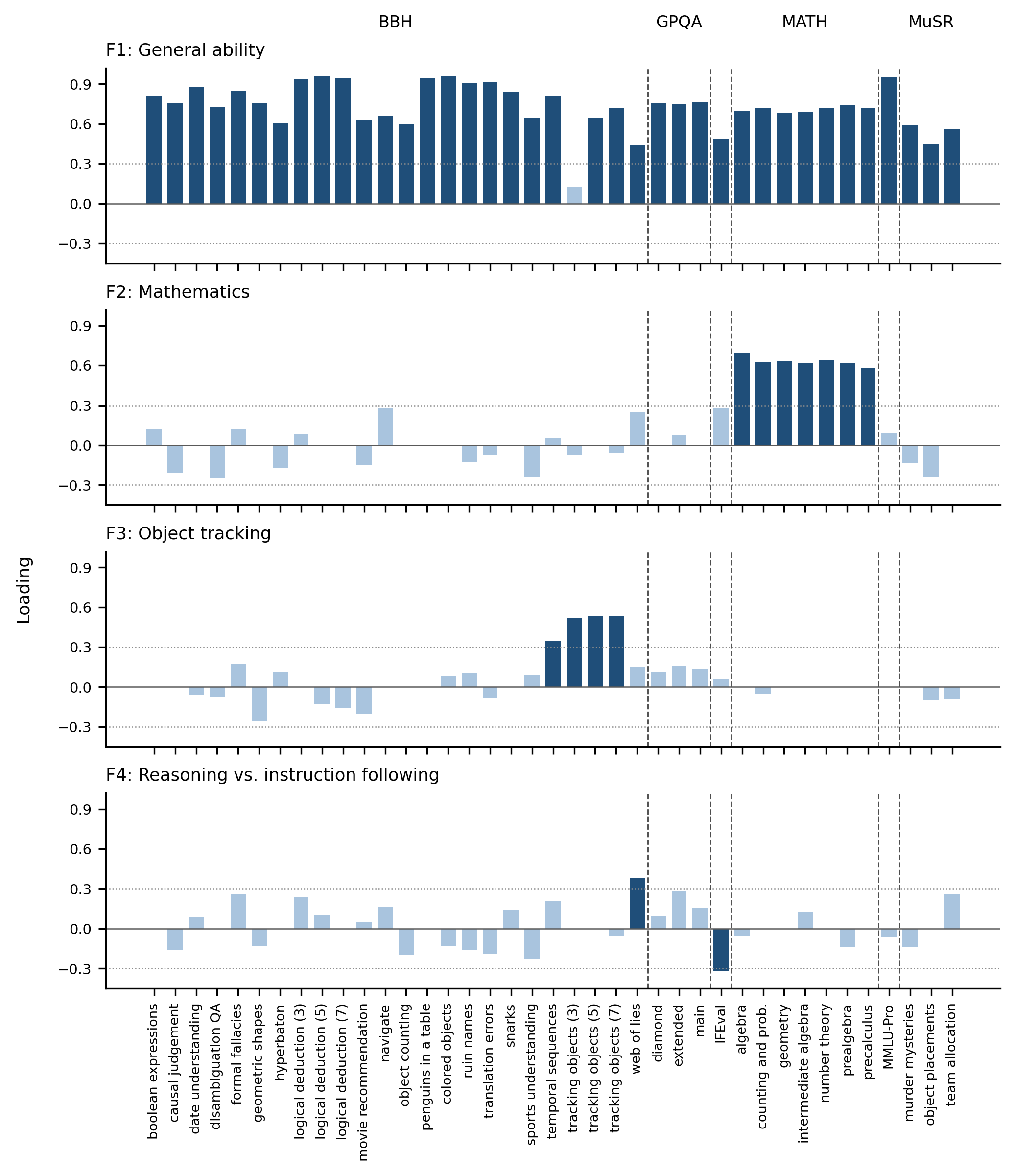}
    \caption{SparFa-MLE results on the LLM evaluations. Loadings of magnitude
    at least $0.3$ are shown in the darker shade.}
    \label{fig:llm_sparfa_main}
\end{figure}

Figure~\ref{fig:llm_sparfa_main} displays the SparFa-MLE loadings.
The comparison with SparFa-SVD, GPA\_l1, GPA\_lhalf, Varimax, and the
$L^1$-rotation is relegated to Appendix~\ref{s:rdcompare_llm} of the Supplementary Materials. As with the Big Five
data, SparFa-MLE and GPA\_l1 deliver almost identical results.

It can be seen  that the first SparFa-MLE factor (F1 in Figure~\ref{fig:llm_sparfa_main}) is a general factor that
loads positively on every one of the $39$ subtests. It accounts for $55.6\%$ of the variance and absorbs the common
direction into a single factor.

The remaining three factors are sparse, and their dominant entries fall on single
benchmarks or tasks. For example, F2 accounts for $8.7\%$ of the variance and has loadings of magnitude at least $0.3$ only on the
seven MATH subtests ($0.58$ to $0.69$). F3 ($3.3\%$) loads on the three BBH subtests that track objects through a
sequence of swaps ($0.52$ to $0.53$) and on BBH temporal sequences ($0.35$). Finally, F4 ($2.4\%$) contrasts BBH web of lies
($0.38$) with IFEval ($-0.32$).

\section{Discussion and Concluding Remarks} \label{s:discussion}

We have developed SparFa, a coordinate descent algorithm that minimizes the
$L^p$ rotation criterion $\|\bU R\|_p^p$, $0 < p \le 1$, directly on the
manifold of orthogonal matrices $\mathcal{O}(k)$. The method iterates over
coordinate pairs $(i,j)$ and updates the rotation along a planar (Givens)
direction. Lemma~\ref{l:fmin} replaces the
line search of \citet{shalitchechik2014} with a closed-form solution of the
per-pair non-smooth subproblem on a finite list of candidate angles. Because
every iterate is produced by a Givens rotation, orthogonality is maintained
exactly rather than restored later by projection, and the non-differentiability of
the $L^p$ loss is handled analytically rather than through smoothing or
finite differencing. Theorem~\ref{th:convergence} shows that every cluster
point of the iterates that satisfies Assumption~\ref{as:unique} is a coordinate-wise
minimum, which is not necessarily a local minimum, since the $L^p$ criterion is not differentiable.
Across various simulation settings, our numerical experiment shows that SparFa and the GPA\_l1 of
\citet{liuetal2023} do not differ significantly, and
 both separate from Varimax on both metrics, and from the $L^1$-rotation on AUC.

Our work opens up some natural questions for future studies.
Perhaps the most natural direction for future work is to relax orthogonality
and allow the rotated factors to be correlated, moving from orthogonal to
oblique rotation. Correlated factors are common in applied work and
often yield more interpretable solutions \citep{browne2001}. We limit
ourselves here to sketching why the coordinate-descent approach of this paper
might extend to that setting.

\subsection{Computational issues with oblique rotations}
In the standard oblique formulation \citep{browne2001, jennrich2006}, the
orthogonal rotation $R$ is replaced by a nonsingular matrix $T$ with
unit-length columns, giving rotated loadings and an implied factor correlation
\begin{equation} \label{eq:obliqueobj}
\Lambda = \bU\, T^{-'}, \qquad \Phi = T^{'} T, \qquad
\operatorname{diag}(\Phi) = I_k,
\end{equation}
so that the sparse-rotation problem becomes
$\min_{T} \|\bU\, T^{-'}\|_p^p$ subject to
$\operatorname{diag}(T^{\top}T) = I_k$. Our orthogonal problem \eqref{eq:l1} is
the special case $\Phi = I_k$, recovered when $T$ is orthogonal. The feasible
set is the oblique manifold of matrices with unit-norm columns, a
product of unit spheres whose Riemannian geometry is well-studied and for which
optimization algorithms are available
\citep{absilgallivan2006, boumal2023}.

The coordinate-descent approach seems to be possible to extend since the $L^p$ criterion is separable across the rows of the loading
matrix, which we exploited in Lemma~\ref{l:fmin}. Interestingly, this
separability does not depend on orthogonality. An iteration that updates one pair of
factors at a time therefore remains conceptually available, with the Givens rotation at each step replaced by a non-orthogonal planar
transformation since the factors need no longer be uncorrelated.

Such a method would also fill a gap in the literature. Oblique rotation over
this manifold has classically been solved by gradient projection
\citep{jennrich2006}.
Algorithms that update
one factor at a time also exist for oblique rotation \citep{jennrichsampson1966, browne2001}, but to our knowledge an exact
pairwise minimizer of the $L^p$ criterion, as in Lemma~\ref{l:fmin}, is not available for oblique rotation.

There are several open questions with such an algorithm, which we leave for future research. The oblique manifold is not a Lie group, so the exact
closed-form step that the exponential map supplies on $\mathcal{O}(k)$ is no
longer available \citep{boumal2023}. The convergence guarantee of
Theorem~\ref{th:convergence} would have to be re-established for the new
geometry. We regard \eqref{eq:obliqueobj}, together with these questions, as a
promising basis for future work that would bring the manifold coordinate-descent
viewpoint of this paper to the oblique criteria of \citet{liuetal2023}.

\subsection{Statistical inference and future directions} \label{s:futurestat}

Similar to other rotation methods, the statistical behavior of the rotated estimator is inherited from that of the initial
estimator $\bU$ when the population criterion has a minimizer that is unique up to permutation and sign changes of the
columns, as in condition~C1 of \citet{liuetal2023}, and the algorithm attains this minimizer. Theorem~\ref{th:convergence}
guarantees only a coordinate-wise minimum, and the second condition rests on the multi-start approach.
Beyond consistency, however, two
statistical questions are left open for future research.

First, model selection and uncertainty quantification. We currently
recover the sparsity pattern by thresholding the rotated loadings and do
not attach confidence statements to individual entries. The $L^p$ framework of
\citet{liuetal2023} provides model-selection consistency and asymptotically
valid post-selection confidence intervals for the non-smooth criterion, and
adapting that machinery to the orthogonally-constrained SparFa estimator, most
plausibly through a bootstrap that remains valid under non-smoothness, is a
natural next step. Second, the quality of the coordinate-wise minima.
Theorem~\ref{th:convergence} guarantees a coordinate-wise minimum but not
global optimality, and our reliance on multi-start initialization is currently
justified empirically. Characterizing
when a coordinate-wise minimum coincides with an interpretable sparse
solution, would further strengthen
the multi-start recommendation.

 \section{Supplementary Materials}
The Supplementary Materials contain the proofs, an illustration of (\ref{eq:rowexpand}),
additional simulation results, and the comparison with the other methods on the three real datasets.

\if0\blind
{

} \fi

\printbibliography

\clearpage
\begin{center}
  {\LARGE\bf Supplementary Materials}
\end{center}
\AddToHook{env/table/begin}{\spacingset{1}}
\AddToHook{env/figure/begin}{\spacingset{1}}
\setcounter{figure}{0}
\renewcommand{\thefigure}{\Alph{figure}}
\renewcommand{\theHfigure}{supp.\arabic{figure}}
\setcounter{table}{0}
\renewcommand{\thetable}{\Alph{table}}
\renewcommand{\theHtable}{supp.\arabic{table}}
\renewcommand{\qedsymbol}{$\blacksquare$}
\appendix

\section{Proofs} \label{s:proofs}

\subsection{Proof of Lemma~\ref{l:fmin}} \label{a:lemma1proof}

\noindent
\textbf{Proof of part (a).}  Recall that, for $p \in (0, 1]$, our goal is to minimize  the function $$f_p(\theta) = |a\cos(\theta) + b\sin(\theta)|^p + |-a\sin(\theta) + b\cos(\theta)|^p,$$ where $a$ and $b$ are not both zero.

\noindent
Using a well-known trigonometric identity, for the first term:
\begin{equation}
a\cos(\theta) + b\sin(\theta) = \sqrt{a^2 + b^2}\sin(\theta + \beta),
\end{equation}
 where $\beta = \operatorname{atan2}(a, b)$, that is, $\sin(\beta) = \frac{a}{\sqrt{a^2 + b^2}}$ and $\cos(\beta) = \frac{b}{\sqrt{a^2 + b^2}}$.

\noindent
For the second term, noting that $-\sin(\theta) = \cos(\theta + \pi/2)$ and $\cos(\theta) = \sin(\theta + \pi/2)$:
\begin{equation}
-a\sin(\theta) + b\cos(\theta) = \sqrt{a^2 + b^2}\cos(\theta + \beta).
\end{equation}

\noindent
Therefore:
\begin{equation}
f_p(\theta) = (a^2 + b^2)^{p/2} \left(|\sin(\theta + \beta)|^p + |\cos(\theta + \beta)|^p\right)
\end{equation}

\noindent
Let $\phi = \theta + \beta$ and $h_p(\phi) = |\sin\phi|^p + |\cos\phi|^p$, which is periodic with period $\pi/2$ due to the absolute values. On $[0, \pi/2]$, where $\sin\phi$ and $\cos\phi$ are non-negative, $h_p(\phi) = \sin^p\phi + \cos^p\phi$.

We claim $h_p$ is concave on $[0, \pi/2]$.
Note that for any twice-differentiable function $u$ with $u'' = -u$ and $u > 0$,
\begin{equation} \label{eq:concave-a}
(u^p)'' = p\,u^{p-2}\left[(p-1)(u')^2 - u^2\right] \le 0,
\end{equation}
since $u^{p-2} > 0$ and $p - 1 \le 0$. Applying this to $u = \sin\phi$ and $u = \cos\phi$ on $(0, \pi/2)$ (each satisfies $u'' = -u$) shows that $\sin^p\phi$ and $\cos^p\phi$ are concave on $(0, \pi/2)$, and so is their sum.
 Thus, $h_p$ is
concave.

Since a concave function on a closed interval attains its minimum at an endpoint,
\begin{equation}
\min_{\phi \in [0, \pi/2]} h_p(\phi) = \min\{h_p(0), h_p(\pi/2)\} = 1,
\end{equation}
attained at $\phi = 0$ and $\phi = \pi/2$. By periodicity, $h_p$ attains its minimum value $1$ when $\phi = z\pi/2$ for any $z \in \mathbb{Z}$.
Thus, the minimum of $f_p(\theta)$ is:
\begin{equation}
\min_{\theta} f_p(\theta) =  (a^2 + b^2)^{p/2},
\end{equation}
and this minimum is achieved when $\theta + \beta = z\pi/2$, giving:
\begin{equation}
\theta^* = \frac{z\pi}{2} - \beta,
\end{equation}

\noindent
Since $\beta = \operatorname{atan2}(a, b)$, we obtain:
\begin{equation}
\theta^* = \frac{z\pi}{2} - \operatorname{atan2}\left(a,b\right), \quad z \in \mathbb{Z}.
\end{equation}

\noindent
\textbf{Proof of part (b).} Throughout, write $a_m := (\bU R)_{mi}$ and
$b_m := (\bU R)_{mj}$, $m = 1, \dots, d$, so that
$f_m^{(p)}(\theta) = |a_m \cos\theta + b_m \sin\theta|^p
+ |-a_m \sin\theta + b_m \cos\theta|^p$ in (\ref{eq:rowexpand}). We first show that $F_p$ has period $\pi/2$.
Let $x_m(\theta) = a_m \cos\theta + b_m \sin\theta$ and $y_m(\theta) = -a_m \sin\theta + b_m \cos\theta$,
so $f_m^{(p)}(\theta) = |x_m(\theta)|^p + |y_m(\theta)|^p$. Using $\cos(\theta + \pi/2) = -\sin\theta$
and $\sin(\theta + \pi/2) = \cos\theta$, direct substitution gives $x_m(\theta + \pi/2) = y_m(\theta)$
and $y_m(\theta + \pi/2) = -x_m(\theta)$,
so $f_m^{(p)}(\theta + \pi/2) = |y_m(\theta)|^p + |-x_m(\theta)|^p = f_m^{(p)}(\theta)$.
Summing over $m$ gives $F_p(\theta + \pi/2) = F_p(\theta)$, so the global minimum of $F_p$
on $\mathbb{R}$ is attained on $[0, \pi/2)$.

By direct computation, the kinks of $f_m^{(p)}$, namely the angles at which $x_m(\theta)$ or $y_m(\theta)$
vanishes, lie at $\theta = z\pi/2 - \operatorname{atan2}(a_m, b_m)$ for $z \in \mathbb{Z}$. By part (a), this is also
 the set of minimizers of $f_m^{(p)}$. These kinks are spaced exactly $\pi/2$ apart, so exactly one of them
lies in $[0, \pi/2)$, and $F_p = \sum_m f_m^{(p)}$ has at most $d$ kinks in this interval.

Between consecutive kinks (where $x_m(\theta) = 0$ or $y_m(\theta) = 0$)  the signs $\sigma_m := \mathrm{sign}(x_m(\theta)) \in \{\pm 1\}$ and $\tau_m := \mathrm{sign}(y_m(\theta)) \in \{\pm 1\}$ of the absolute-value arguments at row $m$ are constant from Intermediate Value Theorem. Thus, on each smooth region the absolute values can be dropped and $f_m^{(p)}(\theta) = (\sigma_m x_m(\theta))^p + (\tau_m y_m(\theta))^p$. Since $x_m'' = -x_m$ and $y_m'' = -y_m$, the bound (\ref{eq:concave-a}) applied with $u = \sigma_m x_m$ and $u = \tau_m y_m$ shows that each term is concave on the region. Hence $F_p$, a sum of concave functions, is concave there. The minimum of a concave function on a closed interval is attained at an endpoint of the interval, that is, at a kink. Combining over all regions, the global minimum of $F_p$ on $[0, \pi/2)$ is attained at one of the $d$ kink angles, completing the proof of (b).

In the special case $p = 1$, both terms are linear in $x_m$ and $y_m$, so the absolute values can be dropped on each smooth region and $F_1$ collapses there to the single sinusoid
\begin{equation} \label{eq:ABform-app}
A \cos\theta + B \sin\theta, \qquad A = \sum_{m=1}^{d} (\sigma_m a_m + \tau_m b_m), \qquad B = \sum_{m=1}^{d} (\sigma_m b_m - \tau_m a_m),
\end{equation}
a structure exploited by the $O(d)$-per-pair evaluation of Appendix~\ref{a:piecewise}.

\subsection{Efficient evaluation of the kink candidates} \label{a:piecewise}
This appendix details the per-pair evaluation of the kink candidates from
Lemma~\ref{l:fmin}(b) for the $L^p$ criterion, $0 < p \le 1$, when applied to (\ref{eq:thetamin}), i.e., with $a_m = (\bU R)_{mi}$
and $b_m = (\bU R)_{mj}$ for $m = 1, \dots, d$. By Lemma~\ref{l:fmin}(b), $F_p$ has period $\pi/2$
 and its global minimum on $[0, \pi/2)$ is attained at one of at most $d$ kink angles, for every $p \in (0, 1]$.
The kinks of $f_m^{(p)}$ are spaced exactly $\pi/2$ apart, so each row contributes exactly one
 kink to $[0, \pi/2)$, independently of $p$, given explicitly by
\begin{equation} \label{eq:kinks}
\theta_m^{\star} = \big(-\operatorname{atan2}(a_m, b_m)\big) \bmod (\pi/2) \;\in\; [0, \pi/2), \qquad m = 1, \dots, d.
\end{equation}

A direct evaluation of $F_p$ at a single angle from its definition costs $O(d)$. For general $p \in (0, 1]$ the global minimizer is therefore obtained by evaluating $F_p$ at each of the at most $d$ candidates (\ref{eq:kinks}) and retaining the smallest value, at a per-pair cost of $O(d^2)$; no sorting is required. Because the summands $|x_m(\theta)|^p + |y_m(\theta)|^p$ share no common closed form across rows when $p \neq 1$, no running aggregate reduces the per-candidate cost below $O(d)$, so the incremental scheme below does not extend beyond $p = 1$.

In the special case $p = 1$, all at most $d$ candidates can instead be evaluated in $O(d)$ total operations post-sort, using the piecewise-sinusoidal structure of $F_1$ derived in the proof of Lemma~\ref{l:fmin}(b): between consecutive kinks $F_1(\theta) = A\cos\theta + B\sin\theta$ with the region-dependent $A, B$ in (\ref{eq:ABform-app}), and crossing a single kink flips exactly one of the signs $\sigma_m$ or $\tau_m$, leaving the other $2d - 1$ unchanged. The algorithm is:
\begin{enumerate}
\item Sort the $d$ kink angles $\{\theta_m^{\star}\}_{m=1}^{d}$ in $O(d \log d)$ time.
\item Initialize the signs $\sigma_m, \tau_m$ at $\theta = 0$ and the running sums $A, B$
from (\ref{eq:ABform-app}) in $O(d)$.
\item Traverse the sorted kinks in order. When $\sigma_m$ flips, update $A \mapsto A + 2\sigma_m^{\text{new}}a_m$ and $B \mapsto B + 2\sigma_m^{\text{new}} b_m$ in $O(1)$.
When $\tau_m$ flips, update $A \mapsto A + 2\tau_m^{\text{new}} b_m$ and $B \mapsto B - 2\tau_m^{\text{new}} a_m$ in $O(1)$. Here $\sigma_m^{\text{new}}, \tau_m^{\text{new}}$ denote the post-flip signs.
\item At each kink, evaluate $F_1(\theta_m^{\star}) = A \cos\theta_m^{\star} + B \sin\theta_m^{\star}$
in $O(1)$ from the current $A, B$ (using continuity of $F_1$ at the kink), and update the running minimum.
\end{enumerate}
The per-pair cost of this $p = 1$ scheme is $O(d \log d)$, dominated by the sort; the incremental traversal itself is $O(d)$.
 Summing over all $k(k-1)/2$ pairs, the per-sweep cost is $O(k^2d^2)$ for general $p \in (0, 1]$ and $O(k^2d)$ up to a logarithmic factor for $p = 1$.

\subsection{Proof of Theorem~\ref{th:convergence}} \label{a:theorem1proo}
The proof consists of several lemmas that
\begin{enumerate}
    \item Establish that the values of $f$ at the iterates are non-increasing and converge.
    \item Show that there exists a converging subsequence $R^{(t_j)}$.
    \item Finally, we show that any cluster point that satisfies Assumption~\ref{as:unique} is a coordinate-wise minimum.
\end{enumerate}

To describe the updates within an iteration, let $P_1, \dots, P_K$, $K = k(k-1)/2$, denote the pairs $(i, j)$,
$1 \le i < j \le k$, in the order used by Algorithm~\ref{alg:sparfa}, and write $G(P_s, \theta) = G(i, j, \theta)$ for
$P_s = (i, j)$. In iteration $t$, let $R^{(t,0)} = R^{(t)}$ and
$$R^{(t,s)} = R^{(t,s-1)}\, G(P_s, \theta_{t,s}), \qquad s = 1, \dots, K,$$
where $\theta_{t,s} \in (-\pi/4, \pi/4]$ is the angle $\theta^{*}$ computed in the $s$-th update. Thus,
$R^{(t,K)} = R^{(t+1,0)}$ and when context is clear we write $R^{(t+1)}$. Note that
$G(P, \theta + \pi/2) = G(P, \theta)\, G(P, \pi/2)$ and that $G(P, \pi/2)$ is a signed permutation matrix, so that
$f\big(R G(P, \theta + \pi/2)\big) = f\big(R G(P, \theta)\big)$.

\begin{lemma} \label{l:lemma1}
    The sequence $\{f(R^{(t,s)})\}$ generated by the Algorithm~\ref{alg:sparfa}, ordered by $t$ and then by $s$, is bounded and non-increasing
    $$f(R^{(t,s)}) \leq f(R^{(t,s-1)}).$$
\end{lemma}
\begin{proof}
    Each coordinate update solves the exact one-dimensional optimization $\theta_{t,s} = \argmin f\big(R^{(t,s-1)}G(P_s, \theta)\big)$.
    Since $\theta \mapsto f(R^{(t,s-1)}G(P_s,\theta))$ is continuous and periodic with period $\pi/2$ (Lemma~\ref{l:fmin}(b)), the minimum exists and is attained in $(-\pi/4, \pi/4]$, and it is also the minimum over all $\theta$, i.e.
    \begin{equation} \label{eq:monotone}
        f(R^{(t,s)}) = f\big(R^{(t,s-1)}G(P_s, \theta_{t,s})\big) \leq f\big(R^{(t,s-1)}G(P_s,0)\big) = f(R^{(t,s-1)}).
    \end{equation}
    Moreover, for all $R$, $f(R) = \|\bU R\|_p^p \geq 0$ and from (\ref{eq:monotone}) $f(R^{(t,s)}) \leq f(R^{(0)})$.
    Thus, from Monotone Convergence Theorem the sequence $\{f(R^{(t,s)})\}$ converges to some $f^{*}$.
\end{proof}

\begin{lemma} \label{l:lemma2}
    There exists a subsequence $\{R^{(t_j)}\}$ that converges to some $R^{*} \in \mathcal{O}(k)$.
\end{lemma}
\begin{proof}
    Since $\mathcal{O}(k)$ is a closed and bounded subset of $\mathbb{R}^{k \times k}$ \citep{boumal2023}, it is
    compact by Heine-Borel theorem. Thus, from  Bolzano-Weierstrass theorem the result follows.
\end{proof}

\begin{lemma} \label{l:lemma3}
    Any cluster point $R^{*}$ of the sequence $\{R^{(t)}\}$ that satisfies Assumption~\ref{as:unique} is a coordinate-wise minimum.
\end{lemma}
\begin{proof}
Let $R^{*}$ be a cluster point that satisfies Assumption~\ref{as:unique}, and let $\{t_j\}$ be a subsequence with
$R^{(t_j)} \to R^{*}$. The goal is to show that $f(R^{*}) \le f(R^{*}G(P_s, \theta))$ for every $\theta$ and every
$s = 1, \dots, K$. The main challenge is that, within an iteration, the pair $P_s$ is not updated at $R^{(t_j)}$
but at the intermediate iterate $R^{(t_j, s-1)}$. In Step~1 we define the limits of these intermediate iterates.
Steps~2 and~3 show that each of them is a minimizer along the next pair. Step~4 uses Assumption~\ref{as:unique}
to show that all of them are equal to $R^{*}$, and Step~5 concludes the proof.

\textit{Step 1 (limits within an iteration).} The vectors $(\theta_{t_j,1}, \dots, \theta_{t_j,K})$ lie in the
compact set $[-\pi/4, \pi/4]^{K}$. From Bolzano--Weierstrass theorem, there is a subsequence along which they
converge to some $(\bar\theta_1, \dots, \bar\theta_K) \in [-\pi/4, \pi/4]^{K}$. To simplify notation, we denote
this subsequence again by $\{t_j\}$. Along it we still have $R^{(t_j)} \to R^{*}$. Define
$$\bar R_0 = R^{*}, \qquad \bar R_s = \bar R_{s-1}\, G(P_s, \bar\theta_s), \quad s = 1, \dots, K.$$
We show by induction on $s$ that $R^{(t_j,s)} \to \bar R_s$ for $s = 0, \dots, K$. For $s = 0$,
$R^{(t_j,0)} = R^{(t_j)} \to R^{*} = \bar R_0$. Let $s \ge 1$ and suppose that the claim holds for $s - 1$, that is,
$R^{(t_j,s-1)} \to \bar R_{s-1}$. Then, since $\theta_{t_j,s} \to \bar\theta_s$ and $\theta \mapsto G(P_s, \theta)$
is continuous, $R^{(t_j,s)} = R^{(t_j,s-1)} G(P_s, \theta_{t_j,s}) \to \bar R_{s-1} G(P_s, \bar\theta_s) = \bar R_s$.
Thus, $\bar R_s$ is the limit of the iterate after the $s$-th update of the iteration. In general, $\bar R_s$ may
differ from $R^{*}$.

\textit{Step 2 (all limits have the same value of $f$).} By Lemma~\ref{l:lemma1}, the sequence
$\{f(R^{(t,s)})\}$ converges to $f^{*}$, and for fixed $s$ the values $f(R^{(t_j,s)})$, $j = 1, 2, \dots$, form a
subsequence of it. Hence, from the continuity of $f$,
\begin{equation} \label{eq:limvalue}
f(\bar R_s) = \lim_{j \to \infty} f(R^{(t_j,s)}) = f^{*}, \qquad s = 0, \dots, K.
\end{equation}

\textit{Step 3 (each limit is a minimizer along the next pair).} Fix $s \in \{1, \dots, K\}$. In the $s$-th update
of iteration $t_j$, the angle $\theta_{t_j,s}$ minimizes $\theta \mapsto f(R^{(t_j,s-1)} G(P_s, \theta))$ over all
$\theta$ (see the proof of Lemma~\ref{l:lemma1}). Thus, for every fixed $\theta$,
$$f(R^{(t_j,s)}) \le f\big(R^{(t_j,s-1)} G(P_s, \theta)\big).$$
Letting $j \to \infty$ and using the continuity of $f$ and (\ref{eq:limvalue}), we obtain
\begin{equation} \label{eq:limmin}
f^{*} \le f\big(\bar R_{s-1} G(P_s, \theta)\big) \quad \text{for every } \theta.
\end{equation}
Let $\varphi_s(\theta) = f(\bar R_{s-1} G(P_s, \theta))$. From (\ref{eq:limvalue}) and (\ref{eq:limmin}), the
minimum value of $\varphi_s$ is $f^{*}$, and it is attained at two angles:
\begin{itemize}
    \item at $\theta = 0$, since $\varphi_s(0) = f(\bar R_{s-1}) = f^{*}$;
    \item at $\theta = \bar\theta_s$, since $\varphi_s(\bar\theta_s) = f(\bar R_{s-1} G(P_s, \bar\theta_s)) = f(\bar R_s) = f^{*}$.
\end{itemize}
Without further assumptions, these two minimizers can be different, and then $\bar R_s \ne \bar R_{s-1}$.

\textit{Step 4 (Assumption~\ref{as:unique} gives $\bar R_s = R^{*}$).} We show by induction that $\bar R_s = R^{*}$
for $s = 0, \dots, K$. For $s = 0$, this holds by definition. Let $s \ge 1$ and suppose that the claim holds for
$s - 1$, that is, $\bar R_{s-1} = R^{*}$. Then $\varphi_s(\theta) = f(R^{*} G(P_s, \theta))$, and by Step~3 both $0$
and $\bar\theta_s$ minimize it. This is where Assumption~\ref{as:unique} is used. Write
$\bar\theta_s = \psi_s + z\pi/2$, where $\psi_s \in [0, \pi/2)$ and $z$ is an integer. Since $\varphi_s$ has period
$\pi/2$, $\varphi_s(\psi_s) = \varphi_s(\bar\theta_s) = f^{*}$. Thus, $0$ and $\psi_s$ both minimize $\varphi_s$ on
$[0, \pi/2)$, and from Assumption~\ref{as:unique} $\psi_s = 0$. Hence, $\bar\theta_s = z\pi/2$ is a multiple of
$\pi/2$. Since $\bar\theta_s \in [-\pi/4, \pi/4]$ and the only multiple of $\pi/2$ in this interval is $0$, we have
$\bar\theta_s = 0$. Therefore, $G(P_s, \bar\theta_s) = I_k$ and $\bar R_s = \bar R_{s-1} = R^{*}$.

\textit{Step 5 (conclusion).} By Step~4, $\bar R_{s-1} = R^{*}$ for every $s = 1, \dots, K$. Then
(\ref{eq:limmin}), together with $f(R^{*}) = f^{*}$ from (\ref{eq:limvalue}), gives
$$f(R^{*}) \le f\big(R^{*} G(P_s, \theta)\big) \quad \text{for every } \theta \text{ and } s = 1, \dots, K.$$
Since $P_1, \dots, P_K$ are all the pairs, $R^{*}$ is a coordinate-wise minimum.

Assumption~\ref{as:unique} is used only in Step~4. For $s = 1$, we have $\bar R_0 = R^{*}$ by definition, so
Step~3 alone shows that $R^{*}$ is a minimizer along $P_1$. In particular, when $k = 2$ there is only one pair and
the assumption is not needed.
\end{proof}

Finally, we are ready to prove Theorem~\ref{th:convergence}.
\begin{proof}
Lemma~\ref{l:lemma1} establishes that $\{f(R^{(t)})\}$ is monotonically
    non-increasing and bounded below by $0$, so $f(R^{(t)}) \to f^{*}$ for some
    $f^{*} \geq 0$. Lemma~\ref{l:lemma2} establishes the existence of a cluster
    point $R^{*} \in \mathcal{O}(k)$ via compactness and Bolzano--Weierstrass.
    For any cluster point $R^{*}$ with $R^{(t_j)} \to R^{*}$ along a subsequence,
    continuity of $f$ gives
    $f(R^{*}) = \lim_{j \to \infty} f(R^{(t_j)}) = f^{*}$.
    Lemma~\ref{l:lemma3} establishes that every cluster point that satisfies
    Assumption~\ref{as:unique} is a coordinate-wise minimum.
\end{proof}

\subsection{Proof of Remark~\ref{r:random}} \label{a:random}
For a pair $P$, let
\begin{equation*}
\Delta_P(R) = f(R) - \min_{\theta} f\big(RG(P,\theta)\big) \ge 0, \qquad D(R) = \sum_{P} \Delta_P(R),
\end{equation*}
where the sum is over all $K$ pairs. Thus, $R$ is a coordinate-wise minimum if and only if $D(R) = 0$. Since $(R, \theta) \mapsto f(RG(P,\theta))$ is continuous and, from Lemma~\ref{l:fmin}(b), $\theta$ can be restricted to the compact interval $[0, \pi/2]$, the function $\Delta_P$, and hence $D$, is continuous on $\mathcal{O}(k)$.

Let $P_t$ denote the pair chosen at step $t$, so that $f(R^{(t+1)}) = f(R^{(t)}) - \Delta_{P_t}(R^{(t)})$. Since $P_t$ is chosen uniformly and independently of the previous choices,
\begin{equation*}
E\big[f(R^{(t+1)}) \,\big|\, R^{(0)}, \dots, R^{(t)}\big] = f(R^{(t)}) - \frac{1}{K} D(R^{(t)}).
\end{equation*}
Taking expectations and summing over $t = 0, \dots, T$ gives
\begin{equation*}
\frac{1}{K}\sum_{t=0}^{T} E\big[D(R^{(t)})\big] = f(R^{(0)}) - E\big[f(R^{(T+1)})\big] \le f(R^{(0)}),
\end{equation*}
since $f \ge 0$. Thus, from Monotone Convergence Theorem, $E\big[\sum_{t \ge 0} D(R^{(t)})\big] \le K f(R^{(0)}) < \infty$, so that $\sum_{t \ge 0} D(R^{(t)}) < \infty$ and $D(R^{(t)}) \to 0$ with probability one. Let $R^{*}$ be a cluster point with $R^{(t_j)} \to R^{*}$. From the continuity of $D$, $D(R^{*}) = \lim_{j \to \infty} D(R^{(t_j)}) = 0$, that is, $R^{*}$ is a coordinate-wise minimum.

For the Gauss--Southwell rule, $P_t$ maximizes $\Delta_P(R^{(t)})$ over $P$, so that
\begin{equation*}
f(R^{(t)}) - f(R^{(t+1)}) = \max_{P} \Delta_P(R^{(t)}) \ge \frac{1}{K} D(R^{(t)}).
\end{equation*}
Summing over $t$ gives $\sum_{t \ge 0} D(R^{(t)}) \le K f(R^{(0)})$, and the same argument applies without probability.

\section{Illustration of (\ref{eq:rowexpand})}
\begin{figure}[htbp!]
    \centering
    \includegraphics[width = 0.7\linewidth, height = 7.5cm]{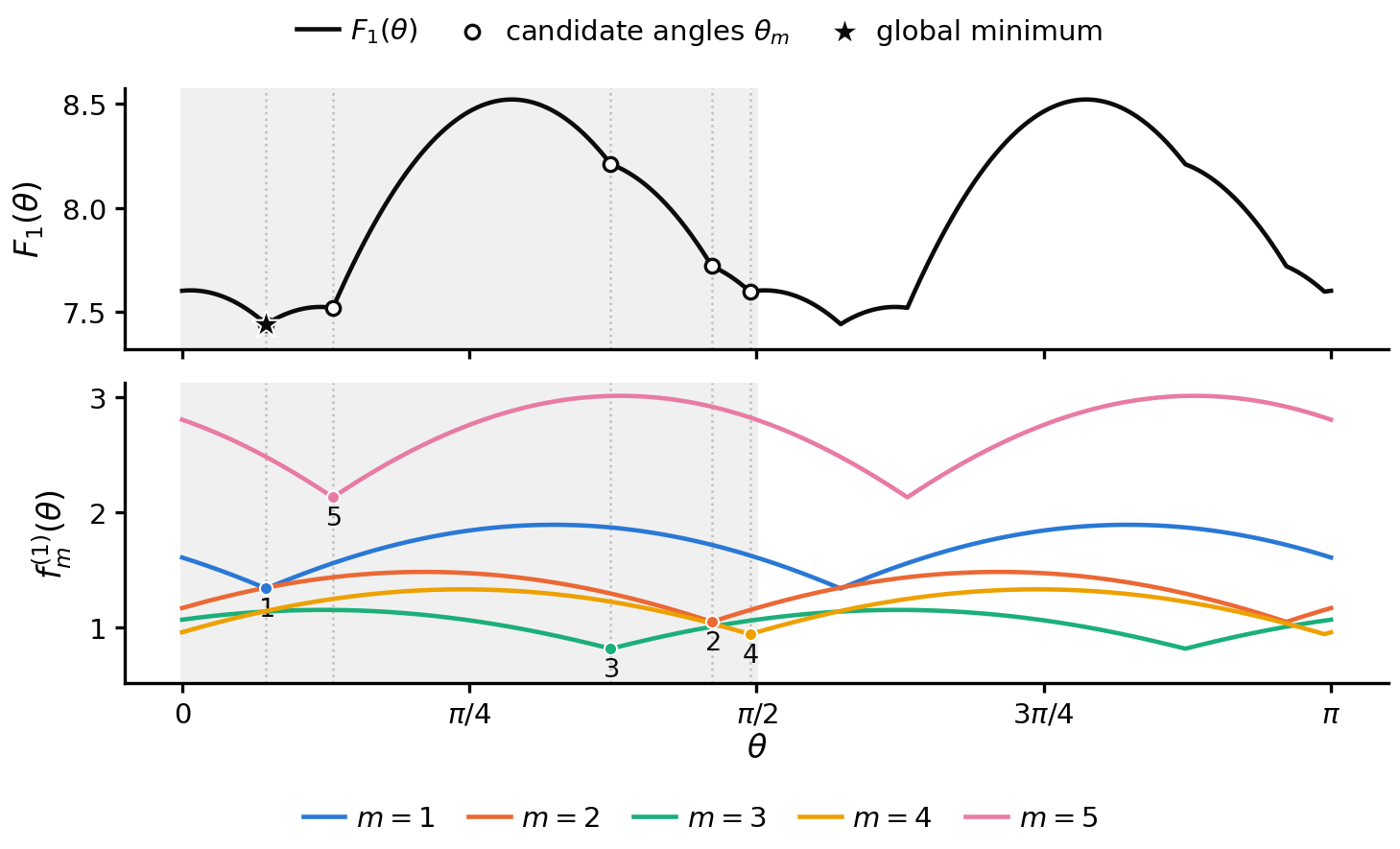}

    \caption{Illustration of (\ref{eq:rowexpand}) with a toy example.}
    \label{fig:phiplot}
\end{figure}

In this section, we illustrate (\ref{eq:rowexpand}) and Lemma~\ref{l:fmin} with a toy example for $p = 1$ and $d = 5$ rows,
where the pairs $(a_m, b_m)$, $m = 1, \dots, 5$, are drawn from the standard normal distribution. Figure~\ref{fig:phiplot}
shows the summands $f_m^{(1)}$ (bottom panel) and their sum $F_1$ (top panel) on $[0, \pi]$, which covers two periods of
length $\pi/2$. The shaded region is the interval $[0, \pi/2)$ of Lemma~\ref{l:fmin}(b).

Each summand $f_m^{(1)}$ has period $\pi/2$ and attains its minimum $(a_m^2 + b_m^2)^{1/2}$ at a single point $\theta_m$
in $[0, \pi/2)$, marked by a dot, as stated in Lemma~\ref{l:fmin}(a). The points $\theta_1, \dots, \theta_5$, marked by the
vertical dotted lines, are the kinks of $F_1$ in $[0, \pi/2)$ and the candidate angles of Lemma~\ref{l:fmin}(b). Between
consecutive candidate angles $F_1$ is concave, so its minimum over $[0, \pi/2)$ is attained at one of them. In this example
the global minimum is $F_1(\theta_1) = 7.443$ at $\theta_1 = 0.230$, marked by the star. Evaluating $F_1$ at the $d = 5$
candidate angles therefore gives the exact minimizer, which is the update $\theta^*$ of Algorithm~\ref{alg:sparfa} for the
pair $(i, j)$.

\section{Additional simulation results} \label{s:addsim}
\subsection{Full simulation results across both sample sizes} \label{s:fullsim}

This appendix reports the complete simulation results across both sample sizes $n \in \{400, 800\}$, both loading distributions
 $U[-0.8, 0.8]$ and $U[0, 1]$, and both metrics (mean MCS and mean AUC). Tables~\ref{tab:kp_mcs_sym} and~\ref{tab:kp_auc_sym}
report the symmetric-loadings regime, and Tables~\ref{tab:kp_mcs_asym} and~\ref{tab:kp_auc_asym} report the asymmetric-loadings regime.
Section~\ref{s:numresults} of the main paper reports the $n = 400$ configuration of these tables, and the patterns at $n = 800$ are quantitatively similar.

\begin{table}[t]
\centering
\small
\caption{Mean MCS under the $U[-0.8, 0.8]$ regime. Non-zero loadings drawn from $U[-0.8, 0.8]$, $(k, d) \in \{(3, 15), (5, 30), (10, 60)\}$. Best cell mean per column is in bold.}
\label{tab:kp_mcs_sym}
\resizebox{\textwidth}{!}{%
\begin{tabular}{lcccccc c cccccc}
\toprule
Method & \multicolumn{6}{c}{Uncorrelated factors} && \multicolumn{6}{c}{Correlated factors} \\
\cline{2-7} \cline{9-14}
 & \multicolumn{3}{c}{$n = 400$} & \multicolumn{3}{c}{$n = 800$} && \multicolumn{3}{c}{$n = 400$} & \multicolumn{3}{c}{$n = 800$} \\
\cline{2-4} \cline{5-7} \cline{9-11} \cline{12-14}
 & $k=3$ & $k=5$ & $k=10$ & $k=3$ & $k=5$ & $k=10$ && $k=3$ & $k=5$ & $k=10$ & $k=3$ & $k=5$ & $k=10$ \\
\midrule
\multicolumn{14}{c}{Block} \\
\midrule
SparFa-SVD & \textbf{1.00} & \textbf{0.99} & 0.98 & \textbf{1.00} & \textbf{1.00} & \textbf{0.99} &  & 0.98 & 0.97 & 0.96 & 0.98 & 0.98 & 0.97 \\
SparFa-MLE & \textbf{1.00} & \textbf{0.99} & 0.98 & \textbf{1.00} & \textbf{1.00} & \textbf{0.99} &  & 0.98 & 0.97 & 0.96 & 0.97 & 0.97 & 0.96 \\
$L^1$-rotation & \textbf{1.00} & \textbf{0.99} & \textbf{0.99} & \textbf{1.00} & \textbf{1.00} & \textbf{0.99} &  & \textbf{0.99} & \textbf{0.99} & \textbf{0.98} & \textbf{1.00} & \textbf{1.00} & \textbf{0.99} \\
GPA\_l1 & \textbf{1.00} & \textbf{0.99} & \textbf{0.99} & \textbf{1.00} & \textbf{1.00} & \textbf{0.99} &  & 0.98 & 0.97 & 0.96 & 0.97 & 0.97 & 0.96 \\
GPA\_lhalf & \textbf{1.00} & \textbf{0.99} & 0.98 & \textbf{1.00} & \textbf{1.00} & \textbf{0.99} &  & 0.97 & 0.96 & 0.95 & 0.97 & 0.96 & 0.95 \\
Varimax & \textbf{1.00} & \textbf{0.99} & \textbf{0.99} & \textbf{1.00} & \textbf{1.00} & \textbf{0.99} &  & 0.98 & 0.97 & 0.96 & 0.98 & 0.98 & 0.97 \\
\midrule
\multicolumn{14}{c}{Block+Sparse} \\
\midrule
SparFa-SVD & \textbf{0.99} & \textbf{0.99} & \textbf{0.99} & \textbf{0.99} & \textbf{0.99} & \textbf{1.00} &  & \textbf{0.96} & 0.96 & 0.96 & \textbf{0.96} & 0.97 & 0.97 \\
SparFa-MLE & \textbf{0.99} & \textbf{0.99} & \textbf{0.99} & \textbf{0.99} & \textbf{0.99} & \textbf{1.00} &  & 0.95 & 0.95 & 0.96 & \textbf{0.96} & 0.96 & 0.96 \\
$L^1$-rotation & 0.96 & 0.97 & 0.98 & 0.96 & 0.98 & 0.99 &  & \textbf{0.96} & \textbf{0.98} & \textbf{0.97} & 0.95 & \textbf{0.98} & \textbf{0.98} \\
GPA\_l1 & \textbf{0.99} & \textbf{0.99} & \textbf{0.99} & \textbf{0.99} & \textbf{0.99} & 0.99 &  & \textbf{0.96} & 0.95 & 0.96 & \textbf{0.96} & 0.96 & 0.96 \\
GPA\_lhalf & \textbf{0.99} & 0.97 & 0.96 & \textbf{0.99} & 0.98 & 0.96 &  & 0.95 & 0.94 & 0.87 & 0.95 & 0.93 & 0.88 \\
Varimax & 0.96 & 0.93 & 0.84 & 0.96 & 0.93 & 0.84 &  & 0.95 & 0.90 & 0.80 & 0.94 & 0.91 & 0.80 \\
\midrule
\multicolumn{14}{c}{Unstructured} \\
\midrule
SparFa-SVD & 0.89 & 0.97 & \textbf{0.99} & 0.90 & 0.98 & \textbf{0.99} &  & 0.82 & 0.93 & 0.96 & 0.86 & 0.95 & 0.97 \\
SparFa-MLE & \textbf{0.94} & \textbf{0.99} & \textbf{0.99} & \textbf{0.94} & \textbf{0.99} & \textbf{0.99} &  & \textbf{0.91} & \textbf{0.96} & 0.96 & \textbf{0.92} & \textbf{0.97} & 0.97 \\
$L^1$-rotation & 0.89 & 0.96 & 0.98 & 0.89 & 0.97 & \textbf{0.99} &  & 0.82 & 0.93 & \textbf{0.97} & 0.85 & 0.96 & \textbf{0.98} \\
GPA\_l1 & \textbf{0.94} & \textbf{0.99} & \textbf{0.99} & \textbf{0.94} & \textbf{0.99} & \textbf{0.99} &  & \textbf{0.91} & \textbf{0.96} & 0.96 & \textbf{0.92} & \textbf{0.97} & 0.97 \\
GPA\_lhalf & 0.93 & \textbf{0.99} & 0.98 & \textbf{0.94} & \textbf{0.99} & \textbf{0.99} &  & 0.90 & 0.94 & 0.93 & \textbf{0.92} & 0.95 & 0.95 \\
Varimax & 0.92 & 0.94 & 0.91 & 0.93 & 0.94 & 0.91 &  & 0.90 & 0.92 & 0.87 & \textbf{0.92} & 0.92 & 0.88 \\
\bottomrule
\end{tabular}%
}
\end{table}

\begin{table}[t]
\centering
\small
\caption{Mean MCS under the $U[0, 1]$ regime. Non-zero loadings drawn from $U[0, 1]$, $(k, d) \in \{(3, 15), (5, 30), (10, 60)\}$. Best cell mean per column is in bold.}
\label{tab:kp_mcs_asym}
\resizebox{\textwidth}{!}{%
\begin{tabular}{lcccccc c cccccc}
\toprule
Method & \multicolumn{6}{c}{Uncorrelated factors} && \multicolumn{6}{c}{Correlated factors} \\
\cline{2-7} \cline{9-14}
 & \multicolumn{3}{c}{$n = 400$} & \multicolumn{3}{c}{$n = 800$} && \multicolumn{3}{c}{$n = 400$} & \multicolumn{3}{c}{$n = 800$} \\
\cline{2-4} \cline{5-7} \cline{9-11} \cline{12-14}
 & $k=3$ & $k=5$ & $k=10$ & $k=3$ & $k=5$ & $k=10$ && $k=3$ & $k=5$ & $k=10$ & $k=3$ & $k=5$ & $k=10$ \\
\midrule
\multicolumn{14}{c}{Block} \\
\midrule
SparFa-SVD & \textbf{1.00} & 0.99 & \textbf{0.99} & \textbf{1.00} & \textbf{1.00} & \textbf{0.99} &  & 0.98 & 0.97 & 0.96 & 0.98 & 0.97 & 0.97 \\
SparFa-MLE & \textbf{1.00} & 0.99 & \textbf{0.99} & \textbf{1.00} & \textbf{1.00} & \textbf{0.99} &  & 0.98 & 0.97 & 0.96 & 0.97 & 0.97 & 0.96 \\
$L^1$-rotation & \textbf{1.00} & \textbf{1.00} & \textbf{0.99} & \textbf{1.00} & \textbf{1.00} & \textbf{0.99} &  & \textbf{1.00} & \textbf{0.99} & \textbf{0.98} & \textbf{1.00} & \textbf{1.00} & \textbf{0.99} \\
GPA\_l1 & \textbf{1.00} & 0.99 & \textbf{0.99} & \textbf{1.00} & \textbf{1.00} & \textbf{0.99} &  & 0.98 & 0.97 & 0.96 & 0.97 & 0.97 & 0.96 \\
GPA\_lhalf & \textbf{1.00} & 0.99 & \textbf{0.99} & \textbf{1.00} & \textbf{1.00} & \textbf{0.99} &  & 0.97 & 0.96 & 0.95 & 0.97 & 0.96 & 0.96 \\
Varimax & \textbf{1.00} & 0.99 & \textbf{0.99} & \textbf{1.00} & \textbf{1.00} & \textbf{0.99} &  & 0.98 & 0.98 & 0.97 & 0.98 & 0.98 & 0.97 \\
\midrule
\multicolumn{14}{c}{Block+Sparse} \\
\midrule
SparFa-SVD & 0.98 & \textbf{1.00} & \textbf{0.99} & \textbf{0.99} & \textbf{1.00} & \textbf{1.00} &  & \textbf{0.97} & 0.96 & 0.94 & \textbf{0.97} & 0.96 & 0.95 \\
SparFa-MLE & \textbf{0.99} & \textbf{1.00} & \textbf{0.99} & \textbf{0.99} & \textbf{1.00} & \textbf{1.00} &  & 0.95 & 0.95 & 0.91 & 0.96 & 0.96 & 0.93 \\
$L^1$-rotation & 0.92 & 0.97 & 0.97 & 0.91 & 0.97 & 0.98 &  & 0.91 & \textbf{0.97} & \textbf{0.97} & 0.91 & \textbf{0.97} & \textbf{0.98} \\
GPA\_l1 & \textbf{0.99} & \textbf{1.00} & \textbf{0.99} & \textbf{0.99} & \textbf{1.00} & \textbf{1.00} &  & 0.95 & 0.95 & 0.92 & 0.95 & 0.95 & 0.93 \\
GPA\_lhalf & \textbf{0.99} & 0.99 & 0.98 & \textbf{0.99} & 0.99 & 0.98 &  & 0.95 & 0.93 & 0.89 & 0.95 & 0.94 & 0.90 \\
Varimax & 0.98 & 0.97 & 0.90 & 0.98 & 0.97 & 0.90 &  & \textbf{0.97} & 0.95 & 0.86 & \textbf{0.97} & 0.95 & 0.88 \\
\midrule
\multicolumn{14}{c}{Unstructured} \\
\midrule
SparFa-SVD & 0.86 & 0.97 & \textbf{0.99} & 0.87 & 0.98 & 0.99 &  & 0.77 & 0.92 & 0.95 & 0.79 & 0.94 & 0.95 \\
SparFa-MLE & \textbf{0.92} & \textbf{0.99} & \textbf{0.99} & \textbf{0.94} & \textbf{1.00} & \textbf{1.00} &  & \textbf{0.90} & \textbf{0.97} & \textbf{0.96} & \textbf{0.92} & \textbf{0.97} & \textbf{0.97} \\
$L^1$-rotation & 0.85 & 0.96 & \textbf{0.99} & 0.87 & 0.97 & 0.99 &  & 0.78 & 0.90 & \textbf{0.96} & 0.79 & 0.94 & \textbf{0.97} \\
GPA\_l1 & \textbf{0.92} & \textbf{0.99} & \textbf{0.99} & 0.93 & \textbf{1.00} & \textbf{1.00} &  & 0.89 & 0.96 & \textbf{0.96} & 0.91 & \textbf{0.97} & \textbf{0.97} \\
GPA\_lhalf & \textbf{0.92} & \textbf{0.99} & \textbf{0.99} & \textbf{0.94} & 0.99 & 0.99 &  & 0.89 & 0.96 & 0.95 & 0.91 & \textbf{0.97} & 0.95 \\
Varimax & \textbf{0.92} & 0.97 & 0.94 & \textbf{0.94} & 0.97 & 0.95 &  & \textbf{0.90} & 0.95 & 0.92 & \textbf{0.92} & 0.95 & 0.92 \\
\bottomrule
\end{tabular}%
}
\end{table}

\begin{table}[t]
\centering
\small
\caption{Mean AUC under the $U[-0.8, 0.8]$ regime. Non-zero loadings drawn from $U[-0.8, 0.8]$, $(k, d) \in \{(3, 15), (5, 30), (10, 60)\}$. Best cell mean per column is in bold.}
\label{tab:kp_auc_sym}
\resizebox{\textwidth}{!}{%
\begin{tabular}{lcccccc c cccccc}
\toprule
Method & \multicolumn{6}{c}{Uncorrelated factors} && \multicolumn{6}{c}{Correlated factors} \\
\cline{2-7} \cline{9-14}
 & \multicolumn{3}{c}{$n = 400$} & \multicolumn{3}{c}{$n = 800$} && \multicolumn{3}{c}{$n = 400$} & \multicolumn{3}{c}{$n = 800$} \\
\cline{2-4} \cline{5-7} \cline{9-11} \cline{12-14}
 & $k=3$ & $k=5$ & $k=10$ & $k=3$ & $k=5$ & $k=10$ && $k=3$ & $k=5$ & $k=10$ & $k=3$ & $k=5$ & $k=10$ \\
\midrule
\multicolumn{14}{c}{Block} \\
\midrule
SparFa-SVD & \textbf{1.00} & \textbf{1.00} & \textbf{1.00} & \textbf{1.00} & \textbf{1.00} & \textbf{1.00} &  & \textbf{1.00} & \textbf{1.00} & \textbf{1.00} & \textbf{1.00} & \textbf{1.00} & \textbf{1.00} \\
SparFa-MLE & \textbf{1.00} & \textbf{1.00} & \textbf{1.00} & \textbf{1.00} & \textbf{1.00} & \textbf{1.00} &  & \textbf{1.00} & \textbf{1.00} & \textbf{1.00} & \textbf{1.00} & \textbf{1.00} & \textbf{1.00} \\
$L^1$-rotation & \textbf{1.00} & \textbf{1.00} & \textbf{1.00} & \textbf{1.00} & \textbf{1.00} & \textbf{1.00} &  & \textbf{1.00} & \textbf{1.00} & \textbf{1.00} & \textbf{1.00} & \textbf{1.00} & \textbf{1.00} \\
GPA\_l1 & \textbf{1.00} & \textbf{1.00} & \textbf{1.00} & \textbf{1.00} & \textbf{1.00} & \textbf{1.00} &  & \textbf{1.00} & \textbf{1.00} & \textbf{1.00} & \textbf{1.00} & \textbf{1.00} & \textbf{1.00} \\
GPA\_lhalf & \textbf{1.00} & \textbf{1.00} & \textbf{1.00} & \textbf{1.00} & \textbf{1.00} & \textbf{1.00} &  & \textbf{1.00} & \textbf{1.00} & \textbf{1.00} & \textbf{1.00} & \textbf{1.00} & \textbf{1.00} \\
Varimax & \textbf{1.00} & \textbf{1.00} & \textbf{1.00} & \textbf{1.00} & \textbf{1.00} & \textbf{1.00} &  & \textbf{1.00} & \textbf{1.00} & \textbf{1.00} & \textbf{1.00} & \textbf{1.00} & \textbf{1.00} \\
\midrule
\multicolumn{14}{c}{Block+Sparse} \\
\midrule
SparFa-SVD & \textbf{0.98} & 0.97 & \textbf{0.97} & \textbf{0.99} & \textbf{0.98} & \textbf{0.98} &  & 0.94 & 0.93 & 0.93 & \textbf{0.95} & 0.94 & 0.94 \\
SparFa-MLE & \textbf{0.98} & 0.97 & \textbf{0.97} & \textbf{0.99} & \textbf{0.98} & \textbf{0.98} &  & 0.93 & 0.92 & 0.93 & 0.93 & 0.94 & 0.94 \\
$L^1$-rotation & 0.95 & 0.96 & 0.96 & 0.95 & 0.97 & 0.97 &  & \textbf{0.95} & \textbf{0.96} & \textbf{0.95} & \textbf{0.95} & \textbf{0.97} & \textbf{0.97} \\
GPA\_l1 & \textbf{0.98} & \textbf{0.98} & \textbf{0.97} & \textbf{0.99} & \textbf{0.98} & \textbf{0.98} &  & 0.93 & 0.92 & 0.93 & 0.94 & 0.94 & 0.94 \\
GPA\_lhalf & \textbf{0.98} & 0.96 & 0.95 & 0.98 & 0.97 & 0.96 &  & 0.93 & 0.91 & 0.86 & 0.93 & 0.91 & 0.87 \\
Varimax & 0.94 & 0.90 & 0.83 & 0.94 & 0.91 & 0.83 &  & 0.91 & 0.87 & 0.79 & 0.91 & 0.88 & 0.79 \\
\midrule
\multicolumn{14}{c}{Unstructured} \\
\midrule
SparFa-SVD & 0.92 & \textbf{0.96} & \textbf{0.96} & 0.94 & \textbf{0.97} & \textbf{0.97} &  & 0.89 & 0.92 & 0.93 & 0.91 & \textbf{0.94} & 0.94 \\
SparFa-MLE & \textbf{0.94} & \textbf{0.96} & \textbf{0.96} & \textbf{0.96} & \textbf{0.97} & \textbf{0.97} &  & \textbf{0.93} & \textbf{0.93} & 0.93 & 0.93 & \textbf{0.94} & 0.94 \\
$L^1$-rotation & 0.91 & 0.94 & 0.95 & 0.92 & 0.95 & \textbf{0.97} &  & 0.87 & 0.92 & \textbf{0.94} & 0.89 & \textbf{0.94} & \textbf{0.96} \\
GPA\_l1 & \textbf{0.94} & \textbf{0.96} & \textbf{0.96} & \textbf{0.96} & \textbf{0.97} & \textbf{0.97} &  & \textbf{0.93} & \textbf{0.93} & 0.93 & \textbf{0.94} & \textbf{0.94} & 0.94 \\
GPA\_lhalf & \textbf{0.94} & \textbf{0.96} & 0.95 & \textbf{0.96} & \textbf{0.97} & \textbf{0.97} &  & 0.92 & 0.92 & 0.90 & 0.93 & 0.93 & 0.93 \\
Varimax & \textbf{0.94} & 0.92 & 0.88 & 0.95 & 0.93 & 0.89 &  & 0.92 & 0.90 & 0.85 & 0.93 & 0.90 & 0.86 \\
\bottomrule
\end{tabular}%
}
\end{table}

\begin{table}[t]
\centering
\small
\caption{Mean AUC under the $U[0, 1]$ regime. Non-zero loadings drawn from $U[0, 1]$, $(k, d) \in \{(3, 15), (5, 30), (10, 60)\}$. Best cell mean per column is in bold.}
\label{tab:kp_auc_asym}
\resizebox{\textwidth}{!}{%
\begin{tabular}{lcccccc c cccccc}
\toprule
Method & \multicolumn{6}{c}{Uncorrelated factors} && \multicolumn{6}{c}{Correlated factors} \\
\cline{2-7} \cline{9-14}
 & \multicolumn{3}{c}{$n = 400$} & \multicolumn{3}{c}{$n = 800$} && \multicolumn{3}{c}{$n = 400$} & \multicolumn{3}{c}{$n = 800$} \\
\cline{2-4} \cline{5-7} \cline{9-11} \cline{12-14}
 & $k=3$ & $k=5$ & $k=10$ & $k=3$ & $k=5$ & $k=10$ && $k=3$ & $k=5$ & $k=10$ & $k=3$ & $k=5$ & $k=10$ \\
\midrule
\multicolumn{14}{c}{Block} \\
\midrule
SparFa-SVD & \textbf{1.00} & \textbf{1.00} & \textbf{1.00} & \textbf{1.00} & \textbf{1.00} & \textbf{1.00} &  & \textbf{1.00} & \textbf{1.00} & \textbf{1.00} & \textbf{1.00} & \textbf{1.00} & \textbf{1.00} \\
SparFa-MLE & \textbf{1.00} & \textbf{1.00} & \textbf{1.00} & \textbf{1.00} & \textbf{1.00} & \textbf{1.00} &  & \textbf{1.00} & \textbf{1.00} & \textbf{1.00} & \textbf{1.00} & \textbf{1.00} & \textbf{1.00} \\
$L^1$-rotation & \textbf{1.00} & \textbf{1.00} & \textbf{1.00} & \textbf{1.00} & \textbf{1.00} & \textbf{1.00} &  & \textbf{1.00} & \textbf{1.00} & \textbf{1.00} & \textbf{1.00} & \textbf{1.00} & \textbf{1.00} \\
GPA\_l1 & \textbf{1.00} & \textbf{1.00} & \textbf{1.00} & \textbf{1.00} & \textbf{1.00} & \textbf{1.00} &  & \textbf{1.00} & \textbf{1.00} & \textbf{1.00} & \textbf{1.00} & \textbf{1.00} & \textbf{1.00} \\
GPA\_lhalf & \textbf{1.00} & \textbf{1.00} & \textbf{1.00} & \textbf{1.00} & \textbf{1.00} & \textbf{1.00} &  & \textbf{1.00} & \textbf{1.00} & \textbf{1.00} & \textbf{1.00} & \textbf{1.00} & \textbf{1.00} \\
Varimax & \textbf{1.00} & \textbf{1.00} & \textbf{1.00} & \textbf{1.00} & \textbf{1.00} & \textbf{1.00} &  & \textbf{1.00} & \textbf{1.00} & \textbf{1.00} & \textbf{1.00} & \textbf{1.00} & \textbf{1.00} \\
\midrule
\multicolumn{14}{c}{Block+Sparse} \\
\midrule
SparFa-SVD & 0.97 & \textbf{0.98} & \textbf{0.97} & \textbf{0.99} & 0.98 & \textbf{0.98} &  & 0.95 & 0.94 & 0.91 & 0.95 & 0.94 & 0.92 \\
SparFa-MLE & \textbf{0.98} & \textbf{0.98} & \textbf{0.97} & \textbf{0.99} & \textbf{0.99} & \textbf{0.98} &  & 0.93 & 0.92 & 0.88 & 0.93 & 0.94 & 0.90 \\
$L^1$-rotation & 0.91 & 0.95 & 0.96 & 0.90 & 0.96 & 0.97 &  & 0.89 & \textbf{0.95} & \textbf{0.95} & 0.90 & \textbf{0.95} & \textbf{0.97} \\
GPA\_l1 & \textbf{0.98} & \textbf{0.98} & \textbf{0.97} & \textbf{0.99} & \textbf{0.99} & \textbf{0.98} &  & 0.93 & 0.92 & 0.90 & 0.93 & 0.93 & 0.91 \\
GPA\_lhalf & \textbf{0.98} & 0.97 & 0.96 & \textbf{0.99} & 0.97 & 0.97 &  & 0.93 & 0.90 & 0.87 & 0.93 & 0.92 & 0.89 \\
Varimax & 0.97 & 0.94 & 0.89 & 0.97 & 0.95 & 0.89 &  & \textbf{0.96} & 0.93 & 0.86 & \textbf{0.97} & 0.94 & 0.87 \\
\midrule
\multicolumn{14}{c}{Unstructured} \\
\midrule
SparFa-SVD & 0.92 & 0.96 & 0.96 & 0.94 & 0.97 & 0.97 &  & 0.87 & 0.93 & 0.93 & 0.88 & 0.95 & 0.94 \\
SparFa-MLE & 0.94 & \textbf{0.97} & \textbf{0.97} & \textbf{0.96} & \textbf{0.98} & \textbf{0.98} &  & 0.92 & \textbf{0.95} & \textbf{0.94} & 0.94 & \textbf{0.96} & \textbf{0.95} \\
$L^1$-rotation & 0.89 & 0.94 & 0.96 & 0.92 & 0.96 & 0.97 &  & 0.85 & 0.90 & \textbf{0.94} & 0.87 & 0.93 & \textbf{0.95} \\
GPA\_l1 & \textbf{0.95} & \textbf{0.97} & \textbf{0.97} & \textbf{0.96} & \textbf{0.98} & \textbf{0.98} &  & 0.92 & \textbf{0.95} & \textbf{0.94} & 0.93 & \textbf{0.96} & \textbf{0.95} \\
GPA\_lhalf & \textbf{0.95} & \textbf{0.97} & 0.96 & 0.95 & \textbf{0.98} & 0.97 &  & 0.92 & 0.94 & 0.93 & 0.92 & \textbf{0.96} & 0.94 \\
Varimax & \textbf{0.95} & 0.95 & 0.92 & \textbf{0.96} & 0.96 & 0.93 &  & \textbf{0.94} & 0.94 & 0.90 & \textbf{0.95} & 0.95 & 0.91 \\
\bottomrule
\end{tabular}%
}
\end{table}

\subsection{Pairwise comparison of GPA\_l1 and
            SparFa-MLE by subset}
\label{s:pairwise_benavoli}

This appendix reports the results on various simulation settings of the Wilcoxon
signed-rank test of Section~\ref{s:statcomp}. For each subset we
report the Hodges-Lehmann estimator of the median paired
difference $d = \mathrm{GPA\_l1} - \mathrm{SparFa\text{-}MLE}$, the
two-sided Wilcoxon $p$-value, and the share of settings within the
practical-equivalence band $|d| \le 0.01$.
Tables~\ref{tab:pairwise_benavoli_auc_slices}
and~\ref{tab:pairwise_benavoli_mcs_slices} present these quantities
for the AUC and MCS metrics. The five subsets are the full grid of
$72$ simulation settings, the $36$ uncorrelated settings
($\rho = 0$), the $36$ correlated settings ($\rho = 0.3$), the $36$
settings with symmetric loadings $U[-0.8, 0.8]$, and the $36$
settings with asymmetric loadings $U[0, 1]$.

\begin{table}[htbp]
\centering
\small
\caption{Pairwise comparison of GPA\_l1 against
SparFa-MLE on the mean AUC. The subset ``all'' covers the full
$72$ simulation settings, and the four remaining rows restrict the
comparison to half of the settings along the indicated factor.}
\label{tab:pairwise_benavoli_auc_slices}
\begin{tabular}{lccc}
\toprule
Subset & HL & Wilcoxon $p$ & $|d| \le 0.01$ \\
\midrule
all                & $+0.0000$ & $0.395$ & $98.6\%$ \\
$\rho = 0$         & $+0.0001$ & $0.092$ & $100.0\%$ \\
$\rho = 0.3$       & $+0.0000$ & $0.886$ & $97.2\%$ \\
$U[-0.8, 0.8]$     & $+0.0001$ & $0.137$ & $100.0\%$ \\
$U[0, 1]$          & $+0.0000$ & $0.954$ & $97.2\%$ \\
\bottomrule
\end{tabular}
\end{table}

\begin{table}[htbp]
\centering
\small
\caption{Pool-independent pairwise comparison of GPA\_l1 against
SparFa-MLE on the mean MCS, with the same column conventions as
Table~\ref{tab:pairwise_benavoli_auc_slices}.}
\label{tab:pairwise_benavoli_mcs_slices}
\begin{tabular}{lccc}
\toprule
Subset & HL & Wilcoxon $p$ & $|d| \le 0.01$ \\
\midrule
all                & $+0.0000$ & $0.724$ & $98.6\%$ \\
$\rho = 0$         & $+0.0001$ & $0.038$ & $100.0\%$ \\
$\rho = 0.3$       & $-0.0001$ & $0.414$ & $97.2\%$ \\
$U[-0.8, 0.8]$     & $+0.0000$ & $0.658$ & $100.0\%$ \\
$U[0, 1]$          & $+0.0000$ & $0.932$ & $97.2\%$ \\
\bottomrule
\end{tabular}
\end{table}

Reading the two tables together, the Wilcoxon signed-rank test does
not reject equality of medians on the AUC metric in any subset. On the
MCS metric it rejects only within the uncorrelated factors subset
($p = 0.038$), where the Hodges-Lehmann estimate is $+0.0001$. In
every subset and on every metric, at least $97.2\%$ of settings
satisfy the practical-equivalence condition $|d| \le 0.01$.

\subsection{Computational Performance Analysis} \label{s:companalysis}

To evaluate the computational efficiency of the SparFa algorithm, we compare its run time with that of GPA\_l1, as
implemented in the R package \texttt{GPArotation}. We vary the number of factors $k$ from 5 to 50 in increments of 5 with
$n = 500$ samples and $d = 200$ variables, and use $50$ independent replications for each configuration. For each
configuration, data are generated as in Section~\ref{s:numresults} using the Block loading structure, uncorrelated factors,
and loadings drawn from $U[-0.8, 0.8]$. Since the \texttt{lpT()} command in \texttt{GPArotation} accepts only a loading matrix
as input, we time only the rotation step for both methods: SparFa and GPA\_l1 rotate the same maximum-likelihood loadings
from the same identity start, GPA\_l1 with the default settings of \texttt{lpT()}. All timing measurements were performed on
\texttt{Intel Core i7-14700F} using a single thread.

\begin{figure}[htbp!]
    \centering
    \begin{subfigure}[b]{0.49\textwidth}
        \centering
        \includegraphics[width=\linewidth]{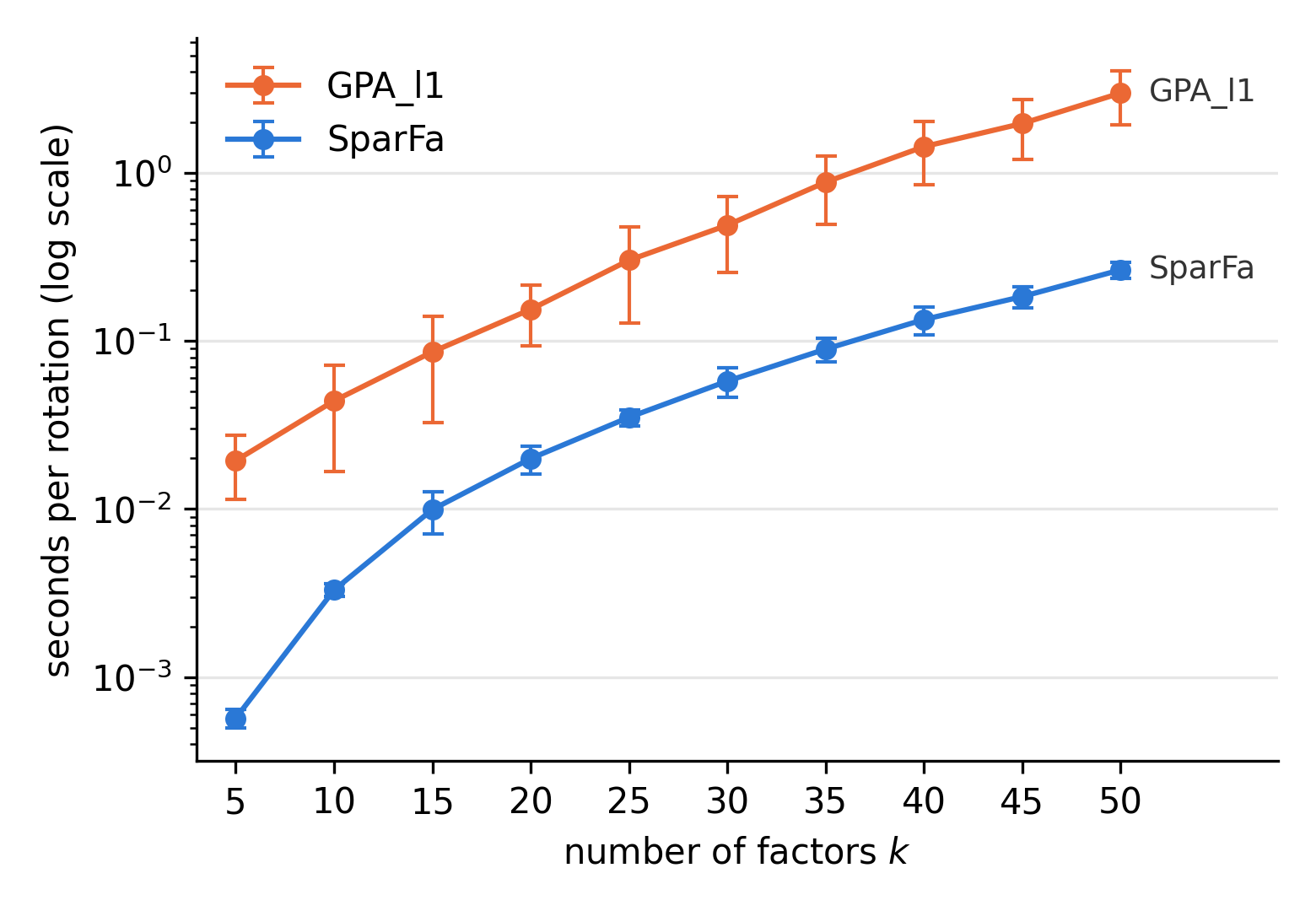}
        \caption{SparFa and GPA\_l1 (logarithmic scale).}
        \label{fig:timing_comparison}
    \end{subfigure}
    \hfill
    \begin{subfigure}[b]{0.49\textwidth}
        \centering
        \includegraphics[width=\linewidth]{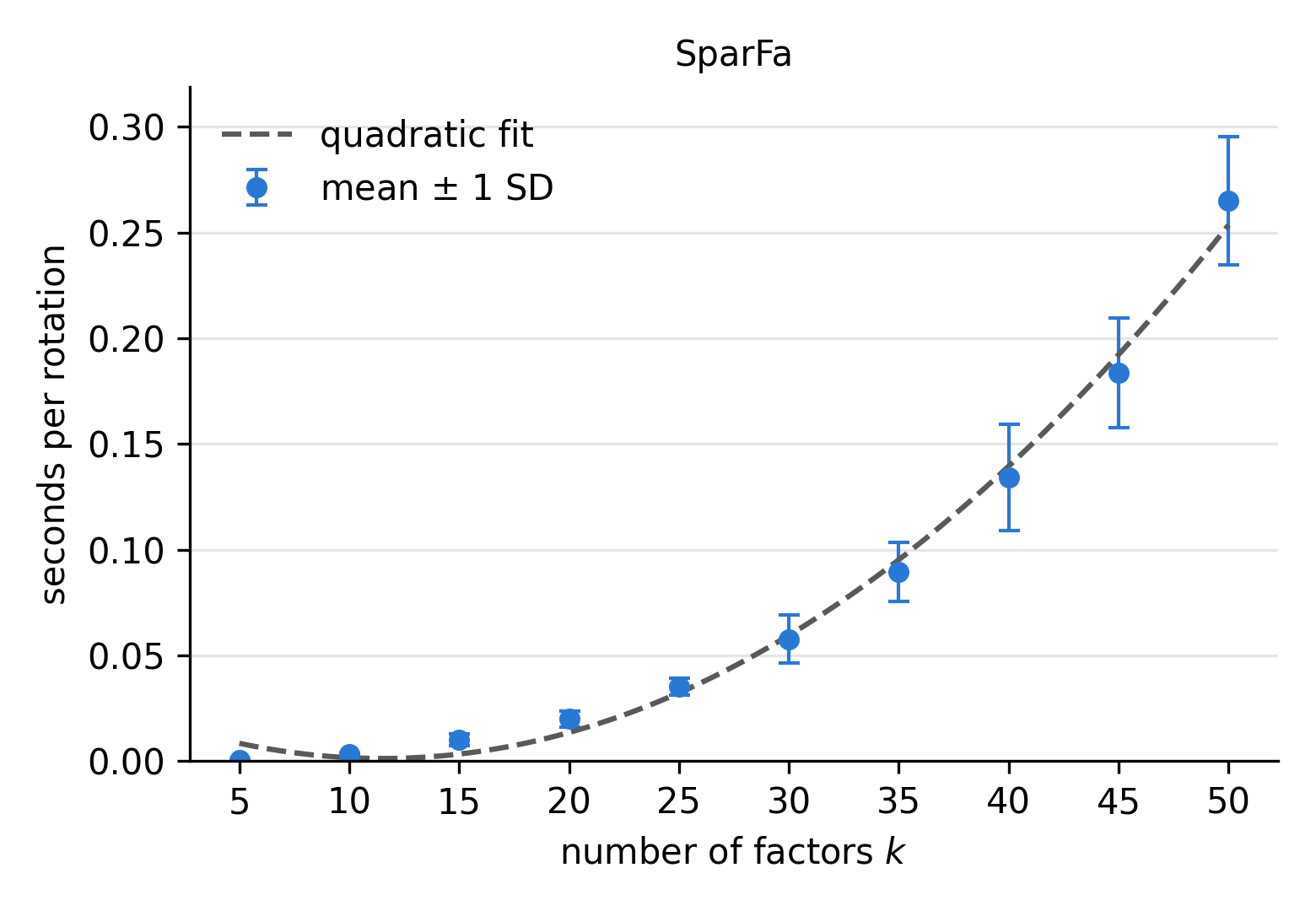}
        \caption{SparFa with the best-fitting quadratic curve.}
        \label{fig:sparfatime}
    \end{subfigure}
    \caption{Execution time per rotation across different factor numbers (mean $\pm$ 1 SD over 50 replications).}
    \label{fig:timing}
\end{figure}

SparFa is substantially faster than \texttt{GPArotation}'s GPA\_l1 method. Figure~\ref{fig:timing_comparison} shows that
SparFa is $8$ to $34$ times faster than GPA\_l1. For instance, at $k = 50$, SparFa completes the sparse factor rotation in
$0.26$ seconds compared to $2.98$ seconds for GPA\_l1. From the same start, SparFa also attains the lower objective value in
all replications for $k \le 40$, in $86\%$ of replications for $k = 45$, and in $8\%$ for $k = 50$. In one of the $500$ fits,
\texttt{lpT()} stopped with a numerical error, and that replication is excluded.

As discussed in Appendix~\ref{a:piecewise}, for $p = 1$ one sweep of Algorithm~\ref{alg:sparfa} costs $O(k^2 d)$ operations
up to a logarithmic factor. Figure~\ref{fig:sparfatime} shows that the time per sweep grows approximately as $k^{2.1}$, and the
number of sweeps grows from $5.7$ at $k = 5$ to $20.3$ at $k = 50$.

The IRGP algorithm of \citet{liuetal2023} for oblique $L^p$ rotation has a per-iteration cost of $O(k^3 + k^2 d)$, and the
orthogonal gradient-projection path of \citet{jennrich2004b} incurs an $O(k^3)$ polar retraction onto $\mathcal{O}(k)$ at every
iteration. The three algorithms therefore share the same $k^2 d$ term, up to a logarithmic factor for SparFa. We further note
that this comparison involves a Python implementation of SparFa, compiled with \texttt{numba}, and the R implementation of
\texttt{GPArotation}, so part of the gap may reflect the implementations rather than the algorithms.

\subsection{SparFa dependence on the number of starting points} \label{s:ninit}
In this section, we compare how SparFa and GPA\_l1 depend on the number of random initializations. We use the Block+Sparse
and Unstructured structures with $(k, d) \in \{(5, 30), (10, 60)\}$, $n = 400$, uncorrelated factors, both loading
distributions, and $20$ replications per setting. In each replication, both methods rotate the same maximum-likelihood
loadings from the same $200$ initial rotations, the identity followed by random orthogonal matrices. For each number of
starts, we keep the solution with the smallest objective among those starts.

\begin{figure}[htbp!]
    \centering
            \includegraphics[width=0.8\linewidth]{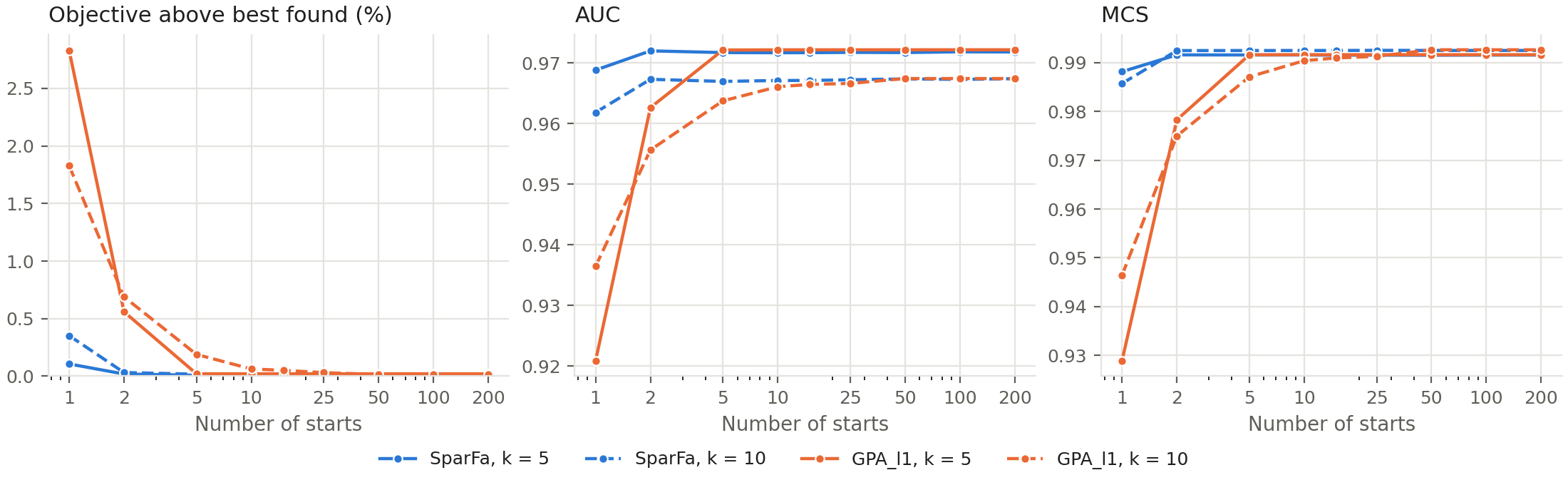}
    \caption{Objective above the best value found by either method on the same replication (left), AUC (middle), and MCS (right) against the number of starts, averaged over the settings with the same $k$.}
    \label{fig:sparfaninit}
\end{figure}

Figure~\ref{fig:sparfaninit} reports the results. With one start, the SparFa objective is $0.11\%$ ($k = 5$) and $0.35\%$
($k = 10$) above the best value found by either method, against $2.8\%$ and $1.8\%$ for GPA\_l1. With $200$ starts, SparFa
attains the best value in $100\%$ and $95\%$ of the replications, and GPA\_l1 in $0\%$ and $5\%$. The AUC and MCS of SparFa
are within $0.001$ of their final values after $2$ starts, while GPA\_l1 needs $5$ ($k = 5$) and $50$ ($k = 10$) starts.
Based on these results, we suggest selecting the number of initializations between 5 and 10 to leverage the computational
time and performance.

\section{Comparison on the Big Five personality dataset} \label{s:rdcompare_big5}

In this section, to complement the SparFa-MLE and GPA\_l1 results reported in Section~\ref{s:big5} of the main paper, we apply SparFa-SVD, GPA\_lhalf, Varimax, and the $L^1$-rotation method of \citet{freyaldenhoven2025} to the same IPIP-FFM subsample under the same $k = 5$ specification and multi-start counts, and hard threshold at $0.05$. The reference SparFa-MLE and GPA\_l1 outputs appear in Figures~\ref{fig:big5_sparfa_main} and~\ref{fig:big5_gpa1_main} of the main paper.

\subsection{Loading matrices} \label{s:rdcompare_big5:loadings}

\begin{figure}[t!]
    \centering
    \begin{subfigure}[b]{0.24\textwidth}
        \centering
        \includegraphics[height = 8.5cm]{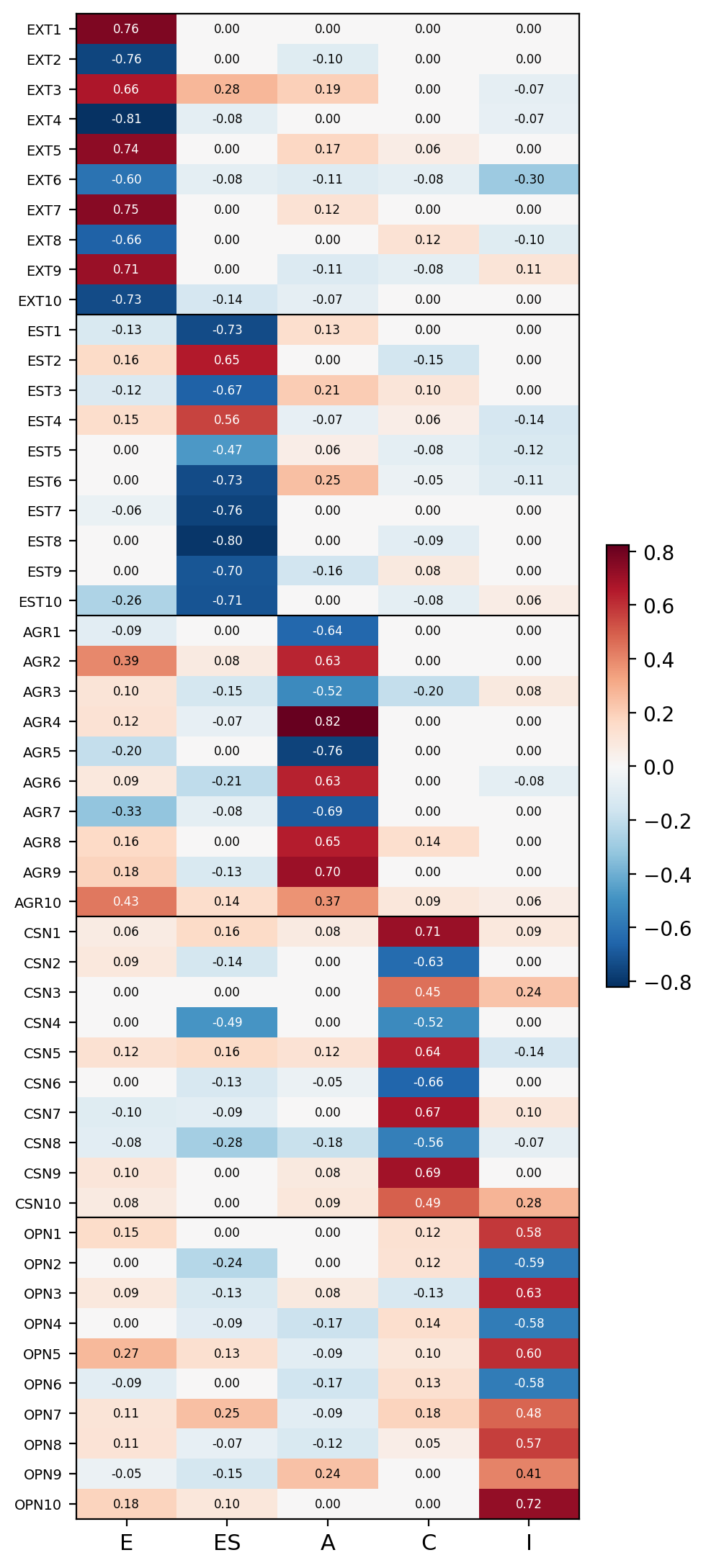}
        \caption{SparFa-SVD.}
        \label{fig:big5_sparfa_svd_loadings}
    \end{subfigure}
    \hfill
    \begin{subfigure}[b]{0.24\textwidth}
        \centering
        \includegraphics[height = 8.5cm]{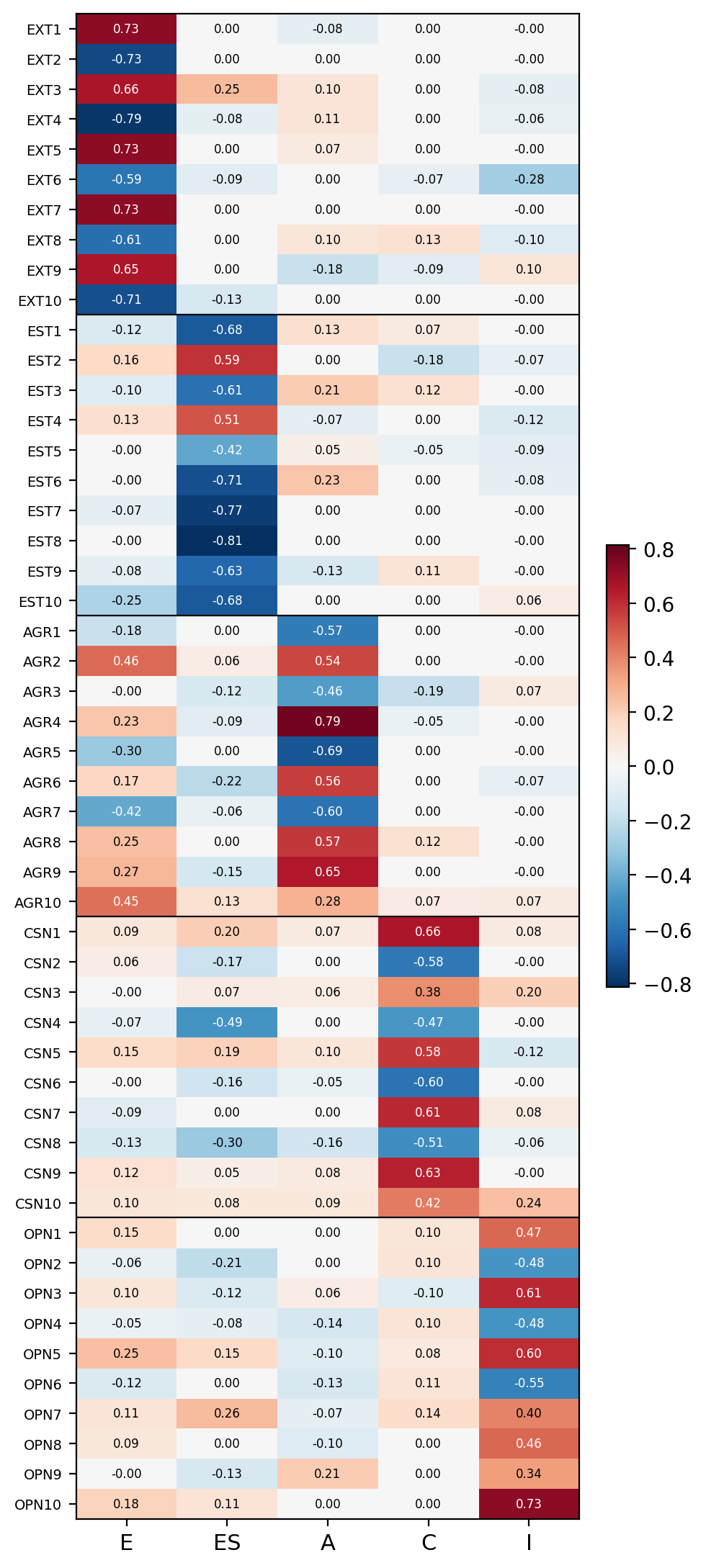}
        \caption{GPA\_lhalf.}
        \label{fig:big5_gpahalf_loadings}
    \end{subfigure}
    \hfill
    \begin{subfigure}[b]{0.24\textwidth}
        \centering
        \includegraphics[height = 8.5cm]{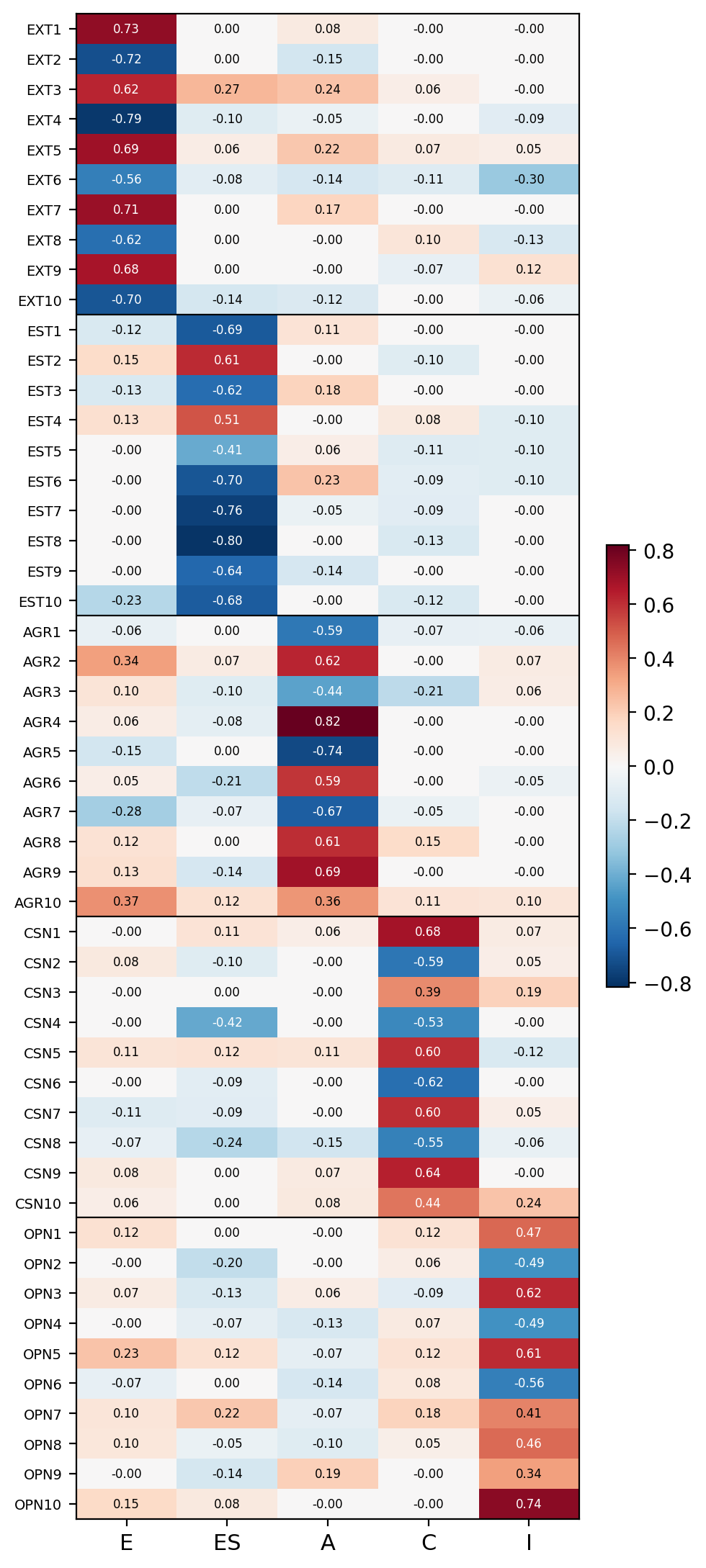}
        \caption{Varimax.}
        \label{fig:big5_varimax_loadings}
    \end{subfigure}
    \hfill
    \begin{subfigure}[b]{0.24\textwidth}
        \centering
        \includegraphics[height = 8.5cm]{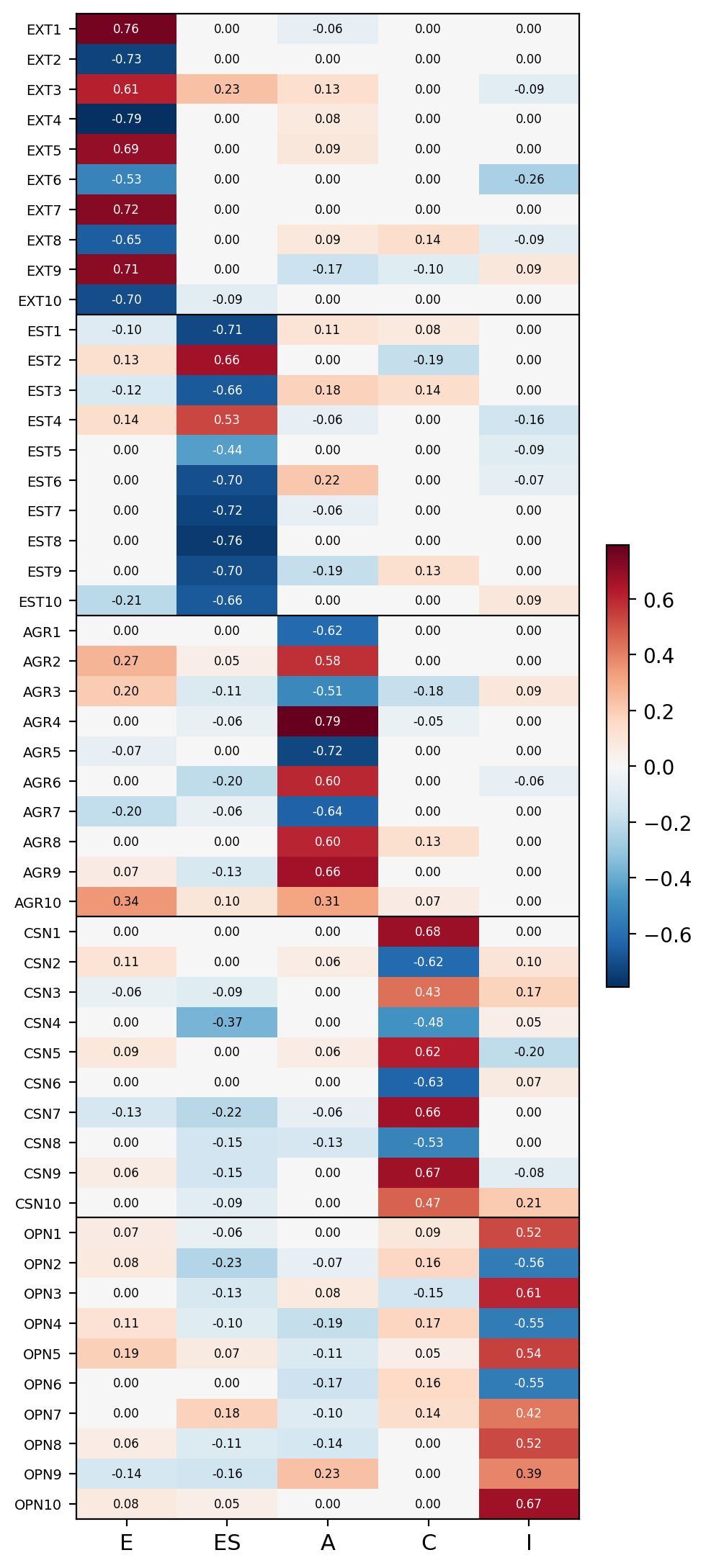}
        \caption{$L^1$-rotation.}
        \label{fig:big5_l1rotate_loadings}
    \end{subfigure}
    \caption{Loadings on the Big Five IPIP-FFM data for the four comparison methods.}
    \label{fig:big5_supp_loadings}
\end{figure}

Figure~\ref{fig:big5_supp_loadings} reports the loading matrices for the four comparison methods, with horizontal lines separating the five 10-item IPIP blocks and columns aligned to the (E, ES, A, C, I) ordering as in the main paper.

All four methods recover the five-block IPIP structure with sign matches identical to the IPIP scoring key on each designed factor. GPA\_lhalf and Varimax produce loadings on the same scale as SparFa-MLE and GPA\_l1, with $30.4\%$ and $29.2\%$ exact zeros respectively after thresholding, and $20$ and $16$ items with an off-block loading of magnitude at least $0.2$. The vectorized correlation against the SparFa-MLE reference is $0.998$ for SparFa-SVD, $0.993$ for GPA\_lhalf, $0.996$ for Varimax, and $0.980$ for the $L^1$-rotation. SparFa-SVD has slightly larger loading magnitudes, since the singular value decomposition of the standardized data matrix does not separate $\Psi$ from $UU'$ in (\ref{eq:factorcov}). The $L^1$-rotation gives the sparsest matrix, with $38.0\%$ exact zeros.

\subsection{Pairwise scatter plots} \label{s:rdcompare_big5:pairwise}

\begin{figure}[t!]
    \centering
    \begin{subfigure}[b]{0.45\textwidth}
        \centering
        \includegraphics[width=\linewidth]{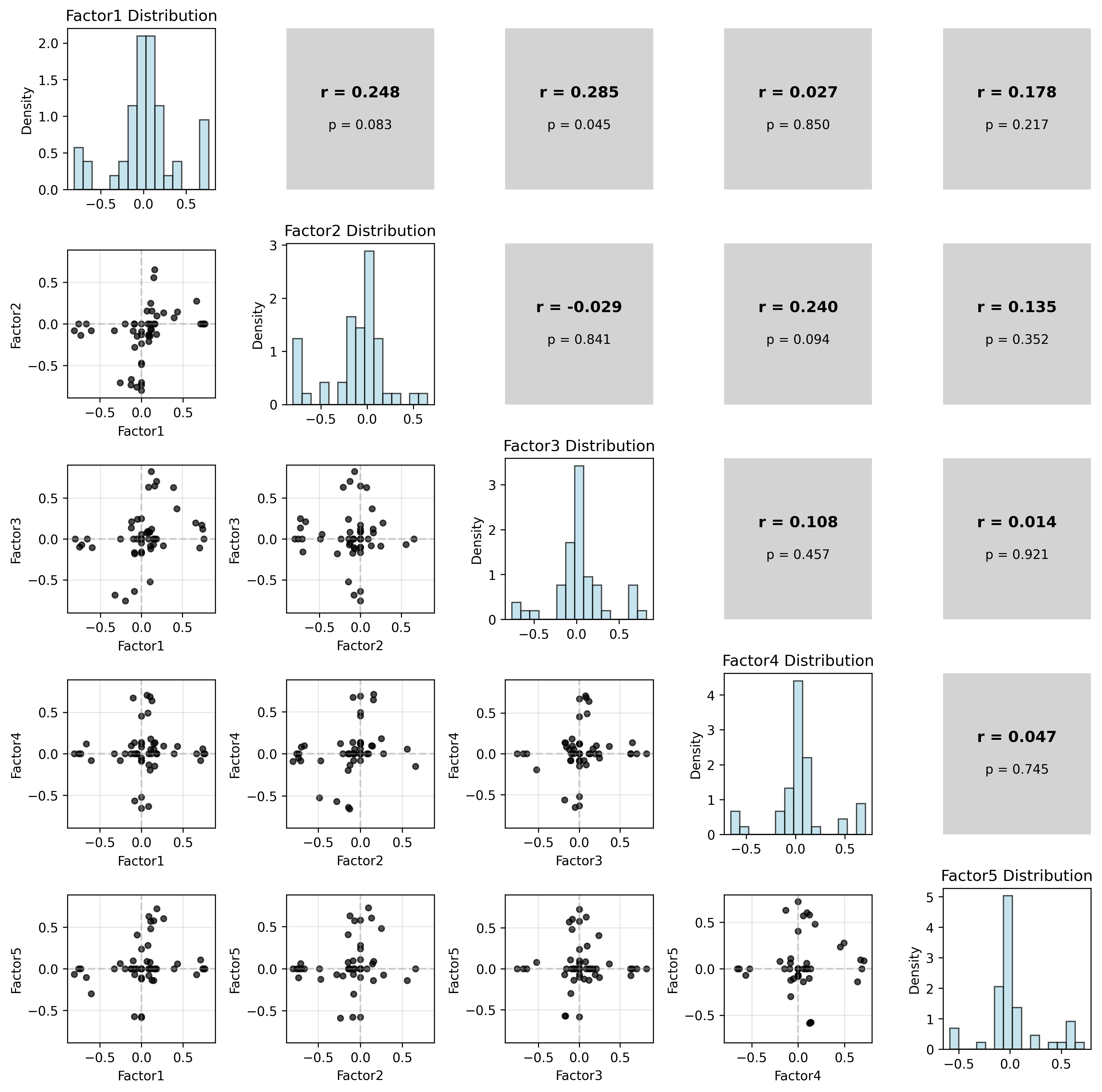}
        \caption{Pairwise SparFa-SVD components.}
        \label{fig:big5_sparfa_svd_pairwise}
    \end{subfigure}
    \hfill
    \begin{subfigure}[b]{0.45\textwidth}
        \centering
        \includegraphics[width=\linewidth]{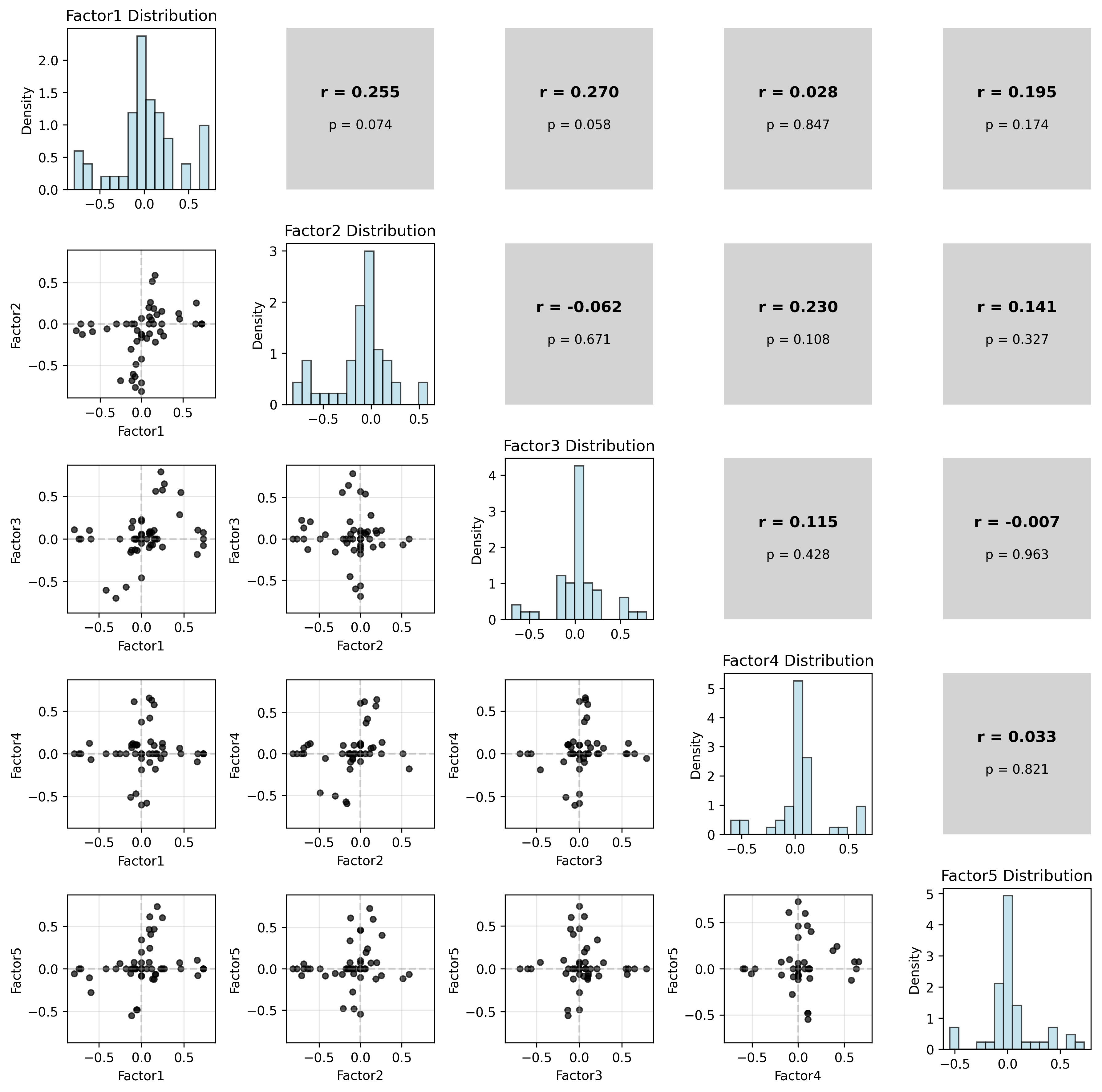}
        \caption{Pairwise GPA\_lhalf components.}
        \label{fig:big5_gpahalf_pairwise}
    \end{subfigure}

    \vspace{1em}
    \begin{subfigure}[b]{0.45\textwidth}
        \centering
        \includegraphics[width=\linewidth]{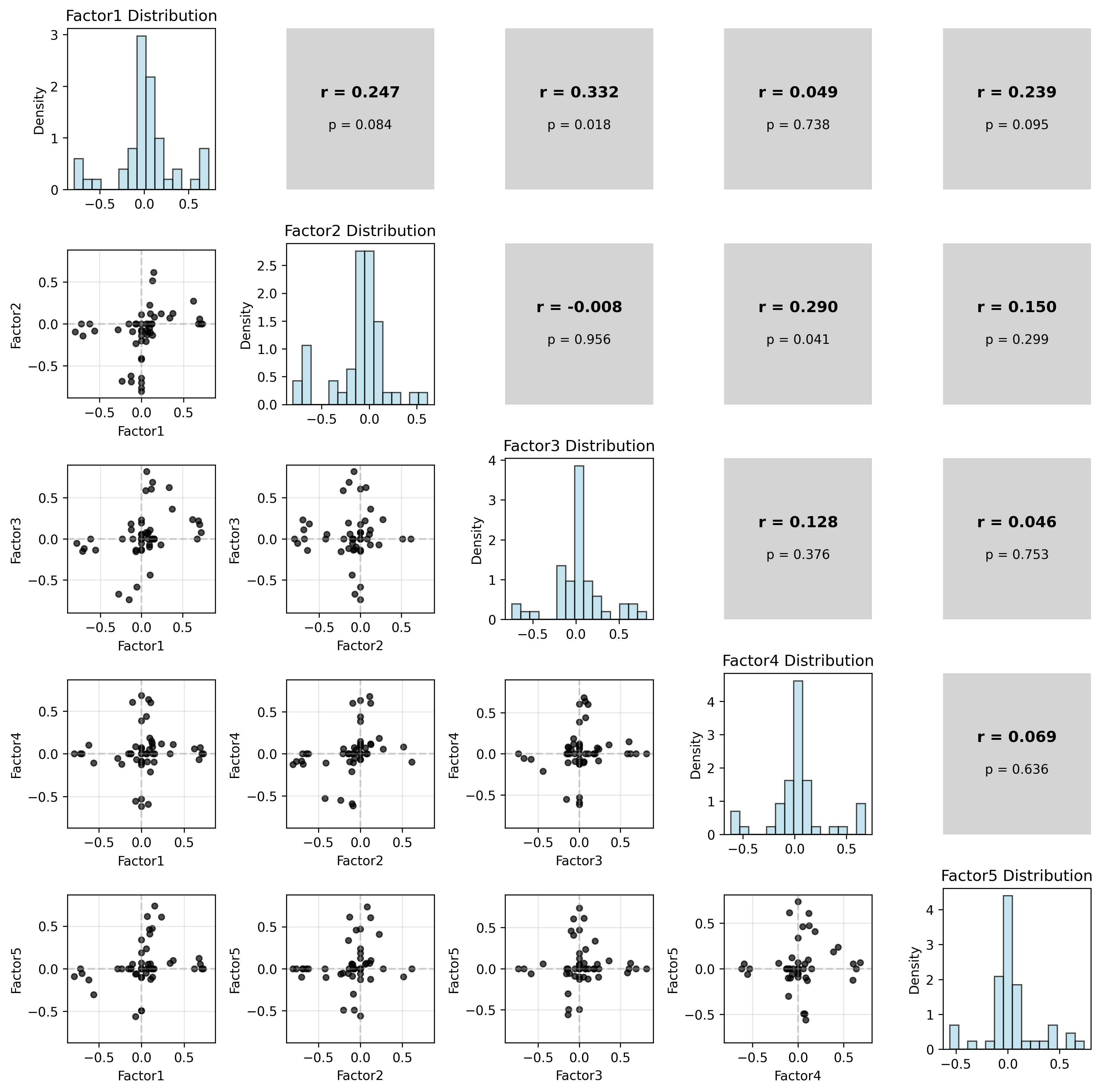}
        \caption{Pairwise Varimax components.}
        \label{fig:big5_varimax_pairwise}
    \end{subfigure}
    \hfill
    \begin{subfigure}[b]{0.45\textwidth}
        \centering
        \includegraphics[width=\linewidth]{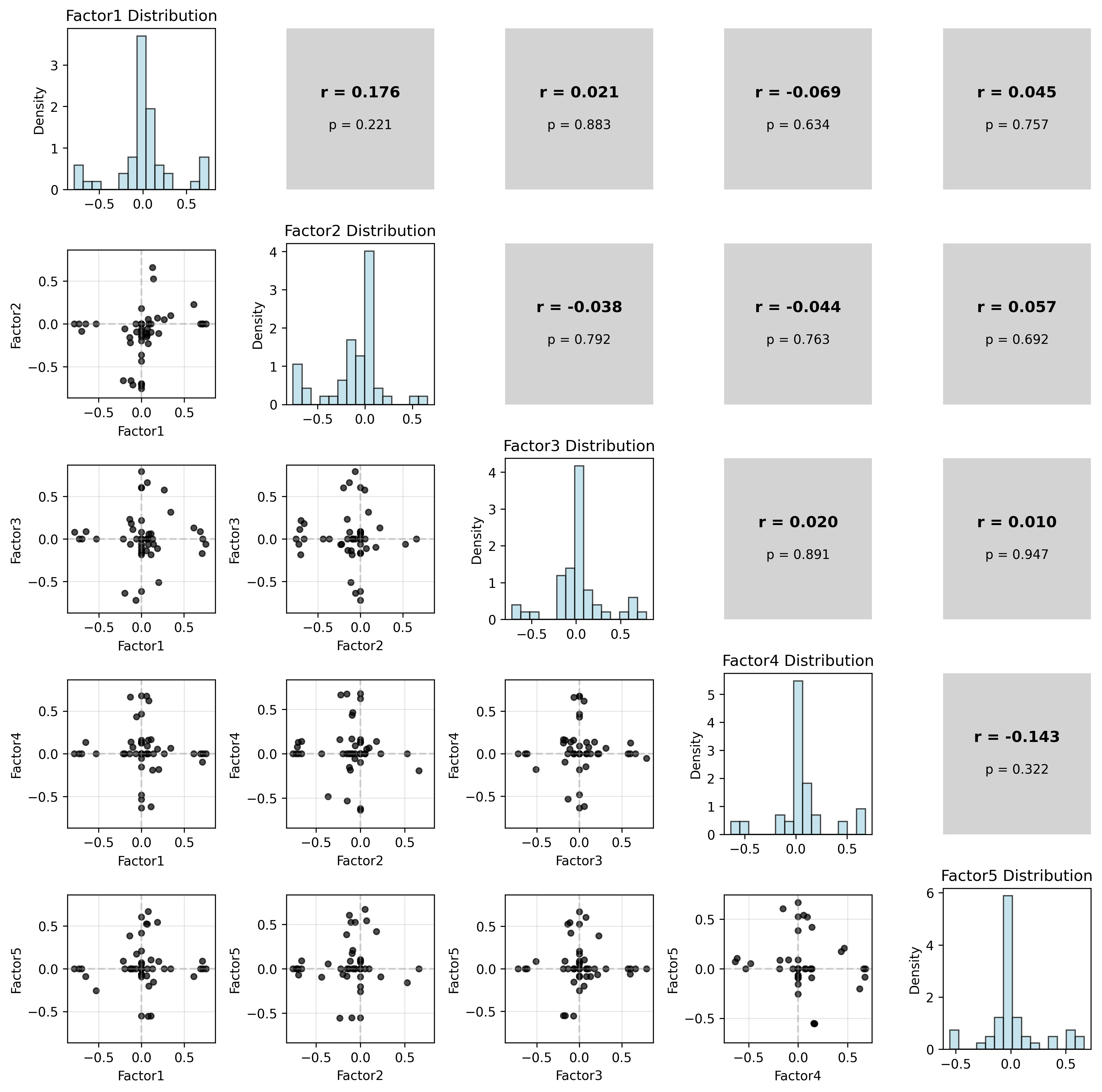}
        \caption{Pairwise $L^1$-rotation components.}
        \label{fig:big5_l1rotate_pairwise}
    \end{subfigure}
    \caption{Pairwise rotation results on the Big Five IPIP-FFM data for the four comparison methods.}
    \label{fig:big5_supp_pairwise}
\end{figure}

Figure~\ref{fig:big5_supp_pairwise} reports the pairwise scatter plots and upper-triangular Pearson correlations between rotated factors. The diagonal panels show the marginal distribution of each rotated factor.

All four methods produce radial-streak patterns comparable to those of SparFa-MLE and GPA\_l1 in Figures~\ref{fig:big5_sparfa_main} and~\ref{fig:big5_gpa1_main} of the main paper. The marginal histograms are approximately symmetric around zero, and no method produces a sign-uniform column comparable to the market factor of the bank connectivity dataset in Section~\ref{s:bankdata}.

\section{Comparison on the large language model evaluation data} \label{s:rdcompare_llm}

\begin{figure}[t!]
    \centering
    \includegraphics[width=\linewidth]{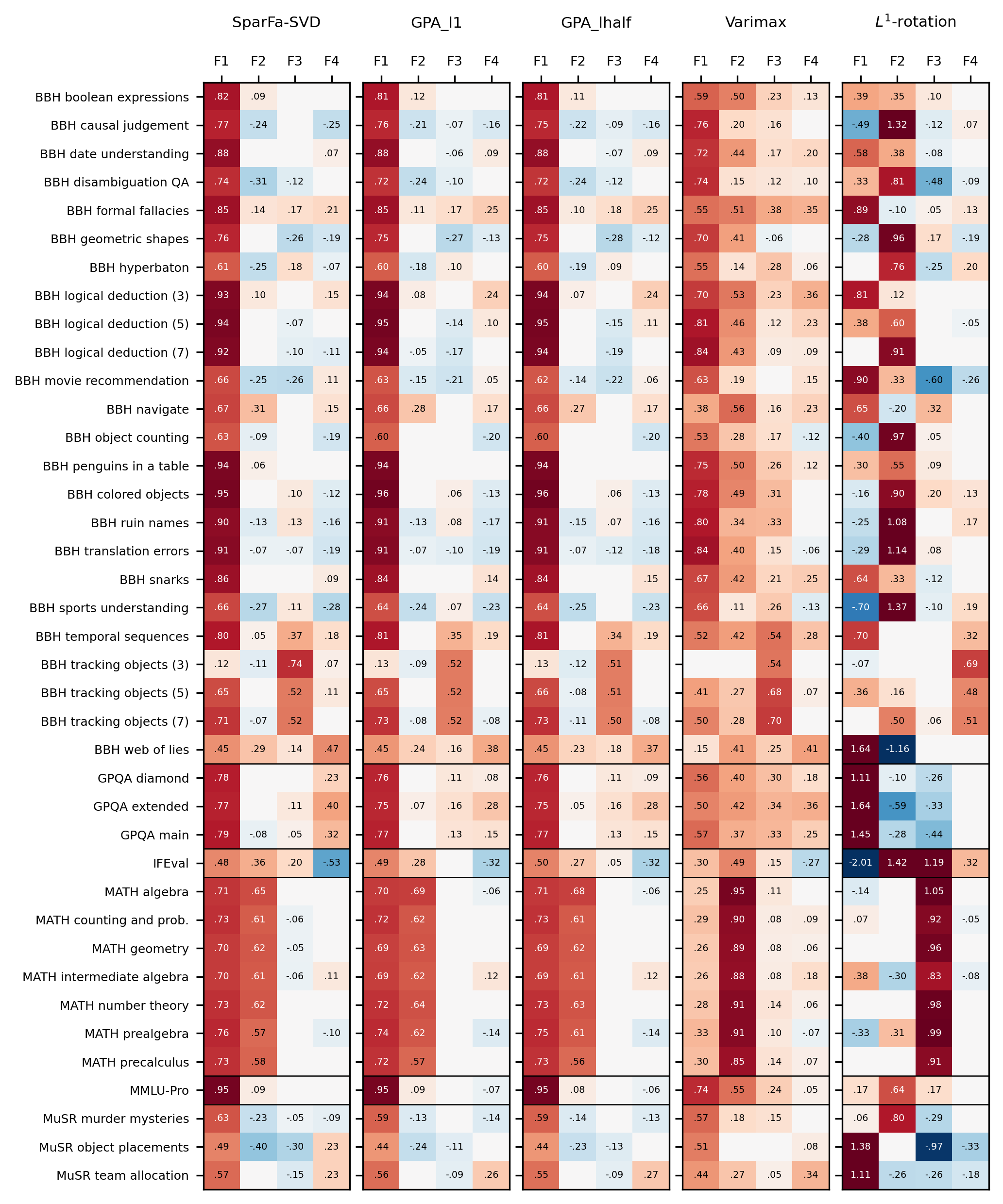}
    \caption{Loadings on the LLM evaluation data for the five comparison methods. Loadings below $0.05$ in
    absolute value are left blank.}
    \label{fig:llm_supp_loadings}
\end{figure}

In this section, to complement the SparFa-MLE results reported in Section~\ref{s:llm} of the main paper, we apply SparFa-SVD,
GPA\_l1, GPA\_lhalf, Varimax, and the $L^1$-rotation method of \citet{freyaldenhoven2025} to the same $3{,}888$ models under the
same $k = 4$ specification and multi-start counts, and hard threshold at $0.05$. Figure~\ref{fig:llm_supp_loadings} reports the
loading matrices, with horizontal lines separating the six benchmarks and columns ordered by the sum of squared loadings.

SparFa-SVD, GPA\_l1, and GPA\_lhalf reproduce the SparFa-MLE solution of Figure~\ref{fig:llm_sparfa_main} of the main paper.
Each has one column that loads positively on all $39$ subtests, and MCS score between their factors and the
SparFa-MLE factors is at least $0.909$ for SparFa-SVD, $0.995$ for GPA\_l1, and $0.989$ for GPA\_lhalf.
On the other hand, Varimax and $L^1$-rotation has no column that loads positively on all subtests.

\section{Global banking network connectedness} \label{s:bankdata}

We apply factor analysis to stock return volatility data from \citet{demirer2018} to estimate global banking network connectedness.
The original dataset comprises 96 banks from 29 developed and emerging economies, spanning September 12, 2003, to February 7, 2014.
For this analysis, we focus on countries with more than 4 banks, yielding a subset of 54 banks across 7 countries and $n = 550$ weekly observations.
Table~\ref{tab:bank_data} provides complete details about the banks, grouped by country. All methods are fitted as
described at the beginning of Section~\ref{s:realdata} of the main paper.

Compared to the Big Five analysis in Section~\ref{s:big5} of the main paper, here, the number of factors is
unknown. To select the number of factors, we use the recent ScreeNOT approach of \citet{donohoetal2023}, implemented in the R package \texttt{ScreeNOT}.
This yields 7 factors, matching the number of countries in the analysis and allowing a geographical interpretation of the factors. Additional analysis shows that the data has a
dominant leading eigenvalue that accounts for $47.5\%$ of the total variance, with a leading eigenvector
that is all-positive across the $54$ banks and has absolute cosine $0.97$ with the all-ones direction. The data therefore admits a strong
 common direction, often interpreted as a global market factor in the asset-pricing literature \citep{connorkorajczyk1988, barigozzihallin2016}.

\subsection{SparFa-MLE and GPA\_l1} \label{s:bank_main}

\begin{figure}[t!]
    \centering
    \begin{subfigure}[b]{0.43\textwidth}
        \centering
        \includegraphics[width=\linewidth, height = 6.5cm]{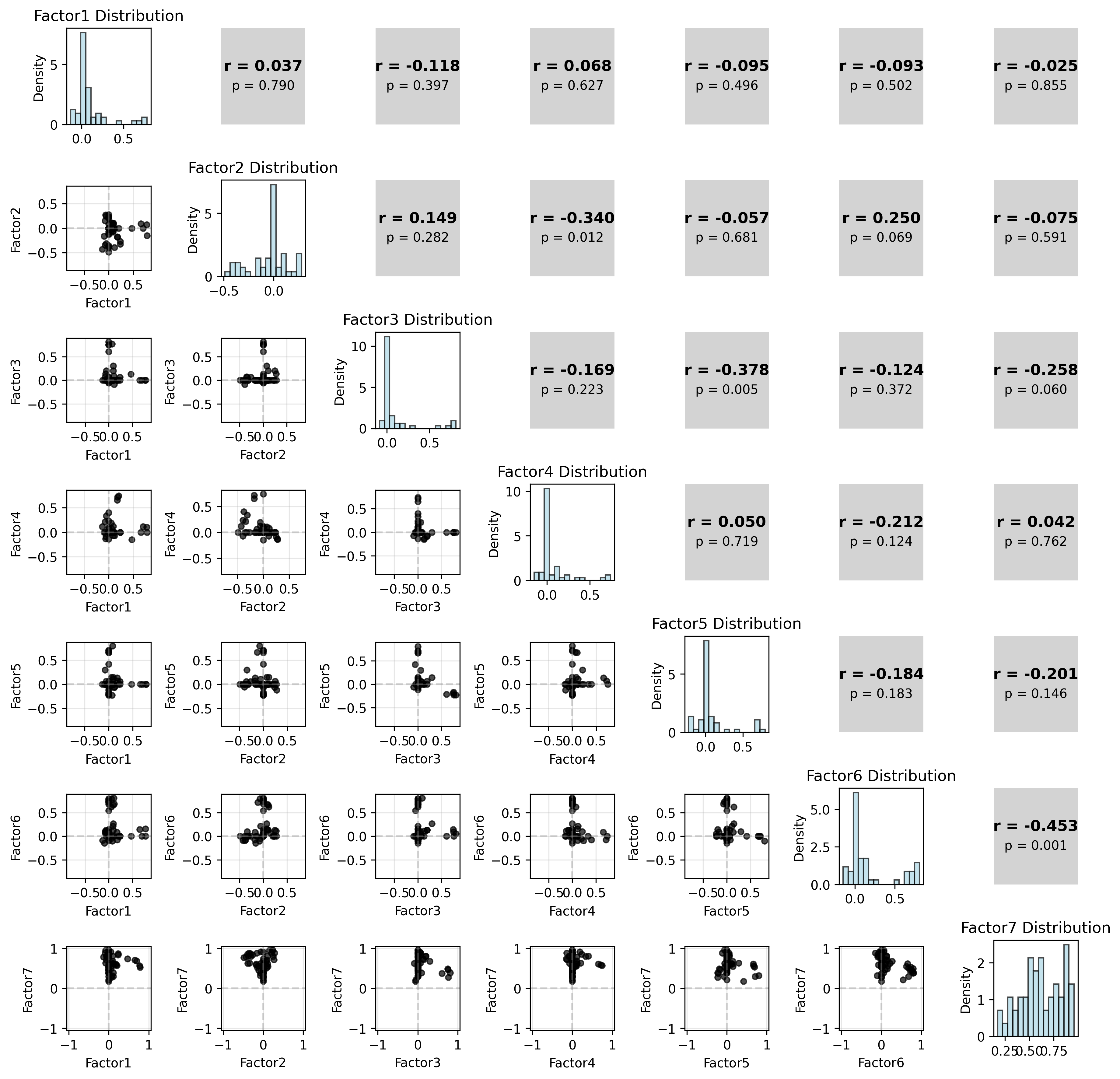}
        \caption{Pairwise SparFa-MLE-rotated loadings.}
        \label{fig:bank_sparfa_pairwise}
    \end{subfigure}
    \hfill
    \begin{subfigure}[b]{0.55\textwidth}
        \centering
        \includegraphics[width=\linewidth, height = 6.5cm]{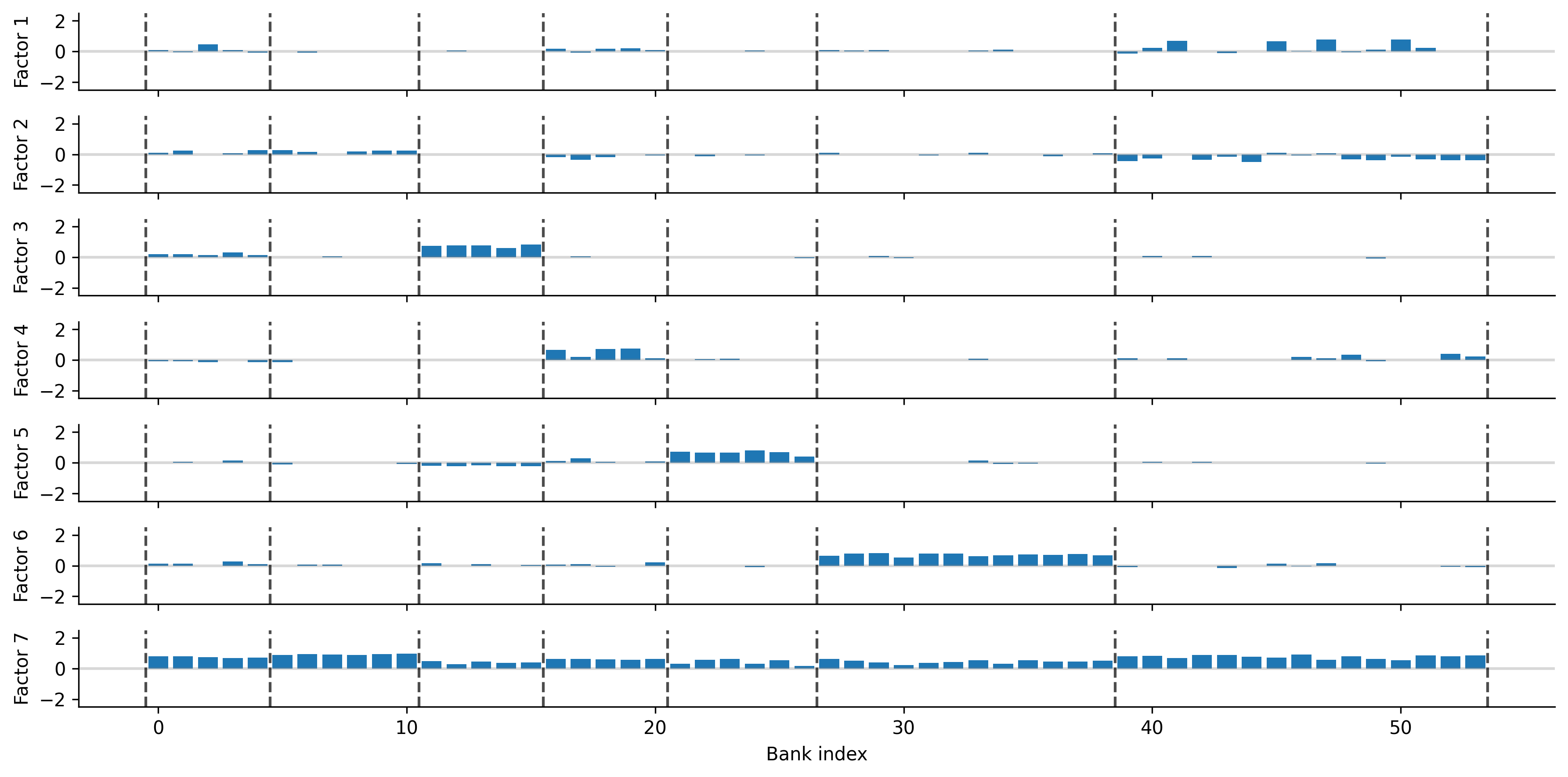}
        \caption{SparFa-MLE-rotated loadings.}
        \label{fig:bank_sparfa_loadings}
    \end{subfigure}
    \caption{SparFa-MLE rotation results for the bank connectivity dataset.}
    \label{fig:bank_sparfa}
\end{figure}

\begin{figure}[t!]
    \centering
    \begin{subfigure}[b]{0.43\textwidth}
        \centering
        \includegraphics[width=\linewidth, height = 6.5cm]{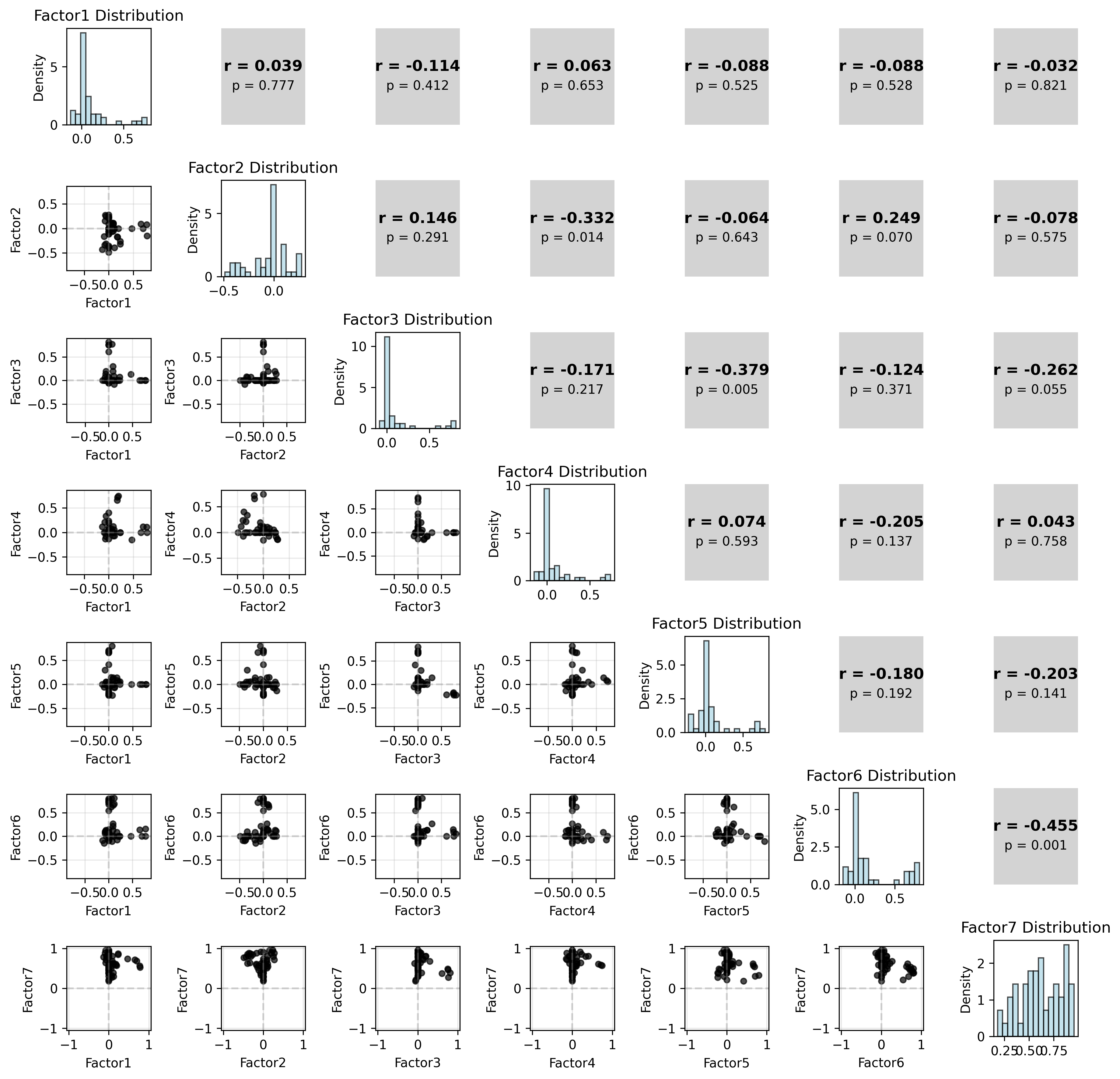}
        \caption{Pairwise GPA\_l1-rotated loadings.}
        \label{fig:bank_gpa1_pairwise}
    \end{subfigure}
    \hfill
    \begin{subfigure}[b]{0.55\textwidth}
        \centering
        \includegraphics[width=\linewidth, height = 6.5cm]{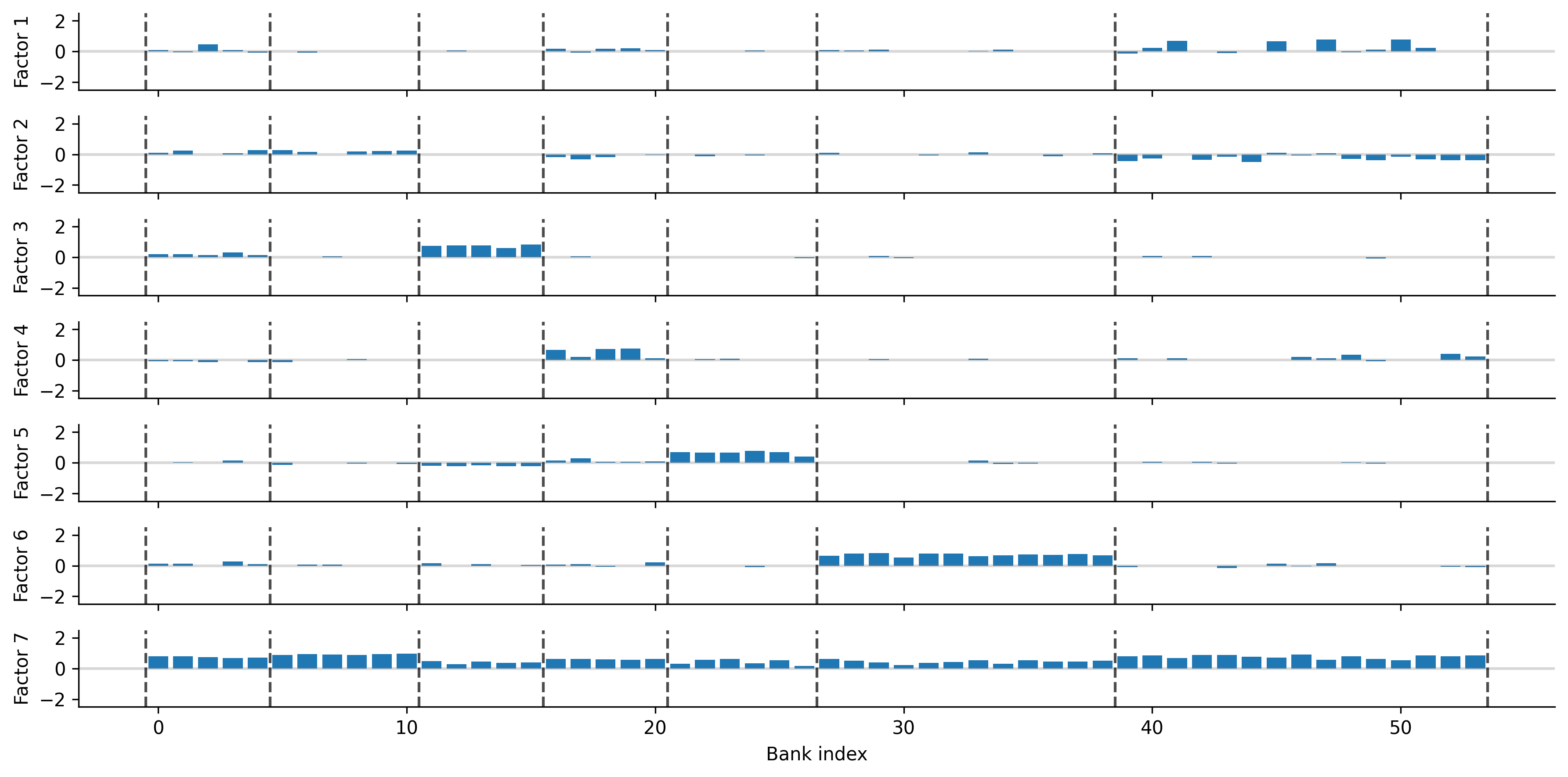}
        \caption{GPA\_l1-rotated loadings.}
        \label{fig:bank_gpa1_loadings}
    \end{subfigure}
    \caption{GPA\_l1 rotation results for the bank connectivity dataset.}
    \label{fig:bank_gpa1}
\end{figure}

Figures~\ref{fig:bank_sparfa} and \ref{fig:bank_gpa1} report results for SparFa-MLE and GPA\_l1. Section~\ref{s:rdcompare} compares them
with SparFa-SVD, Varimax, the $L^1$-rotation method of \citet{freyaldenhoven2025}, and GPA\_lhalf.
All methods are fitted with $k = 7$ and aligned by column assignment to the
seven countries in alphabetical order: Australia, Canada, China, Great Britain, Italy, Japan, USA.

As for the Big Five data, the two methods deliver almost identical solutions.  The results are summarised below.

\textit{Country-block contrast.} Both methods recover China, Italy, and Japan as well-separated country factors.
The Great Britain block is recovered at moderate contrast. Australia and Canada are not cleanly isolated by any single factor,
and their banks load mainly on the market factor F7 described below. The remaining two factors load on subsets of the USA banks.

\textit{Treatment of the market direction.} SparFa-MLE and GPA\_l1 both devote one of their seven factors to a near-uniform direction
 that loads positively on every one of the $54$ banks (the F7 panels of Figures~\ref{fig:bank_sparfa_loadings} and~\ref{fig:bank_gpa1_loadings}).
 This dense column is the leading eigenvector (cosine similarity $0.99$) and absorbs the market direction into a single factor,
 leaving six factors to allocate among seven countries.

\subsection{Comparison with the other methods} \label{s:rdcompare}

To complement the SparFa-MLE and GPA\_l1 results of Section~\ref{s:bank_main}, we apply SparFa-SVD, Varimax,
the $L^1$-rotation method of \citet{freyaldenhoven2025}, and GPA\_lhalf to the same global banking dataset under the same $k = 7$
specification and multi-start counts. We compare the methods through the estimated loading matrices and through the pairwise scatter
plots of the rotated factors used as the radial-streaks diagnostic of \citet{rohezeng2023}. SparFa-MLE and GPA\_l1 absorb the market
direction into one dense factor and recover China, Great Britain, Italy, and Japan as country factors
(Figures~\ref{fig:bank_sparfa} and~\ref{fig:bank_gpa1}). The comparison below places each of the four
remaining methods relative to these solutions.

\subsubsection{Loading matrices} \label{s:rdcompare:loadings}

\begin{figure}[t!]
    \centering
    \begin{subfigure}[b]{0.49\textwidth}
        \centering
        \includegraphics[width=\linewidth, height = 6.5cm]{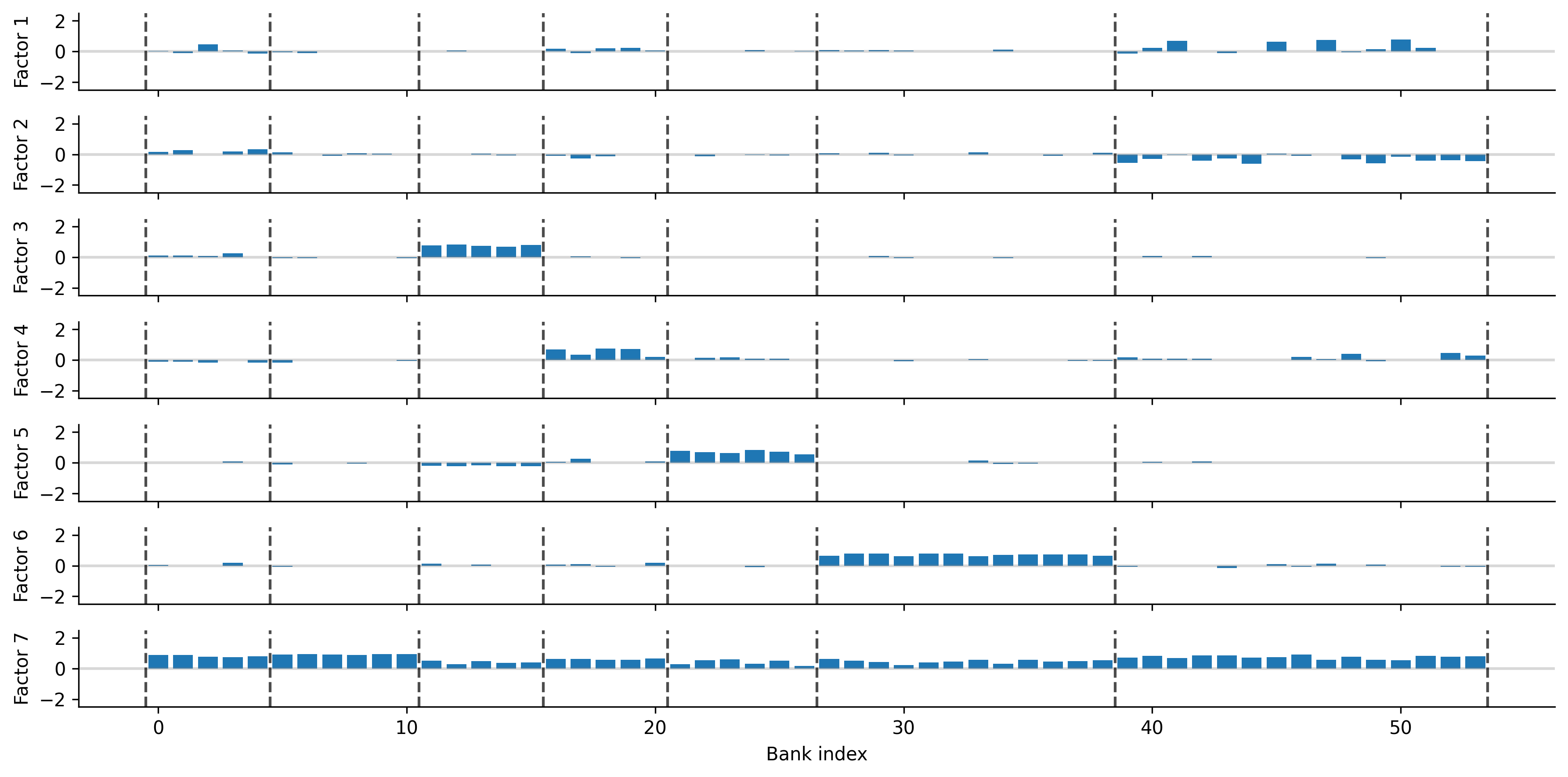}
        \caption{SparFa-SVD-rotated loadings.}
        \label{fig:sparfa_svd_bank}
    \end{subfigure}
    \hfill
    \begin{subfigure}[b]{0.49\textwidth}
        \centering
        \includegraphics[width=\linewidth, height = 6.5cm]{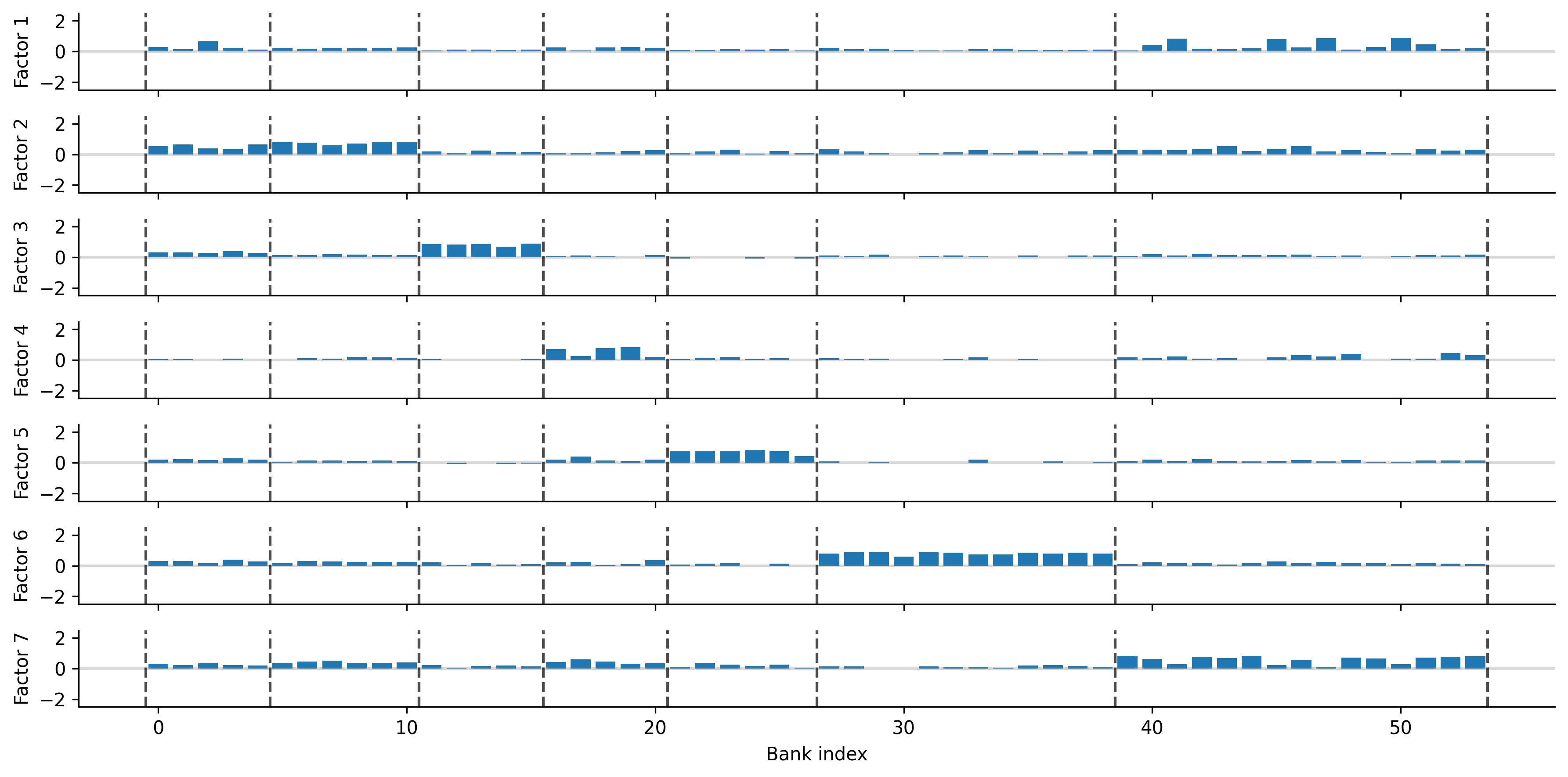}
        \caption{Varimax-rotated loadings.}
        \label{fig:varimax_bank}
    \end{subfigure}

    \vspace{1em}  %
    \begin{subfigure}[b]{0.49\textwidth}
        \centering
        \includegraphics[width=\linewidth, height = 6.5cm]{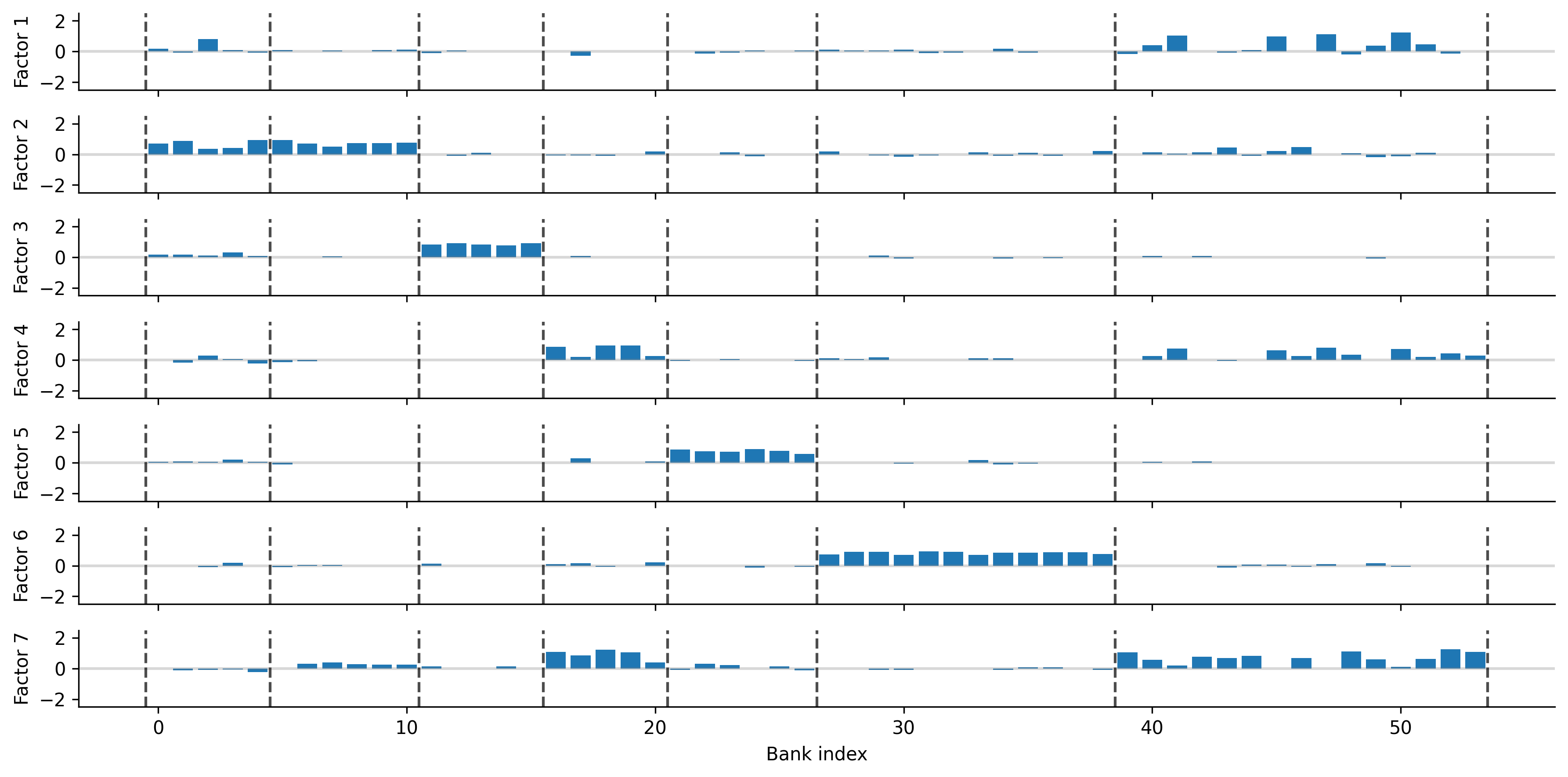}
        \caption{$L^1$-rotation loadings.}
        \label{fig:l1rotate_bank}
    \end{subfigure}
    \hfill
    \begin{subfigure}[b]{0.49\textwidth}
        \centering
        \includegraphics[width=\linewidth, height = 6.5cm]{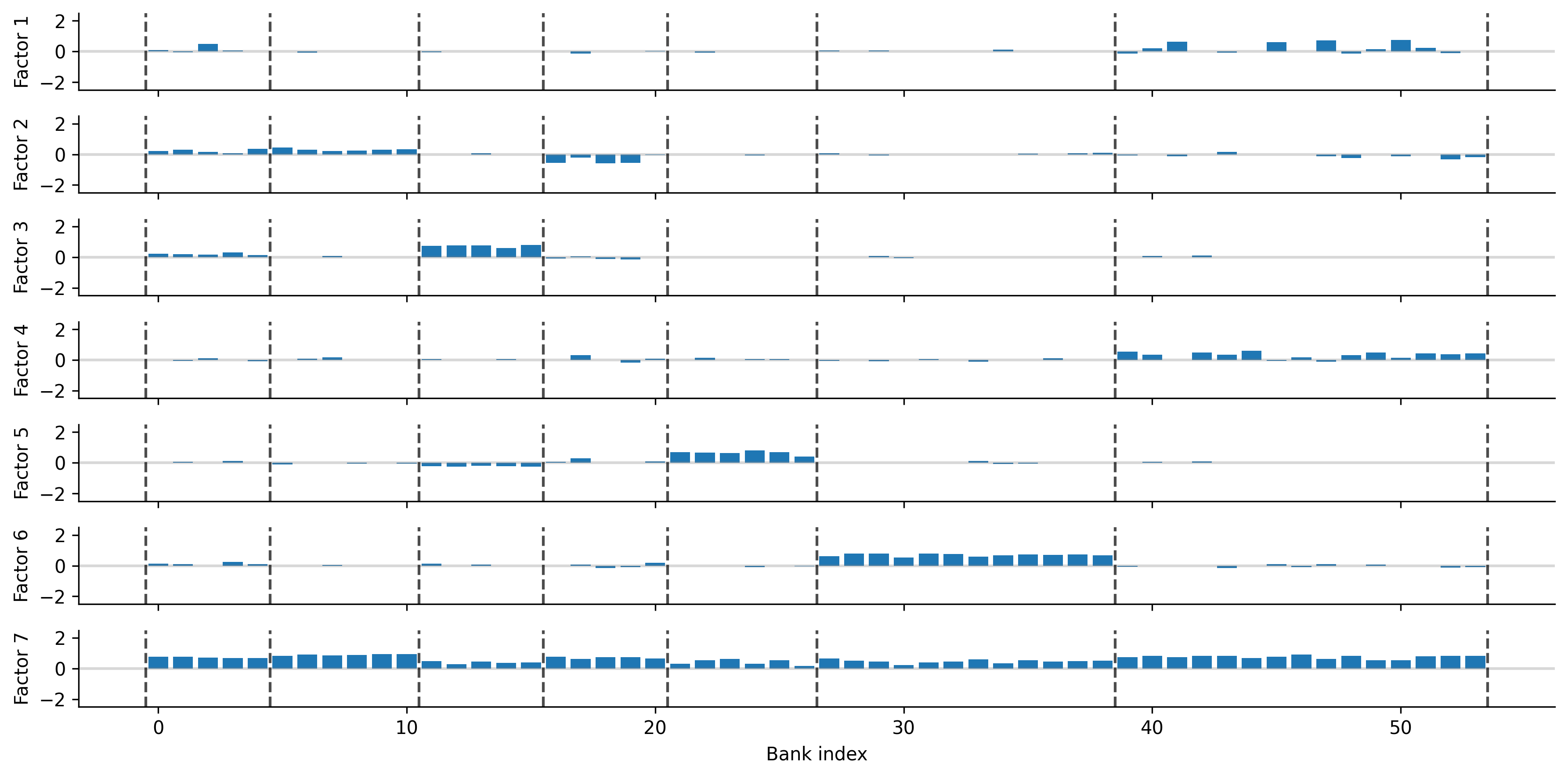}
        \caption{GPA\_lhalf loadings.}
        \label{fig:gpahalf_bank}
    \end{subfigure}
    \caption{Loading matrices for the bank connectivity dataset under SparFa-SVD, Varimax, $L^1$-rotation, and GPA\_lhalf. Dashed vertical lines separate the seven countries, and columns are ordered as in Figure~\ref{fig:bank_sparfa_loadings}. The seventh SparFa-SVD and GPA\_lhalf factors load positively on all 54 banks.}
    \label{fig:loadresults}
\end{figure}

Figure~\ref{fig:loadresults} presents the loading matrices produced by the four comparison methods.

All four methods recover the China, Italy, and Japan blocks, with four main differences. First, SparFa-SVD
(Figure~\ref{fig:sparfa_svd_bank}) is almost identical to SparFa-MLE (vectorized correlation $0.99$). Second, GPA\_lhalf
(Figure~\ref{fig:gpahalf_bank}) also devotes its seventh factor to a near-uniform positive direction, but its fourth factor loads on
USA banks rather than on the Great Britain block. Third, Varimax (Figure~\ref{fig:varimax_bank}) has only $9.8\%$ exact zeros and
distributes the market direction across four factors. Fourth, the $L^1$-rotation (Figure~\ref{fig:l1rotate_bank}) has no
sign-uniform column. It groups the Australian and Canadian banks in one factor and the British and USA banks in another.

\subsubsection{Pairwise scatter plots} \label{s:rdcompare:pairwise}

\begin{figure}[t!]
    \centering
    \begin{subfigure}[b]{0.49\textwidth}
        \centering
        \includegraphics[width=\linewidth, height = 6.5cm]{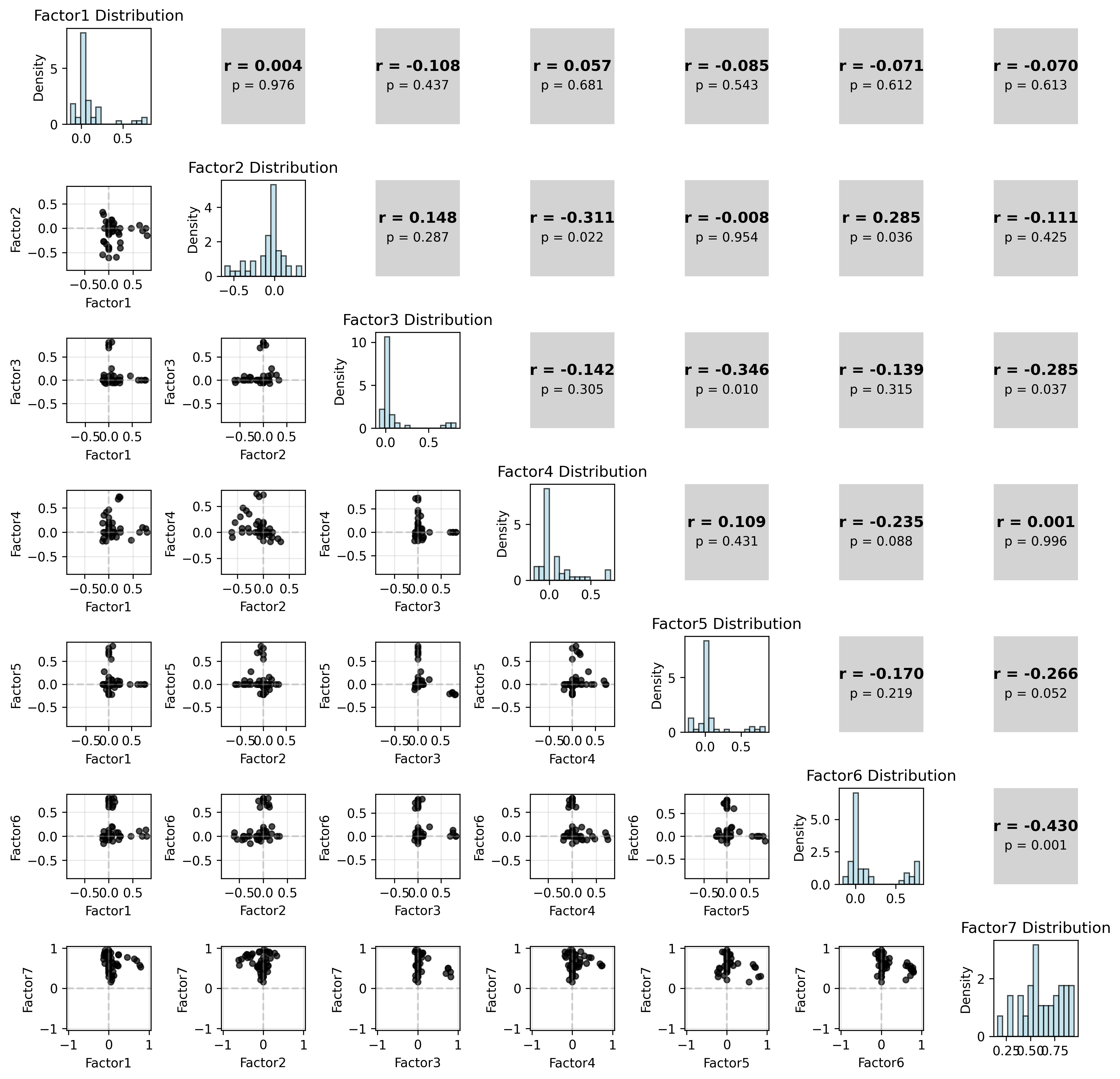}
        \caption{Pairwise SparFa-SVD-rotated components.}
        \label{fig:sparfa_svd_pairwise_bank}
    \end{subfigure}
    \hfill
    \begin{subfigure}[b]{0.49\textwidth}
        \centering
        \includegraphics[width=\linewidth, height = 6.5cm]{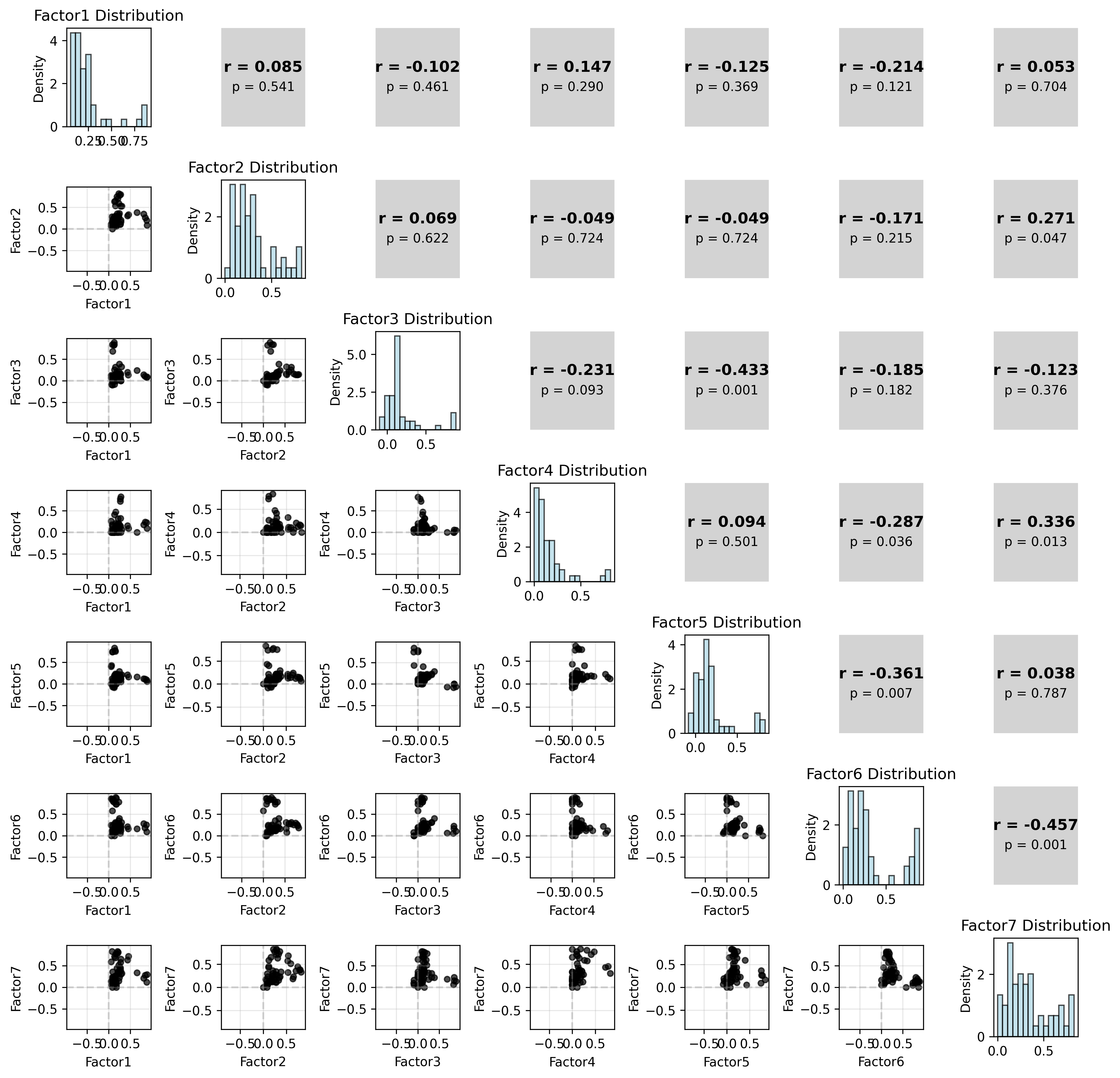}
        \caption{Pairwise Varimax-rotated components.}
        \label{fig:varimax_pairwise_bank}
    \end{subfigure}

    \vspace{1em}  %
    \begin{subfigure}[b]{0.49\textwidth}
        \centering
        \includegraphics[width=\linewidth, height = 6.5cm]{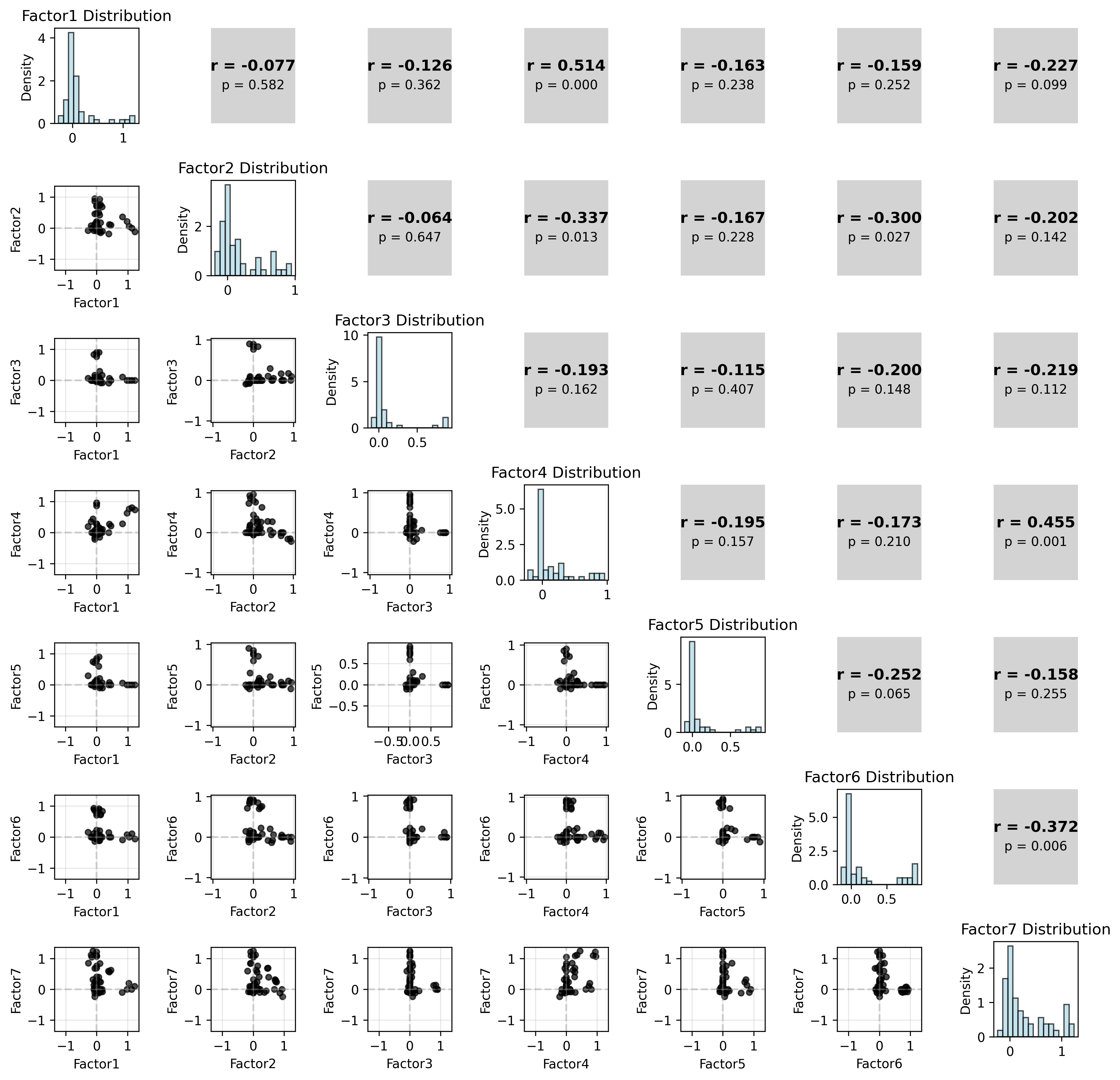}
        \caption{Pairwise $L^1$-rotation components.}
        \label{fig:l1rotate_pairwise_bank}
    \end{subfigure}
    \hfill
    \begin{subfigure}[b]{0.49\textwidth}
        \centering
        \includegraphics[width=\linewidth, height = 6.5cm]{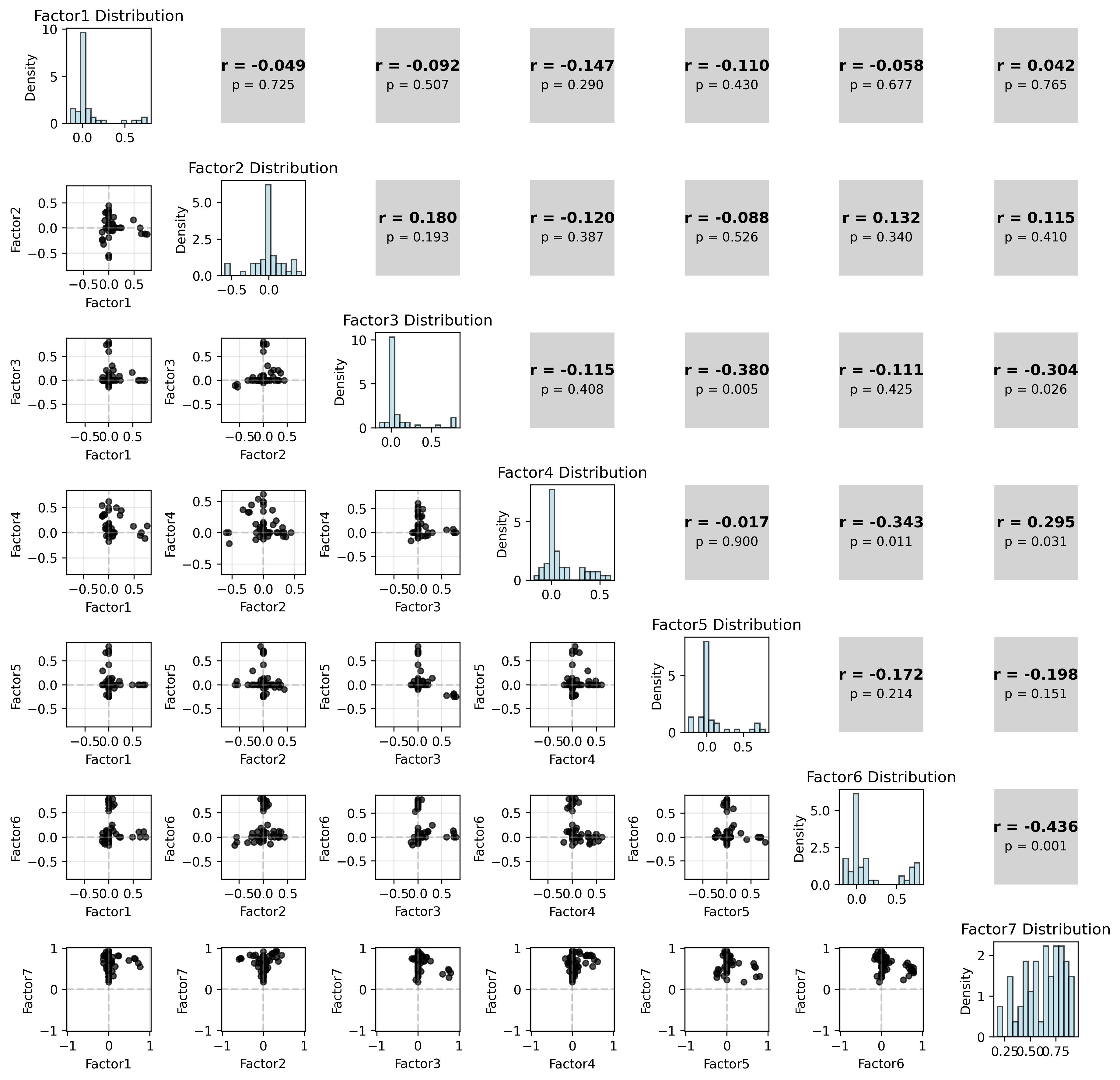}
        \caption{Pairwise GPA\_lhalf components.}
        \label{fig:gpahalf_pairwise_bank}
    \end{subfigure}
    \caption{Pairwise scatter plots of the rotated factors for the bank connectivity dataset under SparFa-SVD, Varimax, $L^1$-rotation, and GPA\_lhalf. Diagonal panels show the marginal distribution of each factor. Upper-triangular cells report the pairwise Pearson correlations. The SparFa-SVD and GPA\_lhalf F7 marginals are concentrated on the positive half-line.}
    \label{fig:pairwiseresults}
\end{figure}

Following \citet{rohezeng2023}, a successful rotation produces approximately axis-aligned ``radial streak'' patterns in the pairwise
scatter plots of the rotated factors. Points concentrate near the origin, and mass extends along one coordinate axis at a time. The
diagonal panels report the marginal distribution of each factor, and the upper-triangular cells report the pairwise Pearson
correlations. Figure~\ref{fig:pairwiseresults} presents the four comparison methods. The SparFa-MLE and GPA\_l1
pairwise plots appear in Figures~\ref{fig:bank_sparfa} and~\ref{fig:bank_gpa1}.

The pairwise plots are consistent with the loading comparison. SparFa-SVD (Figure~\ref{fig:sparfa_svd_pairwise_bank}), the
$L^1$-rotation (Figure~\ref{fig:l1rotate_pairwise_bank}), and GPA\_lhalf (Figure~\ref{fig:gpahalf_pairwise_bank}) display radial
streaks in most panels, as do SparFa-MLE and GPA\_l1. For Varimax (Figure~\ref{fig:varimax_pairwise_bank}), the points concentrate
less along the coordinate axes, consistent with its small share of exact zeros. Among the 21 factor pairs, Varimax yields six
significant correlations at the $5\%$ level, SparFa-SVD, GPA\_lhalf, and the $L^1$-rotation five each, and SparFa-MLE and GPA\_l1
three each. Finally, the F7 histograms of SparFa-SVD and GPA\_lhalf are concentrated on
the positive half-line, matching the corresponding panels of SparFa-MLE and GPA\_l1 in
Figures~\ref{fig:bank_sparfa_pairwise} and~\ref{fig:bank_gpa1_pairwise}.

\begin{table}[htbp]
\centering
\caption{Bank Dataset Description}
\label{tab:bank_data}
\resizebox{\textwidth}{!}{%
\begin{tabular}{lll|lll}
\toprule
Variable Name & Bank Name & Country & Variable Name & Bank Name & Country \\
\midrule
nab.au & NAB & Australia (au) & X600036.sh & CMB & China (cn) \\
cba.au & CBA & Australia (au) & X600000.sh & SHGO & China (cn) \\
anz.au & ANZ & Australia (au) & X600016.sh & CMB & China (cn) \\
wbc.au & WBC & Australia (au) & X000001.sz & PAB & China (cn) \\
mqg.au & MQG & Australia (au) & X600015.sh & HXB & China (cn) \\
td.t & TD & Canada (ca) & hsba.ln & HSBC & Great Britain (gb) \\
ry.t & RBC & Canada (ca) & barc.ln & BARC & Great Britain (gb) \\
bns.t & BNS & Canada (ca) & rbs.ln & RBS & Great Britain (gb) \\
bmo.t & BMO & Canada (ca) & lloy.ln & LLOY & Great Britain (gb) \\
cm.t & CBC & Canada (ca) & stan.ln & STAN & Great Britain (gb) \\
NA.T & NBC & Canada (ca) & ucg.mi & UCG & Italy (it) \\
X8306.to & MTBH & Japan (jp) & isp.mi & ISP & Italy (it) \\
X8411.to & MZH & Japan (jp) & bmps.mi & BMPS & Italy (it) \\
X8316.to & SMTM & Japan (jp) & bp.mi & BP & Italy (it) \\
X8308.to & RSNH & Japan (jp) & uni.mi & UGF & Italy (it) \\
X8604.to & NMRH & Japan (jp) & mb.mi & MBCF & Italy (it) \\
X8309.to & SMTM & Japan (jp) & jpm & JPM & USA (us) \\
X8354.to & FFG & Japan (jp) & bac & BAC & USA (us) \\
X8332.to & BOY & Japan (jp) & c & Citi & USA (us) \\
X8331.to & CBB & Japan (jp) & wfc & WFC & USA (us) \\
X8377.to & HFG & Japan (jp) & gs & GS & USA (us) \\
X8355.to & ShB & Japan (jp) & MS & MS & USA (us) \\
X8418.to & YFG & Japan (jp) & bk.us & BNYM & USA (us) \\
 &  &  & usb & USB & USA (us) \\
 &  &  & pnc.us & PNC & USA (us) \\
 &  &  & cof & COF & USA (us) \\
 &  &  & stt.us & SSC & USA (us) \\
 &  &  & BBT & BBT & USA (us) \\
 &  &  & STI.US & STB & USA (us) \\
 &  &  & fitb.us & FTB & USA (us) \\
 &  &  & rf.us & RF & USA (us) \\
\bottomrule
\end{tabular}%
}
\end{table}

\clearpage

\end{document}